\documentclass[10pt,twocolumn,letterpaper]{article}

\usepackage[pagenumbers]{cvpr}

\definecolor{cvprblue}{rgb}{0.21,0.49,0.74}
\usepackage[pagebackref,breaklinks,colorlinks,allcolors=cvprblue]{hyperref}

\def\confName{CVPR}
\def\confYear{2027}

\usepackage{xspace}
\usepackage{tabularx}
\usepackage{pifont}

\newcommand{\pretrained}{\textsc{Pretrained}\xspace}
\newif\ifshowpaperedits
\showpapereditsfalse %

\newcommand{\method}{\textsc{Aopsi}\xspace}
\newcommand{\extended}{\textsc{Extended}\xspace}
\newcommand{\offline}{\textsc{Offline}\xspace}
\newcommand{\offasst}{\textsc{OffAsst}\xspace}
\newcommand{\methodfull}{Assisted On-Policy Self-Improvement\xspace}
\newcommand{\opsi}{\textsc{Opsi}\xspace}

\newcommand{\sg}{\textsc{SG}\xspace}
\newcommand{\sgfull}{Scene Graph\xspace}

\title{AOPSI: Assisted On-Policy Self-Improvement for World Action Models}

\author{
  Jaden Park$^{1,2}$\thanks{Work done during an internship at Adobe Research.} \quad Yiqun Mei$^{1}$ \quad Yong Jae Lee$^{1}$ \quad Shraman Pramanick$^{1}$\\
  $^{1}$Adobe Research \qquad $^{2}$ University of Wisconsin--Madison
}
\begin{document}
\raggedbottom
\maketitle

\begin{abstract}
Robot learning relies heavily on expert demonstrations, which are costly to collect and often limited in diversity. Consequently, World Action Models (WAMs) trained on these demonstrations suffer from action-exposure bias: during closed-loop execution, deviations of predicted actions from expert actions shift the visited state distribution away from the training data, degrading subsequent predictions and compounding into task failure. To expose the policy to frequent state shifts and diverse failure modes during training, we construct a composite-task dataset in the RoboCasa simulation framework with denser object layouts and richer contact dynamics; however, these composite tasks lack expert trajectories. To enable training on this unannotated dataset, we propose Assisted On-Policy Self-Improvement (AOPSI), an iterative pipeline that collects successful rollouts without querying a human expert or a teacher model. In each round, we roll out the latest policy on the composite training tasks. For failed attempts, we use a predicate-language scene graph (SG) which encodes spatial relations and object states to diagnose the semantic failure and trigger an assistive action, after which the policy reattempts the task. Successful rollouts are appended to the training pool, increasing the diversity and exposing the model to states and physical interactions induced by its own execution. Under the same training budget as continued training on RoboCasa data, AOPSI improves success by 3.2 points on RoboCasa and 15.6 points on the first composite task, more than doubles full-composition success, and raises future-prediction PSNR by up to 3.56\,dB. We will release all code, data, and model checkpoints.
\end{abstract}

\begin{figure}[!t]
\centering
\includegraphics[width=\linewidth]{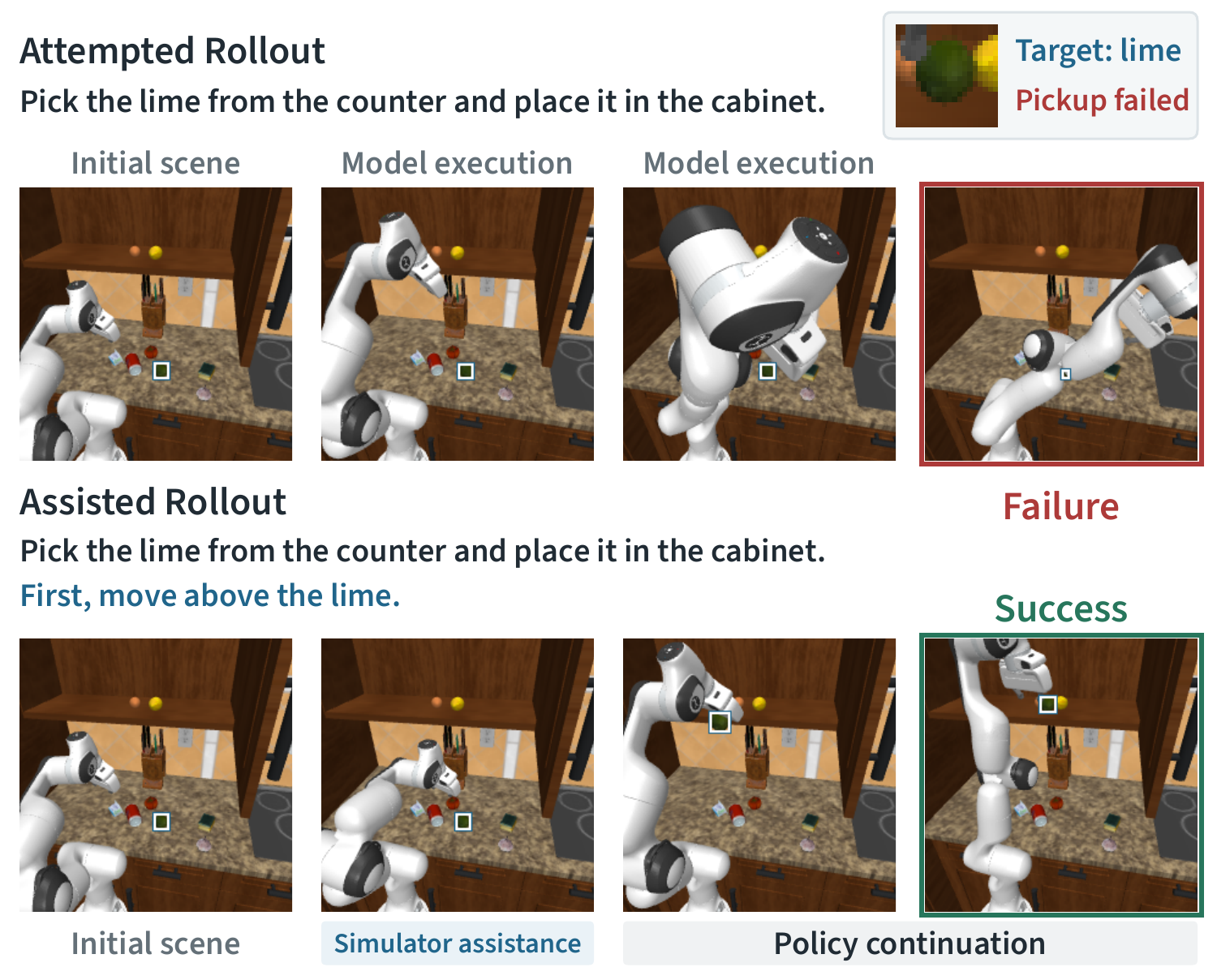}
\caption{Simulator-assisted rollout collection. We first attempt the rollout without assistance. For unsuccessful rollouts, \sg diagnoses the failure (target never acquired) and selects an assistive action (move above the lime). The simulator restores the stage start and moves the gripper above the lime. The policy then continues under the original instruction. Simulator assistance is used for training data collection and is disabled at evaluation.}
\label{fig:teaser}
\vspace{-4mm}
\end{figure}

\begin{figure*}[!t]
\centering
\includegraphics[width=\linewidth]{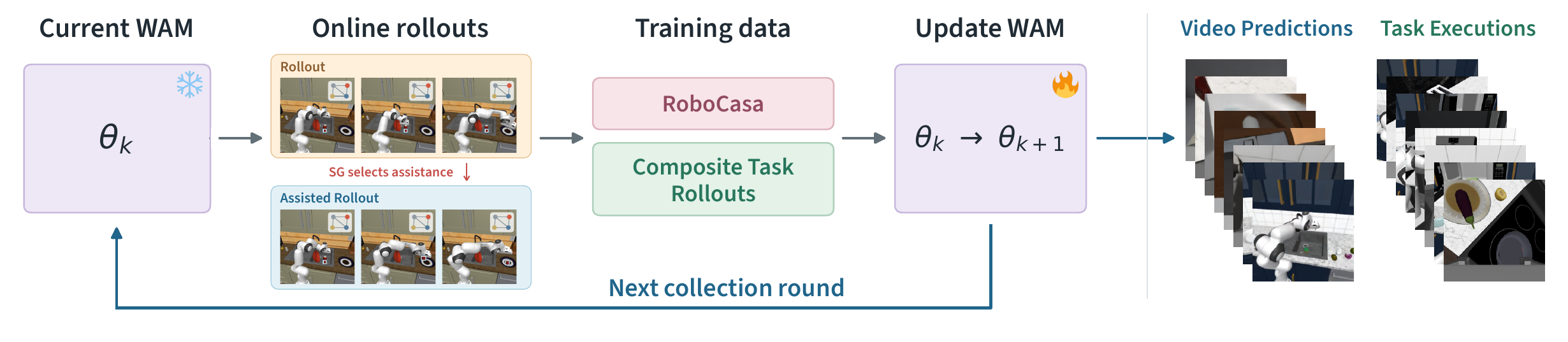}
\caption{Overview of \method. At each collection round $k$, the current WAM $\theta_k$ attempts the composite tasks that have not yet been completed successfully. When an attempt fails, \sg diagnoses the failure and a separate assisted attempt restarts with simulator assistance. Successful rollouts stay fixed throughout future training iterations. All rollouts, including failed trajectories, are combined with the original RoboCasa data and used to train the model to $\theta_{k+1}$, which performs the next collection round.}
\label{fig:pipeline}
\end{figure*}

\section{Introduction}
\label{sec:intro}

Recently, World Action Models (WAMs)~\cite{gr1,cosmospolicy,dreamzero} have emerged as a promising approach to robot control. WAMs build on world models such as Wan2.1~\cite{wan} and Cosmos-Predict2~\cite{cosmospredict}, which are pretrained on large-scale video data and have learned rich representations of motion and physics. WAMs adapt these world models into control policies by jointly training them to predict both which actions to take and how those actions will change the scene. However, while some approaches such as LAPA~\cite{lapa} pretrain on action-free videos via latent actions, adapting WAMs for robot control still relies on expert demonstrations, which are costly to collect and cover only a subset of the states a robot may encounter during deployment.

This limited coverage creates a mismatch between training and deployment: during closed-loop execution, deviations from expert actions can shift the state distribution, degrading subsequent action predictions and compounding into task failure~\cite{ross2010,dagger}. We refer to this distribution shift during imitation learning as \emph{action-exposure bias}. The term draws on exposure bias~\cite{exposure-bias}, also studied in autoregressive video diffusion models~\cite{diffusionforcing,selfforcing} where generation depends on imperfect model-produced context. WAMs also face an analogous problem at deployment: each prediction is conditioned on observations induced by the model’s own action predictions rather than those of the expert. However, the dataset does not provide expert actions for newly encountered policy-induced states, leaving a gap in supervision. Existing works~\cite{dagger,thriftydagger} propose approaches to supply the supervision but require an expert during training, while collecting more expert demonstrations proposed in~\cite{roboturk,droid,umi} is costly in terms of time and human effort. Our goal is to address this gap by obtaining training trajectories through simulator interaction without additional expert supervision.

Since action-exposure bias grows with task horizon, robustness to state distribution shifts becomes particularly important for WAMs for two reasons. First, WAMs often predict in action chunks~\cite{chunk} without intermediate feedback within the chunk. Hence, an early deviation could cascade through the remaining actions. Second, in long-horizon tasks common in robotics, imperfect execution of an earlier task can leave the scene in states absent from the training demonstrations of the next task, degrading the policy's quality and causing errors to compound. More frequent replanning can improve error propagation within a chunk, but does not itself provide training experience for the shifted states encountered within or across tasks. Expert queries can supply supervision at these states~\cite{dagger,thriftydagger}, but require continued expert involvement. Addressing these challenges requires training a WAM to remain robust to action-exposure bias on both levels, by exposing it to the shifted states and failure modes induced during deployment. We therefore construct a composite-task dataset from RoboCasa~\cite{robocasa} scenes, assets, and atomic tasks, where later tasks must operate on scene configurations left by earlier execution. We also increase object count and reduce inter-object spacing to trigger unintended contacts and alter subsequent interactions. However, the new tasks lack expert demonstrations and require an approach to collect successful trajectories.

To enable training on this data without expert demonstrations, we propose \methodfull (\method). At each collection round, we execute the latest WAM checkpoint on the composite training tasks and collect successful trajectories as training data (\cref{fig:pipeline}). However, unassisted rollout alone yields a low initial success rate (\cref{fig:collection_effectiveness}). Therefore, we reattempt the failed tasks with programmatic simulator assistance -- such as positioning the arm closer to the object that needs to be grasped -- and let the model complete the remaining execution. To automate this pipeline, we create scene graphs (\sg) that encode spatial relations and object states as scene predicates. Computed from oracle simulator state during collection, these predicates allow us to identify the failure and select a corresponding assistive motion through predefined rules, without querying an external model. Through \method, training on the collected successful rollouts exposes the model directly to its own policy-induced states. Under the same training budget as continued training on RoboCasa data alone, \method improves success by 3.2 percentage points on RoboCasa and 15.6 percentage points on the first atomic task of each composition, more than doubles full-composition success, and raises future-prediction PSNR by up to 3.56\,dB.

Our contributions are threefold:
\begin{itemize}
    \item We propose \method, an iterative training pipeline that augments WAM training data without requiring additional human demonstrations or expert supervision.
    \item We use scene graphs to automate failure diagnosis and select simple simulator assistance, expanding training coverage and improving task success and future prediction.
    \item We release the collected composite-task training trajectories and evaluation data built on RoboCasa, featuring denser object layouts and richer contact dynamics.
\end{itemize}

\section{Related Works}
\label{sec:related_work}
\paragraph{World Action Models.}
Early approaches in WAMs decouple visual planning from control by generating instruction-conditioned video plans~\cite{unipi,robodreamer} or conditioning policies on intermediate video diffusion features~\cite{vpp}. More recent WAMs including GR-1~\cite{gr1}, DreamZero~\cite{dreamzero}, and Cosmos Policy~\cite{cosmospolicy} directly couple future observation prediction with action generation. In this work, we use Cosmos Policy as our base model and iteratively update its action and future-state predictions using on-policy rollouts collected with programmatic simulator assistance.

\paragraph{On-Policy Learning and Corrective Supervision.}
Mitigating the state-distribution shift between expert demonstrations and closed-loop policy execution is a classic challenge in imitation learning~\cite{ross2010}. DAgger~\cite{dagger} and ThriftyDAgger~\cite{thriftydagger} query an expert for corrective actions on learner-visited states, while DART~\cite{dart} records the expert’s corrections from states perturbed by noise injected into its own actions. Analogously, on-policy distillation in sequence modeling supervises student rollouts with a privileged teacher model~\cite{opd}. \method similarly collects experience under the current policy to mitigate action-exposure bias, but obtains supervision from the policy’s own successful rollouts with programmatic simulator assistance (\cref{fig:teaser}) rather than from a human expert or a privileged teacher model.

\paragraph{Programmatic and Agentic Execution.}
Agentic approaches rely on foundation models to generate or select programs~\cite{codeaspolicies}, or supply the policy with task-relevant information such as subgoals~\cite{innermonologue,hirobot}, spatial targets~\cite{voxposer}, or failure explanations~\cite{reflect}. Closer to our setting, recent works propose learning from their own execution: ASPIRE~\cite{aspire} accumulates skill programs refined from execution feedback into a reusable library, while Agentic WAM~\cite{agenticwam} jointly predicts code, video, and actions from program-annotated demonstrations, using generated code to guide action prediction and optionally executing it through perception and control APIs. Both approaches rely on foundation models to generate or annotate programs. In \method, scene predicates automate failure diagnosis and select simulator assistance without querying an external model.

\section{Method}
We define \method and provide the implementation details. 

\subsection{Composite Task Construction}
\label{sec:construction}
A composite task simply consists of an initial scene configuration and an ordered sequence of achievable atomic goals:
\begin{equation}
    \mathcal{T}^i=\bigl(o^i,\mathbf{g}^i\bigr),
    \qquad \mathbf{g}^i=(g^i_j)_{j=1}^{n_i},
    \label{eq:composite}
\end{equation}
where $\mathcal{T}^i$ denotes the $i$-th composite task and $o^i$ is its starting scene configuration. $\mathbf{g}^i$ denotes the ordered sequence of $n_i$ atomic goals $g^i_j$, each of which is a natural-language instruction of an atomic task from RoboCasa~\cite{robocasa}. The tasks are executed in order and hence later tasks begin from the scene states produced by the previous tasks. When generating the train/test split, we follow the native split of objects and scenes of the original RoboCasa dataset. Both splits contain 24 atomic tasks, yielding 1,324 training and 652 evaluation compositions. The training and test split contain compositions of 2--4 and 2--6 atomic tasks, respectively. We further increase object density and reduce object separation to expose WAMs to diverse contact dynamics and failure modes. Full details are in Appendix~\ref{apdx:construction}.

\subsection{\sgfull (\sg)}
\label{sec:psg}
Motivated by BDDL~\cite{behavior}, we define a compact \sg in the RoboCasa simulator to represent the scene semantics at frame $t$ as a graph $\mathcal{G}_t=(\mathcal{V},\mathcal{E}_t)$. Nodes $\mathcal{V}$ represent objects, fixtures, and the gripper, and the edges $\mathcal{E}_t$ encode spatial relations and object states. The edges are unary or binary predicates, such as \texttt{inside(A,B)} and \texttt{open(A)}. \sg can be used to detect semantic failures automatically. For example, if the task is to place an apple into the cabinet but $\texttt{grasped}(\texttt{apple}, \texttt{gripper}) = \texttt{False}$ throughout, we know the target was never acquired. If $\texttt{grasped}(\texttt{apple}, \texttt{gripper})$ changes from \texttt{True} to \texttt{False}, this indicates the object was released prematurely.

\begin{table}[h]
\centering
\small
\setlength{\tabcolsep}{3pt}
\caption{Common failure cases of pretrained Cosmos Policy on the composite training tasks from 1,285 total failed atomic tasks. \emph{Arm movement} selects among moving closer to, above, or away from the grounded entity, or back to the initial pose. \emph{Move interfering object} simply instructs the model to relocate the wrong object it handled. Full categorization is in Appendix Table~\ref{tab:failure_rules}}.
\label{tab:error_fixes}
\begin{tabularx}{\columnwidth}{@{}>{\raggedright\arraybackslash}X r l@{}}
\toprule
Failure category & \% & Assistance \\
\midrule
Target never acquired        & 52.8 & Arm movement \\
Wrong-object handled         & 16.8 & Move interfering object \\
Door/drawer incomplete       & 10.5 & Arm movement \\
Appliance/control incomplete &  6.3 & Arm movement \\
\bottomrule
\end{tabularx}
\end{table}

\subsection{Failure Diagnosis and Simulator Assistance}
\label{sec:diagnosis}
We categorize failures of pretrained Cosmos Policy on the composite training tasks using mutually exclusive conditions defined through \sg (Appendix~\ref{apdx:psg}). Table~\ref{tab:error_fixes} summarizes frequent failures and corresponding simulator assistance. We use two simple forms of assistance: (1) moving the gripper closer to, above, or away from an entity, or back toward its initial pose; (2) appending a directive to the task instruction asking the policy to relocate an interfering object. For arm movements, we likewise append a directive, e.g., \texttt{First, move closer to the apple}. After a failed attempt, we restore the atomic task’s starting state, apply the selected assistance, and let the policy continue from the resulting state. The appended directive labels the assistive prefix and task continuation uses the exact original instruction. Section~\ref{sec:collection_effectiveness} shows that this assistance increases the number of successful rollouts available for training. At inference, assistance is disabled.

\begin{figure*}[!t]
\centering
\includegraphics[width=\linewidth]{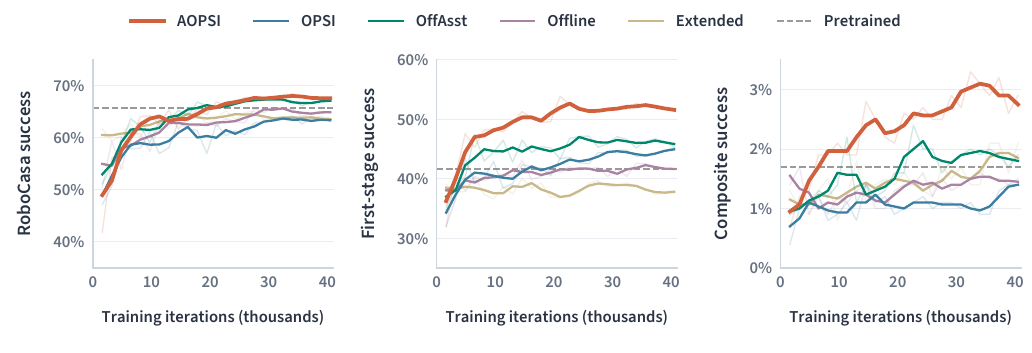}
\vspace{-5mm}
\caption{Validation task success over the 25 collection rounds. From left to right, the panels show RoboCasa success, first-stage composite success, and full-composition success. Faint lines show individual checkpoints, solid curves show centered three-checkpoint averages, and the dashed line marks the pretrained Cosmos Policy. Training with simulator-assisted rollouts yields the largest gains on composite tasks, and \method achieves the highest success by the end of training.}
\label{fig:training_curves}
\vspace{-4mm}
\end{figure*}

\subsection{Simulator-assisted Rollout Collection}
\label{sec:collection}
At each collection round $k$, we use the latest WAM checkpoint and attempt to collect successful trajectories from the tasks that remain unresolved. If an attempt fails, we use \sg to diagnose the failure and perform a separate simulator-assisted attempt (\cref{fig:pipeline},~\cref{sec:diagnosis}). Arm assistance deducts up to 100 controls and move-back can execute up to 150 controls (Appendix~\ref{apdx:assistance}) from the continuation budget. We retain the executed actions for training and successful attempts are not re-collected in later rounds. Simulator states of successful attempts are saved so the next atomic tasks can start from those scene configurations. Failed attempts are used for dynamics and value supervision (\cref{sec:experiments}).

\subsection{On-policy Model Updates}
\label{sec:updates}
Expert demonstrations train a WAM to predict actions and future observations from expert-visited states. During deployment, however, the model must make these predictions from states induced by its own actions, which may be poorly covered by the demonstrations. \method addresses this gap by training on collected rollouts that expose the model to its own policy-induced states.  Results in \cref{sec:exp_prediction} show that training on these rollouts improves future predictions.

\section{Experiments}
\label{sec:experiments}

We initialize all trained models from the released Cosmos Policy checkpoint trained on RoboCasa and train for 40,500 updates using global batch size of 800. Following its original recipe, we sample policy, world model, and value training with probabilities $0.5$, $0.25$, and $0.25$. The policy is trained on successful trajectories, while the world model and value function use both successful and failed episodes. Collected rollouts are combined with the original RoboCasa data, with iterative collection happening every 1,620 updates for 25 rounds. RoboCasa contains 1,199 successful and only 92 failed trajectories; the first collection yields 696 successful and 1,285 failed trajectories without assistance, and 1,022 successful and 2,420 failed trajectories with assistance, vastly enriching the data diversity for dynamics and value supervision.

\subsection{Evaluation Setup}
\label{sec:exp_setup}

\paragraph{Evaluation.}
We evaluate task success and future prediction on RoboCasa benchmark and our composite evaluation set, repeated and averaged over three seeds, following Cosmos Policy. We execute the first 16 actions of each predicted 32-action chunk before replanning when measuring task success. For future prediction, we execute all 32 actions in order to obtain the ground truth future and compute PSNR, SSIM~\cite{ssim}, and LPIPS~\cite{lpips} between the predicted observation and the resulting simulator state.

\paragraph{Baselines and checkpoint selection.}
We compare \method against four baselines trained under the same budget: \extended continues training on the original RoboCasa data; \offline collects rollouts once with the pretrained Cosmos Policy and trains on the fixed rollout pool combined with RoboCasa data; \offasst adds simulator assistance to \offline during the one-time collection; \opsi collects rollouts with the latest model at every round without assistance. \method adds simulator assistance to \opsi. We select each trained model by its highest average RoboCasa validation success with 16-action execution across all 25 checkpoints. Full evaluation and checkpoint results are in Appendix~\ref{apdx:checkpoint_selection}.

\subsection{Task Success}
\label{sec:exp_success}
Table~\ref{tab:stage_success} reports task success on RoboCasa and our composite evaluation set; we highlight three findings.

\begin{table}[!hb]
\centering
\small
\setlength{\tabcolsep}{4pt}
\caption{Validation success (\%) when the policy executes 16 actions before replanning. RoboCasa reports success over 3,600 trials. Across 1,956 composite trials, \emph{First} measures first-stage success, \emph{Later} pools successes over all reached stages 2--6, and \emph{Full} requires completing the composition with its retained final goal satisfied. \offasst collects simulator-assisted training rollouts once and \method collects them iteratively. Bold and underlining mark the best and second-best rates in each column.}
\label{tab:stage_success}
\resizebox{\columnwidth}{!}{%
\begin{tabular}{@{}lcc c ccc@{}}
\toprule
& & & & \multicolumn{3}{c}{Composite} \\
\cmidrule(lr){5-7}
Model & Rollouts & Assist. & RoboCasa & First & Later & Full \\
\midrule
\pretrained & -- & -- & 65.7 & 41.7 & 16.6 & 1.7 \\
\midrule
\extended & \ding{55} & -- & 65.3 & 37.1 & 15.4 & 1.4 \\
\offline & once & \ding{55} & 65.9 & 41.7 & 14.5 & 1.4 \\
\offasst & once & \checkmark & \underline{67.7} & \underline{47.1} & \underline{18.4} & \underline{1.9} \\
\opsi & iterative & \ding{55} & 64.2 & 43.8 & 12.4 & 0.9 \\
\method & iterative & \checkmark & \textbf{68.5} & \textbf{52.7} & \textbf{20.8} & \textbf{3.1} \\
\bottomrule
\end{tabular}%
}
\end{table}

\paragraph{Extended training.}
\extended performs slightly below \pretrained on every metric in both datasets. Since the pretrained model was already trained for 45K updates with batch size 800 on the same RoboCasa demonstrations~\cite{cosmospolicy}, we attribute this to saturation on the existing data: additional updates without new data yield no improvement.

\paragraph{Unassisted rollouts.}
Both unassisted rollout approaches (\offline, \opsi) improve first-task composite success over \extended, by 4.6 and 6.7 points, respectively. However, iterative collection lowers both RoboCasa and full-composition success: compared with \offline, \opsi drops from 65.9\% to 64.2\% on RoboCasa and from 1.4\% to 0.9\% on full compositions. Without assistance, successful rollouts come only from tasks the current policy can already complete, which may limit the new action supervision each additional round provides; consistent with this, \opsi collects few new successful trajectories after the first few rounds (\cref{fig:collection_effectiveness}). Nevertheless, both approaches substantially improve future prediction (\cref{tab:selected_prediction}).

\paragraph{Assisted rollouts.}
Assistance converts failed attempts into successful trajectories, providing action supervision in states where the policy previously failed, and increases the collected successful trajectories from 1,144 to 1,923 (\cref{sec:collection_effectiveness}). With one collection round, assistance raises first-stage composite success from 41.7\% (\offline) to 47.1\% (\offasst). Collecting assisted rollouts iteratively raises it further to 52.7\% (\method). Full-composition success follows the same ordering at 1.4\%, 1.9\%, and 3.1\%, respectively. On RoboCasa, iterative collection improves success by 4.3 points (compared to \opsi) even though rollouts are collected only in composite scenes, suggesting that behaviors learned with assistance transfer to the native tasks. On composite tasks, \method improves first-task success over \opsi by 8.9 points and completes 3.5$\times$ as many full compositions (60 vs.\ 17), although full-composition successes remain rare for all models. The gains also build up over collection rounds (\cref{fig:training_curves}), as each updated policy succeeds on tasks its predecessors could not complete (\cref{fig:collection_effectiveness}).

\subsection{Action--Future Coherence}
\label{sec:exp_prediction}
We measure action--future coherence with PSNR, SSIM, and LPIPS between the predicted future observation and the simulated outcome of the predicted actions (\cref{tab:selected_prediction}). While \extended does not improve over \pretrained, \method improves PSNR over \extended by 2.01\,dB on RoboCasa and 3.56\,dB on composite tasks, and reduces composite LPIPS from 0.235 to 0.130. Iterative collection contributes more than assistance: on composite tasks, collecting rollouts iteratively raises PSNR by 0.96\,dB without assistance (\offline $\rightarrow$ \opsi) and by 1.30\,dB with it (\offasst $\rightarrow$ \method), whereas adding assistance raises PSNR by 0.31\,dB with a single collection round (\offline $\rightarrow$ \offasst) and by 0.65\,dB with iterative collection (\opsi $\rightarrow$ \method). RoboCasa shows the same pattern with smaller margins. Training on rollouts from the current policy is therefore the main driver of prediction quality, and assistance adds further gains on top of it from improved data coverage. These gains are also present on unsuccessful episodes (see Appendix Table~\ref{tab:selected_prediction_outcome}), indicating that \method better predicts the outcomes of failed executions, which the predominantly successful demonstrations rarely cover.

\begin{table}[!ht]
\centering
\small
\setlength{\tabcolsep}{4pt}
\caption{Future prediction on RoboCasa and Composite after executing all 32 predicted actions. PSNR (dB), SSIM, and LPIPS compare predicted and observed images. Switching from a single collection round to iterative collection (\offline$\rightarrow$\opsi, \offasst$\rightarrow$\method) improves every metric more than adding assistance does (\offline$\rightarrow$\offasst, \opsi$\rightarrow$\method), and combining both performs best. Bold and underlining mark the best and second-best values in each column.}
\label{tab:selected_prediction}
\resizebox{\columnwidth}{!}{%
\begin{tabular}{@{}lcccccc@{}}
\toprule
& \multicolumn{3}{c}{RoboCasa} & \multicolumn{3}{c}{Composite} \\
\cmidrule(lr){2-4}\cmidrule(lr){5-7}
Model & PSNR $\uparrow$ & SSIM $\uparrow$ & LPIPS $\downarrow$ & PSNR $\uparrow$ & SSIM $\uparrow$ & LPIPS $\downarrow$ \\
\midrule
\pretrained & 19.83 & 0.772 & 0.173 & 18.32 & 0.748 & 0.222 \\
\extended & 19.82 & 0.772 & 0.190 & 18.57 & 0.753 & 0.235 \\
\offline & 21.28 & 0.796 & 0.147 & 20.52 & 0.786 & 0.171 \\
\offasst & 21.41 & 0.798 & 0.143 & 20.83 & 0.791 & 0.165 \\
\opsi & \underline{21.55} & \underline{0.799} & \underline{0.139} & \underline{21.48} & \underline{0.805} & \underline{0.139} \\
\method & \textbf{21.83} & \textbf{0.803} & \textbf{0.135} & \textbf{22.13} & \textbf{0.811} & \textbf{0.130} \\
\bottomrule
\end{tabular}%
}
\end{table}

\begin{figure*}[!t]
\centering
\includegraphics[width=\linewidth]{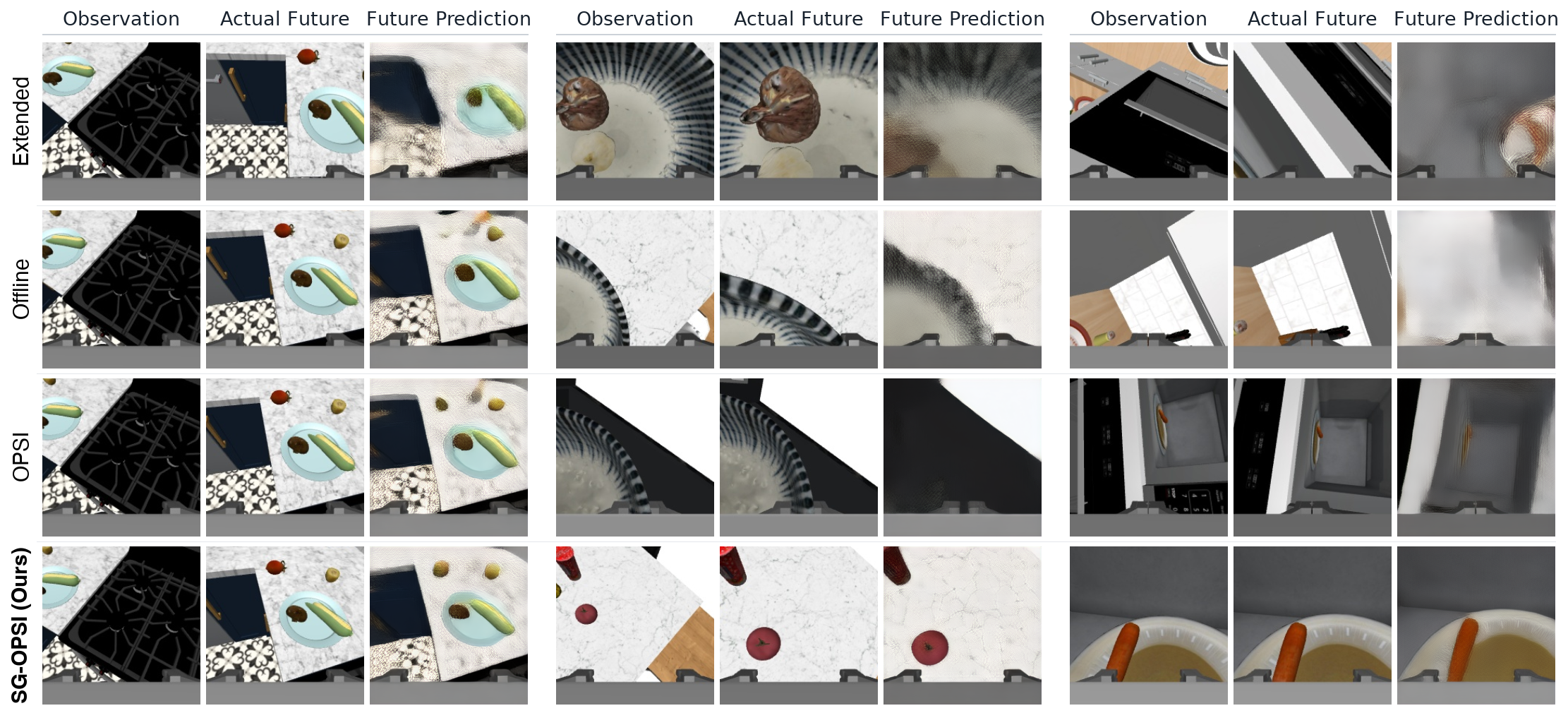}
\caption{Examples of future video prediction. For each model, we show the current observation, the actual observation after executing the 32 predicted actions, and the predicted observation. The first example starts from the same initial state for all models, while the other examples are drawn from each model's own rollouts; the models reach different states during execution. \method preserves task-relevant objects and scene layout with minimal hallucination, whereas the baselines often omit critical objects, even in nearly static scenes.}
\label{fig:qual_future}
\vspace{-3mm}
\end{figure*}

\section{Qualitative Analysis}
In this section, we qualitatively examine the predicted futures and task executions of \method and the baselines.

\subsection{Future prediction}
\cref{fig:qual_future} compares each model’s predicted observation with the actual observation after executing its 32 predicted actions. \method better preserves task-relevant objects and scene layout, with fewer hallucinations. In the first example, where all models start from the same initial state, only \method correctly predicts the objects that appear on the countertop as the arm moves, while the baselines omit them or render non-existent objects. In the remaining examples, drawn from each model’s own rollout, the baselines often omit task-critical objects or collapse into blurry predictions, even in nearly static scenes: in the second example, \extended omits the mushroom in the bowl, which is the target object, although the scene barely changes. Together with \cref{tab:selected_prediction}, this suggests that training on the policy’s own rollouts improves not only pixel-level accuracy but also the task-relevant content in model predictions.

\subsection{Goal recovery and robustness}
We compare \method with \offline, which also trains on policy rollouts but without iterative collection or assistance.

\begin{figure*}[!t]
\centering
\includegraphics[width=\linewidth]{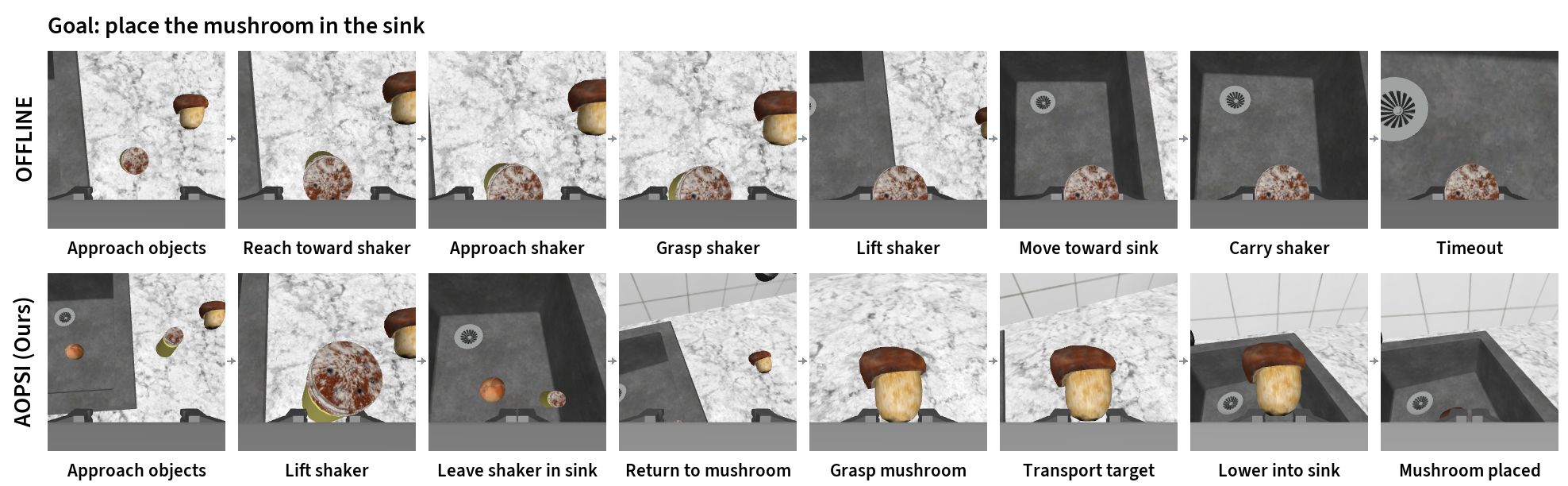}
\par\vspace{6pt}
\includegraphics[width=\linewidth]{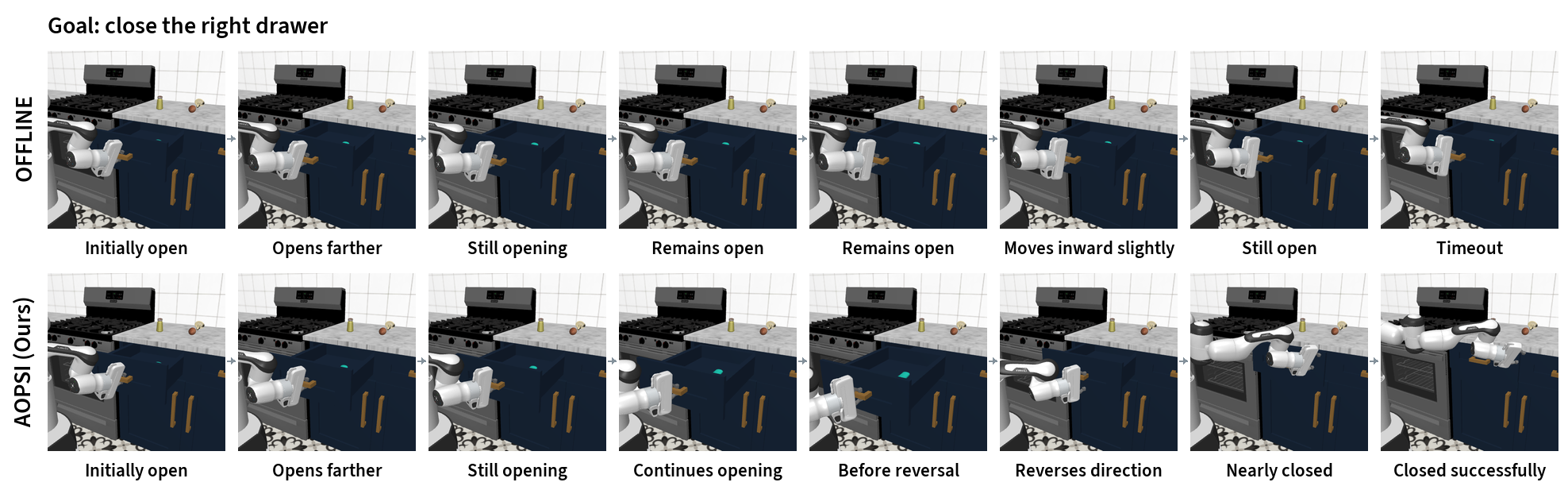}
\caption{Goal-recovery behaviors of \method compared with \offline. \textbf{Top:} Clearing an interfering object. The instruction is to place the mushroom in the sink, with a shaker in the way. \offline incorrectly carries the shaker toward the sink and times out. \method clears the shaker into the sink, then returns to grasp and place the mushroom. Relocating interfering objects is one of the assistive actions used during training. \method performs it at inference without assistance. \textbf{Bottom:} Reversing an incorrect motion. The instruction is to close the right drawer. Both models initially pull the drawer farther open; \offline remains stuck and times out, whereas \method recovers from its own error, reverses direction, and closes the drawer.}
\label{fig:qual_recovery}
\label{fig:qual_drawer}
\end{figure*}

\paragraph{Cleaning up interfering objects.}
\cref{fig:qual_recovery} (top) shows a mushroom placement task with a shaker in the way. \offline grasps the shaker instead, carries it toward the sink, and times out. \method also picks up the shaker, places it in the sink but returns to grab and place the mushroom. Relocating interfering objects is one of the assistive actions used during training, and \method now performs it on its own at inference, without any relocation directive (\cref{sec:diagnosis}).

\paragraph{Reversing an incorrect motion.}
\cref{fig:qual_drawer} (bottom) shows a drawer-closing task. Both \offline and \method initially pull the drawer farther open, moving away from the goal. \offline remains stuck, whereas \method recovers from its own error, reverses direction, and closes the drawer. Unlike \offline, \method is trained on assisted successes for door and drawer failures, in which the arm is repositioned around the handle before the policy completes the task, consistent with its ability to recover from such deviations.

\section{Discussion and Ablation}
This section analyzes the effectiveness of simulator assistance in train data collection, and the robustness of the resulting policy to shifts in the starting state.

\begin{figure}[!t]
\centering
\includegraphics[width=\columnwidth]{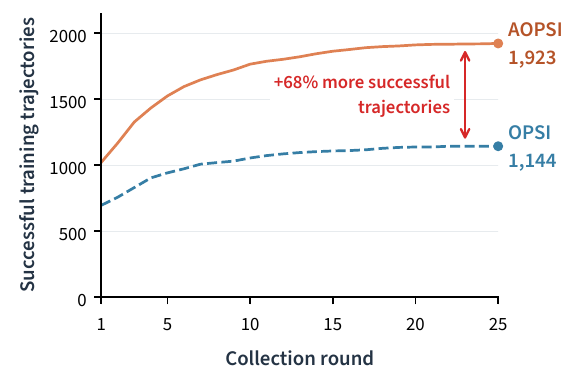}
\vspace{-3mm}
\caption{Cumulative count of successful atomic-task trajectories collected for training, including those from the initial round. After 25 collection rounds, \method collects 1,923 trajectories compared with 1,144 for \opsi, a 68\% increase.}
\vspace{-2mm}
\label{fig:collection_effectiveness}
\end{figure}

\subsection{Effectiveness of Simulator Assistance}
\label{sec:collection_effectiveness}
As shown in~\cref{fig:collection_effectiveness}, simulator assistance substantially increases the number of successful trajectories available for training. In the first round, assistance yields 47\% more successes (1,022 vs.\ 696). Over the remaining rounds, \method collects twice as many new successes as \opsi (901 vs.\ 448), 514 of which come from assisted attempts. \method collects more successful trajectories in nearly every round as well, whereas \opsi’s collection plateaus in the final rounds. The successful trajectories collected in later rounds are particularly informative for the model, since the remaining tasks are those the policy has repeatedly failed and that unassisted retries rarely resolve. This benefit is reflected not only in the final downstream task accuracy but also in the collection rounds. Since the policy is updated between rounds, each round is collected by a stronger policy: evaluated after every round, \method improves steadily while \opsi plateaus (\cref{fig:training_curves}). The improved policy, combined with assistance, then collects more successful trajectories in the next round, resolving further tasks and advancing collection to later atomic tasks. Assisted collection and policy improvement therefore reinforce each other, yielding 68\% more successful trajectories than \opsi after 25 rounds.

\subsection{Simulator Assistance Recovers Failures That Additional Unassisted Retries Cannot}
\label{apdx:rollout_retry_budget}
We examine whether the failures recovered by simulator assistance could instead be recovered by giving the policy more unassisted attempts. If so, assistance would add little beyond a larger attempt budget. We use the initial unassisted pass of \method's collection, in which the pretrained Cosmos Policy succeeds on 600 of the 1,324 stage-1 atomic tasks of the composite training set. We then retry each of the 724 failed stages with the following strategies, named by their total number of unassisted and assisted attempts:
\begin{itemize}
\item \textbf{3 Unassisted:} up to two more unassisted attempts.
\item \textbf{1 Unassisted $+$ 1 Assisted:} one assisted attempt, with the gripper first moved to 5\,cm from the target.
\item \textbf{1 Unassisted $+$ 2 Assisted (\method):} two assisted attempts, with the gripper first moved to 5\,cm and to 10\,cm from the target, as in \method's training collection. This uses the same number of attempts as 3 Unassisted.
\item \textbf{1 Unassisted $+$ 3 Assisted:} up to three assisted attempts, with the gripper moved to 5\,cm and 10\,cm from the target.
\item \textbf{3 Unassisted $+$ 3 Assisted:} the three assisted attempts above, applied only after both unassisted retries fail.
\end{itemize}
When the selected assistance is move back, every assisted attempt returns to the same waypoint, and \method's collection makes a single assisted attempt. Every attempt starts from the saved initial state of the stage.

As shown in Table~\ref{tab:rollout_retry_budget}, with the same budget of three attempts, \method recovers $1.8\times$ as many failures as unassisted retries (166 vs.\ 91). A single assisted attempt already recovers more than two unassisted retries, and recoveries keep growing with more assisted attempts. Even on stages that remain unsolved after three unassisted attempts, assistance recovers more failures than those retries did on all stages, indicating that it reaches states that repeated unassisted sampling does not.

\par\medskip\noindent\begin{minipage}{\columnwidth}
\expandafter\def\csname @captype\endcsname{table}
\centering\small
\caption{Recovery of the 724 stage-1 atomic tasks that fail in the initial unassisted pass of the pretrained policy on the composite training set. Attempts is the maximum total number of attempts, including the initial one; each strategy stops at the first success. With the same budget, \method recovers $1.8\times$ as many failures as unassisted retries, a single assisted attempt outperforms two unassisted retries, and assistance recovers many failures that remain unsolved after three unassisted attempts.}
\label{tab:rollout_retry_budget}
\scriptsize\setlength{\tabcolsep}{2pt}
\begin{tabular*}{\columnwidth}{@{\extracolsep{\fill}}>{\raggedright\arraybackslash}p{0.46\columnwidth}rrr@{}}
\toprule
Strategy & Attempts & Recovered & Recovered (\%) \\
\midrule
3 Unassisted & 3 & 91 & 12.6 \\
1 Unassisted $+$ 1 Assisted & 2 & 115 & 15.9 \\
1 Unassisted $+$ 2 Assisted (\textbf{\method}) & 3 & 166 & 22.9 \\
1 Unassisted $+$ 3 Assisted & 4 & 175 & 24.2 \\
3 Unassisted $+$ 3 Assisted & 6 & \textbf{229} & \textbf{31.6} \\
\bottomrule
\end{tabular*}
\end{minipage}\par\medskip

\begin{figure}[!h]
\centering
\includegraphics[width=0.89\columnwidth]{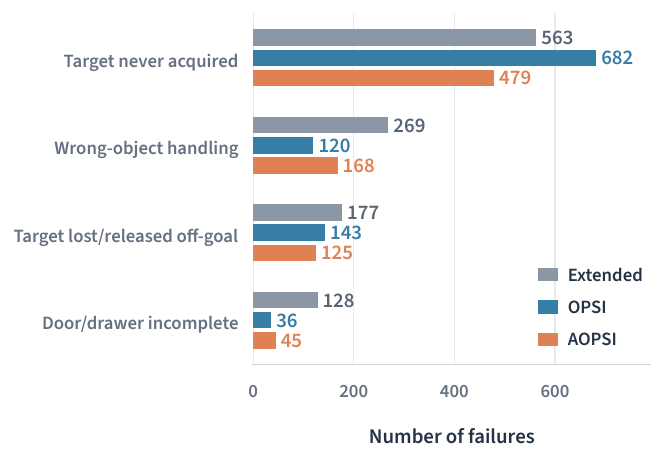}
\caption{Semantic failure categories identified by \sg on the same 1,956 first stage tasks with 16-action execution. Relative to \extended, \method most reduces the categories targeted by assistance: target acquisition, wrong-object handling, and door/drawer operation. Notably, missed target acquisition, the most common failure, becomes less frequent with \method but more with \opsi.}
\vspace{-5mm}
\label{fig:failure_reduction}
\end{figure}

\subsection{Semantic Failure Analysis}
\label{sec:failure_reduction}
Beyond aggregate success rates, \sg allows us to diagnose why each model fails. \cref{fig:failure_reduction} categorizes common failures of \extended, \opsi and \method on the same 1,956 first-stage trials. Relative to \extended, all four failure categories become less frequent with \method, which has the fewest failures across these four categories. Notably, the largest reductions occur precisely in the categories for which we designed assistance (\cref{tab:error_fixes}): missed target acquisition and incomplete door and drawer operations, addressed by arm movement, and wrong-object handling by object relocation.

Unassisted collection reduces wrong-object and door/drawer failures relative to \extended, but does not reduce missed target acquisitions. Without assistance, new successes come only from tasks the policy can already complete, so stages where it fails to reach the target never yield successful trajectories, and \opsi receives no action supervision for them, whereas assistance can supply successful approaches on exactly these stages.

\subsection{Task Success with Value Planning}
\label{sec:value_planning}
Cosmos Policy~\cite{cosmospolicy} reports that planning with its value function improves task success at inference. Since \method trains both components on its own successful and failed rollouts and predicts futures more accurately (Appendix Table~\ref{tab:selected_prediction_outcome}), planning could further improve its success. We therefore evaluate all models with value planning. At each policy call, the model samples 8 candidate action chunks, predicts 3 futures for each candidate and 5 value estimates for each future, and executes the first 16 actions of the highest-value candidate before replanning. Task instructions, success criteria, and step budgets are unchanged.

Table~\ref{tab:value_planning} compares value planning with standard execution. In our setting, planning changes success by less than one point for every model, and \method remains the strongest. Value planning adds little over standard execution while requiring about $50\times$ more computation per policy call, and the gains of \method do not depend on test-time search.

\begin{table}[!htb]
\centering\footnotesize
\setlength{\tabcolsep}{4pt}
\caption{Task success (\%) with standard execution (Std.) and value planning (Plan.), and the change $\Delta$ from planning. Planning samples 8 candidate action chunks per policy call and executes the highest-value candidate. Composite success requires completing the full composition. Best in \textbf{bold}, second best \underline{underlined}.}
\label{tab:value_planning}
\begin{tabular*}{\columnwidth}{@{\extracolsep{\fill}}lcccccc@{}}
\toprule
& \multicolumn{3}{c}{RoboCasa} & \multicolumn{3}{c}{Composite (Full)} \\
\cmidrule(lr){2-4}\cmidrule(lr){5-7}
Model & Std. & Plan. & $\Delta$ & Std. & Plan. & $\Delta$ \\
\midrule
\extended & 65.3 & 64.8 & $-$0.5 & 1.4 & 1.4 & 0.0 \\
\offline & 65.9 & 66.4 & $+$0.5 & 1.4 & 1.6 & $+$0.2 \\
\offasst & \underline{67.7} & \underline{66.8} & $-$0.9 & \underline{1.9} & \underline{1.7} & $-$0.2 \\
\opsi & 64.2 & 63.6 & $-$0.6 & 0.9 & 0.9 & 0.0 \\
\method & \textbf{68.5} & \textbf{69.0} & $+$0.5 & \textbf{3.1} & \textbf{3.2} & $+$0.1 \\
\bottomrule
\end{tabular*}
\end{table}

\subsection{Task Success after Sequential Execution}
WAM training data, including the RoboCasa demonstrations, start each task from a task-specific initial configuration. In a composite task, however, each subsequent task starts from the state left by the policy's own previous execution, which can differ substantially in arm configuration and object locations. To quantify this gap, we compare executing $g^i_2$ directly from $o^i$ (\cref{eq:composite}) and after each model's own successful Stage 1, on 330 matched scene--seed trials where all five models succeed at Stage 1 (\cref{tab:handoff_results}). Every model has lower Stage 2 success after Stage 1, showing that even a successful earlier task can leave an unfavorable starting state. \method achieves the highest success in both conditions and degrades least. This is consistent with its training: because collection is iterative, each later task in its training data starts from the endpoint produced by the current policy, exposing \method to its own policy-induced states and thereby reducing action-exposure bias across task boundaries. In contrast, \offasst also uses assistance but collects only once, so its later-task starts come from another policy's endpoints; its successes drop from 53 to 11 on the same 330 trials, a 79\% relative drop. Substantial degradation nevertheless remains for all models.

\begin{table}[!tb]
\centering
\scriptsize
\caption{Stage 2 success when executing the second atomic task $g^i_2$ directly from the initial scene $o^i$ (\emph{From init.}) and from each model's own successful Stage 1 endpoint (\emph{After Stage 1}), on 330 trials where all five models succeed at Stage 1. \emph{Drop} is the relative decrease. Best in \textbf{bold}, second best \underline{underlined}.}
\label{tab:handoff_results}
\resizebox{\columnwidth}{!}{%
\begin{tabular}{@{}lrrr@{}}
\toprule
Model & From init. (\%) $\uparrow$ & After Stage 1 (\%) $\uparrow$ & Drop (\%) $\downarrow$ \\
\midrule
\extended & 13.33 & 4.24 & 68.18 \\
\offline & \underline{18.18} & 2.12 & 88.33 \\
\offasst & 16.06 & 3.33 & 79.25 \\
\opsi & 17.88 & \underline{5.76} & \underline{67.80} \\
\method & \textbf{20.00} & \textbf{10.00} & \textbf{50.00} \\
\bottomrule
\end{tabular}
}
\vspace{-1mm}
\end{table}

\subsection{Robustness to Initial-State Perturbations}
\label{sec:perturbation_ablation}
We further test robustness to externally imposed shifts by perturbing the initial state before execution. Object perturbations translate the task object horizontally by 2, 5, or 10\,cm in a random direction, preserving its orientation and support; arm perturbations independently offset each arm joint by up to $\pm10^{\circ}$. Invalid perturbations are resampled, and the same perturbations are applied to all models (details in Appendix~\ref{apdx:perturbation_protocol}). \method achieves the highest success under both perturbation types on both benchmarks, followed by \offasst in every column (\cref{tab:perturbation_results}). The margin over \offasst is largest on the first composite task, 6.8 points under object perturbations and 3.8 points under arm perturbations, whereas on RoboCasa the two are within one standard deviation under arm perturbations; iterative collection thus adds robustness beyond what assistance alone provides. Arm perturbations are harder than object perturbations for every model on RoboCasa and on the first composite task, since the policy must first recover from an unfamiliar arm configuration before acting on the task. The gains of \method are preserved under perturbation.

\begin{table}[!hb]
\centering
\scriptsize
\setlength{\tabcolsep}{2pt}
\caption{Task success (\%) under perturbations, mean $\pm$ std over three different seeds. Object and Arm denote object and arm perturbations, respectively. On the composite set, \emph{First} measures first-task success and \emph{Full} requires completing the entire composition. Best in \textbf{bold}, second best \underline{underlined}, per column and perturbation.}
\label{tab:perturbation_results}
\begin{tabular*}{\columnwidth}{@{\extracolsep{\fill}}lcccccc@{}}
\toprule
& \multicolumn{2}{c}{RoboCasa} & \multicolumn{4}{c}{Composite} \\
\cmidrule(lr){2-3}\cmidrule(lr){4-7}
& & & \multicolumn{2}{c}{First} & \multicolumn{2}{c}{Full} \\
\cmidrule(lr){4-5}\cmidrule(lr){6-7}
Model & \shortstack{Object\\perturb.} & \shortstack{Arm\\perturb.} & \shortstack{Object\\perturb.} & \shortstack{Arm\\perturb.} & \shortstack{Object\\perturb.} & \shortstack{Arm\\perturb.} \\
\midrule
\extended & 61.7{\tiny$\pm$1.5} & 55.2{\tiny$\pm$1.1} & 37.1{\tiny$\pm$1.0} & 33.0{\tiny$\pm$1.3} & 1.3{\tiny$\pm$0.2} & 0.8{\tiny$\pm$0.2} \\
\offline & 62.6{\tiny$\pm$1.2} & 56.5{\tiny$\pm$0.7} & 41.3{\tiny$\pm$1.9} & 38.5{\tiny$\pm$1.6} & 1.2{\tiny$\pm$0.3} & 1.2{\tiny$\pm$0.1} \\
\offasst & \underline{64.8}{\tiny$\pm$0.8} & \underline{58.3}{\tiny$\pm$1.4} & \underline{45.0}{\tiny$\pm$1.1} & \underline{43.2}{\tiny$\pm$1.8} & \underline{1.7}{\tiny$\pm$0.2} & \underline{1.8}{\tiny$\pm$0.3} \\
\opsi & 61.3{\tiny$\pm$0.5} & 52.8{\tiny$\pm$1.2} & 41.8{\tiny$\pm$0.6} & 39.8{\tiny$\pm$0.4} & 0.9{\tiny$\pm$0.5} & 1.2{\tiny$\pm$0.3} \\
\method & \textbf{66.1}{\tiny$\pm$1.1} & \textbf{58.8}{\tiny$\pm$0.9} & \textbf{51.8}{\tiny$\pm$2.3} & \textbf{47.0}{\tiny$\pm$1.2} & \textbf{3.0}{\tiny$\pm$0.4} & \textbf{2.3}{\tiny$\pm$0.6} \\
\bottomrule
\end{tabular*}
\end{table}

\section{Conclusion}
We introduce \methodfull, an iterative training pipeline for World Action Models that collects successful rollouts with scene-graph-guided simulator assistance, without requiring additional human demonstrations or a teacher model. Assistance substantially expands the collected successful trajectories, which translates into quantitative gains: under the same training budget as continued training on RoboCasa data, \method improves success by 3.2 points on RoboCasa and 15.6 points on the first composite task, more than doubles full-composition success, and raises future-prediction PSNR by up to 3.56\,dB. Qualitatively, it better preserves task-relevant objects in its predictions and recovers from errors such as interfering objects and incorrect motions, and it remains the most robust under sequential execution and perturbations. We believe \method can be extended to other WAMs or VLA models, and to real-world training with perception-based scene graphs and assistance, which we leave for future work.

\clearpage
\newpage
\section*{Acknowledgments}
This work was supported in part by NSF IIS2404180, National Research Foundation of Korea (NRF) grant (MSIT) (RS-2026-25522067) and Institute of Information \& communications Technology Planning\& Evaluation (IITP) grants funded by the Korea government (MSIT) (No. 2022-0-00871, Development of AI Autonomy and Knowledge Enhancement for AI Agent Collaboration), (No. RS-2025-2543949. Environment-Aware and Domain-Adaptive Multimodal Embodied AI for Real-World Interaction), and Electronics and Telecommunications Research Institute (ETRI) grant (26CB1200, Development and Application of Science-Specialized Multimodal Foundation Models). The authors would like to thank Jongwon Jeong, Jungtaek Kim, Jisang Park, Anirudh Sundara Rajan and Seonghyeon Ye for helpful feedback and discussion.

\section*{LLM Usage Statement}
The authors used GPT-6.1 Sol and Claude Opus 5.5 to assist with code generation, experiment execution, outlining the figures, and polishing the text. All research ideas, experiments, results, and analyses are our own, and the authors reviewed, verified, and polished all LLM-assisted text, figures and code.

{
    \small
    \bibliographystyle{ieeenat_fullname}
    \bibliography{main}

@String(CVPR = {CVPR})

@String(ICCV = {ICCV})

@String(NIPS = {NeurIPS})

@String(TIP = {IEEE TIP})

@String(ICLR = {ICLR})

@String(CoRL = {CoRL})

@String(RSS = {RSS})

@String(AISTATS = {AISTATS})

@String(ICML = {ICML})

@String(ICRA = {ICRA})

@String(IROS = {IROS})

@String(RAL = {IEEE Robot. Autom. Lett.})

@String(CoRLAgenticW = {CoRL Worksh. Agentic Robotics})

@inproceedings{scale_distll,
  title     = {Scaling Up and Distilling Down: Language-Guided Robot Skill Acquisition},
  author    = {Ha, Huy and Florence, Pete and Song, Shuran},
  booktitle = CoRL,
  pages     = {3766--3777},
  year      = {2023},
  url       = {https://proceedings.mlr.press/v229/ha23a.html}
}

@inproceedings{cosmospolicy,
  title     = {{Cosmos Policy}: Fine-Tuning Video Models for Visuomotor Control and Planning},
  author    = {Kim, Moo Jin and Gao, Yihuai and Lin, Tsung-Yi and Lin, Yen-Chen and Ge, Yunhao and Lam, Grace and Liang, Percy and Song, Shuran and Liu, Ming-Yu and Finn, Chelsea and Gu, Jinwei},
  booktitle = ICLR,
  pages     = {71531--71552},
  year      = {2026},
  url       = {https://proceedings.iclr.cc/paper_files/paper/2026/hash/748becc400a57c0e31cfe6a2e7951467-Abstract-Conference.html}
}

@inproceedings{dreamzero,
  title     = {World Action Models are Zero-shot Policies},
  author    = {Seonghyeon Ye and Yunhao Ge and Kaiyuan Zheng and Shenyuan Gao and Sihyun Yu and George Kurian and Suneel Indupuru and You Liang Tan and Chuning Zhu and Jiannan Xiang and Ayaan Malik and Kyungmin Lee and William Liang and Nadun Ranawaka and Jiasheng Gu and Yinzhen Xu and Guanzhi Wang and Fengyuan Hu and Avnish Narayan and Johan Bjorck and Jing Wang and Gwanghyun Kim and Dantong Niu and Ruijie Zheng and Yuqi Xie and Jimmy Wu and Qi Wang and Ryan Julian and Danfei Xu and Yilun Du and Yevgen Chebotar and Scott Reed and Jan Kautz and Yuke Zhu and Linxi "Jim" Fan and Joel Jang},
  booktitle = CoRL,
  year      = {2026},
  url={https://arxiv.org/abs/2602.15922},
}

@inproceedings{dagger,
  title     = {A Reduction of Imitation Learning and Structured Prediction to No-Regret Online Learning},
  author    = {Ross, Stephane and Gordon, Geoffrey and Bagnell, Drew},
  booktitle = AISTATS,
  publisher = {PMLR},
  pages     = {627--635},
  year      = {2011},
  url       = {https://proceedings.mlr.press/v15/ross11a.html}
}

@inproceedings{opd,
  title     = {On-Policy Distillation of Language Models: Learning from Self-Generated Mistakes},
  author    = {Agarwal, Rishabh and Vieillard, Nino and Zhou, Yongchao and Stanczyk, Piotr and Ramos Garea, Sabela and Geist, Matthieu and Bachem, Olivier},
  booktitle = ICLR,
  pages     = {21246--21263},
  year      = {2024},
  url       = {https://proceedings.iclr.cc/paper_files/paper/2024/hash/5be69a584901a26c521c2b51e40a4c20-Abstract-Conference.html}
}

@inproceedings{mimicgen,
  title     = {MimicGen: A Data Generation System for Scalable Robot Learning using Human Demonstrations},
  author    = {Mandlekar, Ajay and Nasiriany, Soroush and Wen, Bowen and Akinola, Iretiayo and Narang, Yashraj and Fan, Linxi and Zhu, Yuke and Fox, Dieter},
  booktitle = CoRL,
  pages     = {1820--1864},
  year      = {2023},
  url       = {https://proceedings.mlr.press/v229/mandlekar23a.html}
}

@inproceedings{robocasa,
  author    = {Soroush Nasiriany AND Abhiram Maddukuri AND Lance Zhang AND Adeet Parikh AND Aaron Lo AND Abhishek Joshi AND Ajay Mandlekar AND Yuke Zhu}, 
  title     = {{RoboCasa: Large-Scale Simulation of Household Tasks for Generalist Robots}}, 
  booktitle = RSS,
  year      = {2024},
  doi       = {10.15607/RSS.2024.XX.050},
  url       = {https://roboticsproceedings.org/rss20/p050.html}
}

@inproceedings{unipi,
  title     = {Learning Universal Policies via Text-Guided Video Generation},
  author    = {Du, Yilun and Yang, Sherry and Dai, Bo and Dai, Hanjun and Nachum, Ofir and Tenenbaum, Josh and Schuurmans, Dale and Abbeel, Pieter},
  booktitle = NIPS,
  volume    = {36},
  pages     = {9156--9172},
  year      = {2023},
  doi       = {10.52202/075280-0403},
  url       = {https://proceedings.neurips.cc/paper_files/paper/2023/hash/1d5b9233ad716a43be5c0d3023cb82d0-Abstract-Conference.html}
}

@inproceedings{roboturk,
  title     = {ROBOTURK: A Crowdsourcing Platform for Robotic Skill Learning through Imitation},
  author    = {Mandlekar, Ajay and Zhu, Yuke and Garg, Animesh and Booher, Jonathan and Spero, Max and Tung, Albert and Gao, Julian and Emmons, John and Gupta, Anchit and Orbay, Emre and Savarese, Silvio and Fei-Fei, Li},
  booktitle = CoRL,
  year      = {2018},
  pages     = {879--893},
  url       = {https://proceedings.mlr.press/v87/mandlekar18a.html}
}

@inproceedings{droid,
  title     = {{DROID: A Large-Scale In-The-Wild Robot Manipulation Dataset}},
  author    = {Alexander Khazatsky AND Karl Pertsch AND Suraj Nair AND Ashwin Balakrishna AND Sudeep Dasari AND Siddharth Karamcheti AND Soroush Nasiriany AND Mohan Kumar Srirama AND Lawrence Yunliang Chen AND Kirsty Ellis AND Peter David Fagan AND Joey Hejna AND Masha Itkina AND Marion Lepert AND Yecheng Jason Ma AND Patrick Tree Miller AND Jimmy Wu AND Suneel Belkhale AND Shivin Dass AND Huy Ha AND Arhan Jain AND Abraham Lee AND Youngwoon Lee AND Marius Memmel AND Sungjae Park AND Ilija Radosavovic AND Kaiyuan Wang AND Albert Zhan AND Kevin Black AND Cheng Chi AND Kyle Beltran Hatch AND Shan Lin AND Jingpei Lu AND Jean Mercat AND Abdul Rehman AND Pannag R Sanketi AND Archit Sharma AND Cody Simpson AND Quan Vuong AND Homer Rich Walke AND Blake Wulfe AND Ted Xiao AND Jonathan Heewon Yang AND Arefeh Yavary AND Tony Z. Zhao AND Christopher Agia AND Rohan Baijal AND Mateo Guaman Castro AND Daphne Chen AND Qiuyu Chen AND Trinity Chung AND Jaimyn Drake AND Ethan Paul Foster AND Jensen Gao AND David Antonio Herrera AND Minho Heo AND Kyle Hsu AND Jiaheng Hu AND Donovon Jackson AND Charlotte Le AND Yunshuang Li AND Roy Lin AND Zehan Ma AND Abhiram Maddukuri AND Suvir Mirchandani AND Daniel Morton AND Tony Nguyen AND Abigail O'Neill AND Rosario Scalise AND Derick Seale AND Victor Son AND Stephen Tian AND Emi Tran AND Andrew E. Wang AND Yilin Wu AND Annie Xie AND Jingyun Yang AND Patrick Yin AND Yunchu Zhang AND Osbert Bastani AND Glen Berseth AND Jeannette Bohg AND Ken Goldberg AND Abhinav Gupta AND Abhishek Gupta AND Dinesh Jayaraman AND Joseph J Lim AND Jitendra Malik AND Roberto Martín-Martín AND Subramanian Ramamoorthy AND Dorsa Sadigh AND Shuran Song AND Jiajun Wu AND Michael C. Yip AND Yuke Zhu AND Thomas Kollar AND Sergey Levine AND Chelsea Finn}, 
  booktitle = RSS,
  year      = {2024},
  doi       = {10.15607/RSS.2024.XX.120},
  url       = {https://roboticsproceedings.org/rss20/p120.html}
}

@inproceedings{umi,
  title     = {Universal Manipulation Interface: In-The-Wild Robot Teaching Without In-The-Wild Robots},
  author    = {Chi, Cheng and Xu, Zhenjia and Pan, Chuer and Cousineau, Eric and Burchfiel, Benjamin and Feng, Siyuan and Tedrake, Russ and Song, Shuran},
  booktitle = RSS,
  year      = {2024},
  doi       = {10.15607/RSS.2024.XX.045},
  url       = {https://roboticsproceedings.org/rss20/p045.html}
}

@inproceedings{gr1,
  title     = {Unleashing Large-Scale Video Generative Pre-training for Visual Robot Manipulation},
  author    = {Wu, Hongtao and Jing, Ya and Cheang, Chilam and Chen, Guangzeng and Xu, Jiafeng and Li, Xinghang and Liu, Minghuan and Li, Hang and Kong, Tao},
  booktitle = ICLR,
  year      = {2024},
  pages     = {10641--10662},
  url       = {https://proceedings.iclr.cc/paper_files/paper/2024/hash/2c37c5bcef24b9541550261dcd63261b-Abstract-Conference.html}
}

@inproceedings{ross2010,
  title     = {Efficient Reductions for Imitation Learning},
  author    = {Ross, Stephane and Bagnell, Andrew},
  booktitle = AISTATS,
  year      = {2010},
  pages     = {661--668},
  url       = {https://proceedings.mlr.press/v9/ross10a.html}
}

@inproceedings{dart,
  title     = {DART: Noise Injection for Robust Imitation Learning},
  author    = {Laskey, Michael and Lee, Jonathan and Fox, Roy and Dragan, Anca and Goldberg, Ken},
  booktitle = CoRL,
  year      = {2017},
  pages     = {143--156},
  url       = {https://proceedings.mlr.press/v78/laskey17a.html}
}

@inproceedings{thriftydagger,
  title     = {{ThriftyDAgger}: Budget-Aware Novelty and Risk Gating for Interactive Imitation Learning},
  author    = {Hoque, Ryan and Balakrishna, Ashwin and Novoseller, Ellen and Wilcox, Albert and Brown, Daniel S. and Goldberg, Ken},
  booktitle = CoRL,
  year      = {2022},
  pages     = {598--608},
  url       = {https://proceedings.mlr.press/v164/hoque22a.html}
}

@inproceedings{dexmimicgen,
  title     = {{DexMimicGen}: Automated Data Generation for Bimanual Dexterous Manipulation via Imitation Learning},
  author    = {Jiang, Zhenyu and Xie, Yuqi and Lin, Kevin and Xu, Zhenjia and Wan, Weikang and Mandlekar, Ajay and Fan, Linxi Jim and Zhu, Yuke},
  booktitle = ICRA,
  year      = {2025},
  doi       = {10.1109/ICRA55743.2025.11127809},
  url       = {https://ieeexplore.ieee.org/document/11127809}
}

@inproceedings{intervengen,
  title     = {{IntervenGen}: Interventional Data Generation for Robust and Data-Efficient Robot Imitation Learning},
  author    = {Hoque, Ryan and Mandlekar, Ajay and Garrett, Caelan and Goldberg, Ken and Fox, Dieter},
  booktitle = IROS,
  year      = {2024},
  doi       = {10.1109/IROS58592.2024.10801523},
  url       = {https://ieeexplore.ieee.org/document/10801523}
}

@inproceedings{spire,
  title     = {{SPIRE}: Synergistic Planning, Imitation, and Reinforcement Learning for Long-Horizon Manipulation},
  author    = {Zhou, Zihan and Garg, Animesh and Fox, Dieter and Garrett, Caelan Reed and Mandlekar, Ajay},
  booktitle = CoRL,
  year      = {2025},
  pages     = {2347--2371},
  url       = {https://proceedings.mlr.press/v270/zhou25a.html}
}

@inproceedings{recoverychaining,
  title     = {{RecoveryChaining}: Learning Local Recovery Policies for Robust Manipulation},
  author    = {Vats, Shivam and Jha, Devesh K. and Likhachev, Maxim and Kroemer, Oliver and Romeres, Diego},
  booktitle = IROS,
  year      = {2025},
  doi       = {10.1109/IROS60139.2025.11245856},
  url       = {https://ieeexplore.ieee.org/document/11245856}
}

@article{calvin,
  author    = {Mees, Oier and Hermann, Lukas and Rosete-Beas, Erick and Burgard, Wolfram},
  title     = {CALVIN: A Benchmark for Language-Conditioned Policy Learning for Long-Horizon Robot Manipulation Tasks}, 
  journal   = RAL,
  year      = {2022},
  pages     = {7327--7334},
  volume    = {7},
  number    = {3},
  doi       = {10.1109/LRA.2022.3180108},
  url       = {https://ieeexplore.ieee.org/document/9788026}
}

@inproceedings{libero,
  title     = {{LIBERO}: Benchmarking Knowledge Transfer for Lifelong Robot Learning},
  author    = {Liu, Bo and Zhu, Yifeng and Gao, Chongkai and Feng, Yihao and Liu, Qiang and Zhu, Yuke and Stone, Peter},
  booktitle = NIPS,
  year      = {2023},
  pages     = {44776--44791},
  volume    = {36},
  doi       = {10.52202/075280-1939},
  url       = {https://proceedings.neurips.cc/paper_files/paper/2023/hash/8c3c666820ea055a77726d66fc7d447f-Abstract-Datasets_and_Benchmarks.html}
}

@inproceedings{behavior,
  title     = {BEHAVIOR: Benchmark for Everyday Household Activities in Virtual, Interactive, and Ecological Environments},
  author    = {Srivastava, Sanjana and Li, Chengshu and Lingelbach, Michael and Mart\'in-Mart\'in, Roberto and Xia, Fei and Vainio, Kent Elliott and Lian, Zheng and Gokmen, Cem and Buch, Shyamal and Liu, Karen and Savarese, Silvio and Gweon, Hyowon and Wu, Jiajun and Fei-Fei, Li},
  booktitle = CoRL,
  year      = {2022},
  pages     = {477--490},
  url       = {https://proceedings.mlr.press/v164/srivastava22a.html}
}

@inproceedings{robodreamer,
  title     = {{R}obo{D}reamer: Learning Compositional World Models for Robot Imagination},
  author    = {Zhou, Siyuan and Du, Yilun and Chen, Jiaben and Li, Yandong and Yeung, Dit-Yan and Gan, Chuang},
  booktitle = ICML,
  year      = {2024},
  pages     = {61885--61896},
  url       = {https://proceedings.mlr.press/v235/zhou24f.html}
}

@inproceedings{vpp,
  title     = {Video Prediction Policy: A Generalist Robot Policy with Predictive Visual Representations},
  author    = {Hu, Yucheng and Guo, Yanjiang and Wang, Pengchao and Chen, Xiaoyu and Wang, Yen-Jen and Zhang, Jianke and Sreenath, Koushil and Lu, Chaochao and Chen, Jianyu},
  booktitle = ICML,
  year      = {2025},
  pages     = {24328--24346},
  url       = {https://proceedings.mlr.press/v267/hu25g.html}
}

@inproceedings{scenegraph3d,
  title     = {3D Scene Graph: A Structure for Unified Semantics, 3D Space, and Camera},
  author    = {Armeni, Iro and He, Zhi-Yang and Gwak, JunYoung and Zamir, Amir R. and Fischer, Martin and Malik, Jitendra and Savarese, Silvio},
  booktitle = ICCV,
  year      = {2019},
  url       = {https://openaccess.thecvf.com/content_ICCV_2019/html/Armeni_3D_Scene_Graph_A_Structure_for_Unified_Semantics_3D_Space_ICCV_2019_paper.html}
}

@inproceedings{sayplan,
  title     = {SayPlan: Grounding Large Language Models using 3D Scene Graphs for Scalable Robot Task Planning},
  author    = {Rana, Krishan and Haviland, Jesse and Garg, Sourav and Abou-Chakra, Jad and Reid, Ian and Suenderhauf, Niko},
  booktitle = CoRL,
  year      = {2023},
  pages     = {23--72},
  url       = {https://proceedings.mlr.press/v229/rana23a.html}
}

@inproceedings{codeaspolicies,
  title     = {Code as Policies: Language Model Programs for Embodied Control},
  author    = {Liang, Jacky and Huang, Wenlong and Xia, Fei and Xu, Peng and Hausman, Karol and Ichter, Brian and Florence, Pete and Zeng, Andy},
  booktitle = ICRA,
  year      = {2023},
  doi       = {10.1109/ICRA48891.2023.10160591},
  url       = {https://ieeexplore.ieee.org/document/10160591}
}

@inproceedings{agenticwam,
  title     = {Agentic World Action Model},
  author    = {Zhuoyang Liu and Dantong Niu and Botong Zhang and Boning Shao and Jing Wang and Ruijie Zheng and Yuvan Sharma and Runyu Lu and Jiaming Liu and Renrui Zhang and Roei Herzig and Yutong Bai and Ken Goldberg and Danfei Xu and Yuke Zhu and Guanzhi Wang and Linxi "Jim" Fan and Trevor Darrell},
  booktitle = CoRLAgenticW,
  year      = {2026},
  url       = {https://openreview.net/forum?id=RgpYrdqaFM}
}

@inproceedings{aspire,
  title     = {{ASPIRE}: Agentic Skills Discovery for Robotics},
  author    = {Runyu Lu and Yubo Wu and Ethan Kou and Haotian Lin and Letian Fu and Wenli Xiao and Ajay Mandlekar and Yinzhen Xu and Guanya Shi and Ken Goldberg and Ang Chen and Mosharaf Chowdhury and Jan Kautz and Yuke Zhu and Linxi "Jim" Fan and Guanzhi Wang},
  booktitle = CoRLAgenticW,
  year      = {2026},
  url       = {https://openreview.net/forum?id=LDd7VM2doA}
}

@inproceedings{selfforcing,
  title       = {Self Forcing: Bridging the Train-Test Gap in Autoregressive Video Diffusion},
  author      = {Huang, Xun and Li, Zhengqi and He, Guande and Zhou, Mingyuan and Shechtman, Eli},
  booktitle   = NIPS,
  year        = {2025},
  pages       = {167283--167308},
  doi         = {10.52202/085713-5576},
  url         = {https://proceedings.neurips.cc/paper_files/paper/2025/file/f4823f831af67a3ef15e41a85434422a-Paper-Conference.pdf},
  volume      = {38}
}

@inproceedings{diffusionforcing,
  title       = {Diffusion Forcing: Next-token Prediction Meets Full-Sequence Diffusion},
  author      = {Chen, Boyuan and Mart\'{\i} Mons\'{o}, Diego and Du, Yilun and Simchowitz, Max and Tedrake, Russ and Sitzmann, Vincent},
  booktitle   = NIPS,
  year        = {2024},
  pages       = {24081--24125},
  doi         = {10.52202/079017-0759},
  url         = {https://proceedings.neurips.cc/paper_files/paper/2024/file/2aee1c4159e48407d68fe16ae8e6e49e-Paper-Conference.pdf},
  volume      = {37}
}

@article{wan,
  title         = {Wan: Open and Advanced Large-Scale Video Generative Models}, 
  author        = {Team Wan and Ang Wang and Baole Ai and Bin Wen and Chaojie Mao and Chen-Wei Xie and Di Chen and Feiwu Yu and Haiming Zhao and Jianxiao Yang and Jianyuan Zeng and Jiayu Wang and Jingfeng Zhang and Jingren Zhou and Jinkai Wang and Jixuan Chen and Kai Zhu and Kang Zhao and Keyu Yan and Lianghua Huang and Mengyang Feng and Ningyi Zhang and Pandeng Li and Pingyu Wu and Ruihang Chu and Ruili Feng and Shiwei Zhang and Siyang Sun and Tao Fang and Tianxing Wang and Tianyi Gui and Tingyu Weng and Tong Shen and Wei Lin and Wei Wang and Wei Wang and Wenmeng Zhou and Wente Wang and Wenting Shen and Wenyuan Yu and Xianzhong Shi and Xiaoming Huang and Xin Xu and Yan Kou and Yangyu Lv and Yifei Li and Yijing Liu and Yiming Wang and Yingya Zhang and Yitong Huang and Yong Li and You Wu and Yu Liu and Yulin Pan and Yun Zheng and Yuntao Hong and Yupeng Shi and Yutong Feng and Zeyinzi Jiang and Zhen Han and Zhi-Fan Wu and Ziyu Liu},
  year          = {2025},
  journal       = {arXiv preprint arXiv:2503.20314},
  url           = {https://arxiv.org/abs/2503.20314},
}

@inproceedings{exposure-bias,
  title     = {Sequence Level Training with Recurrent Neural Networks},
  author    = {Ranzato, Marc'Aurelio and Chopra, Sumit and Auli, Michael and Zaremba, Wojciech},
  booktitle = ICLR,
  year      = {2016},
  url       = {https://michaelauli.github.io/papers/iclr2016_mixer.pdf}
}

@inproceedings{chunk,
  title     = {Learning Fine-Grained Bimanual Manipulation with Low-Cost Hardware},
  author    = {Zhao, Tony Z. and Kumar, Vikash and Levine, Sergey and Finn, Chelsea},
  booktitle = RSS,
  year      = {2023},
  doi       = {10.15607/RSS.2023.XIX.016},
  url       = {https://roboticsproceedings.org/rss19/p016.html}
}

@article{cosmospredict,
  title     = {Cosmos World Foundation Model Platform for Physical AI}, 
  author    = {NVIDIA and Niket Agarwal and Arslan Ali and Maciej Bala and Yogesh Balaji and Erik Barker and Tiffany Cai and Prithvijit Chattopadhyay and Yongxin Chen and Yin Cui and Yifan Ding and Daniel Dworakowski and Jiaojiao Fan and Michele Fenzi and Francesco Ferroni and Sanja Fidler and Dieter Fox and Songwei Ge and Yunhao Ge and Jinwei Gu and Siddharth Gururani and Ethan He and Jiahui Huang and Jacob Huffman and Pooya Jannaty and Jingyi Jin and Seung Wook Kim and Gergely Klár and Grace Lam and Shiyi Lan and Laura Leal-Taixe and Anqi Li and Zhaoshuo Li and Chen-Hsuan Lin and Tsung-Yi Lin and Huan Ling and Ming-Yu Liu and Xian Liu and Alice Luo and Qianli Ma and Hanzi Mao and Kaichun Mo and Arsalan Mousavian and Seungjun Nah and Sriharsha Niverty and David Page and Despoina Paschalidou and Zeeshan Patel and Lindsey Pavao and Morteza Ramezanali and Fitsum Reda and Xiaowei Ren and Vasanth Rao Naik Sabavat and Ed Schmerling and Stella Shi and Bartosz Stefaniak and Shitao Tang and Lyne Tchapmi and Przemek Tredak and Wei-Cheng Tseng and Jibin Varghese and Hao Wang and Haoxiang Wang and Heng Wang and Ting-Chun Wang and Fangyin Wei and Xinyue Wei and Jay Zhangjie Wu and Jiashu Xu and Wei Yang and Lin Yen-Chen and Xiaohui Zeng and Yu Zeng and Jing Zhang and Qinsheng Zhang and Yuxuan Zhang and Qingqing Zhao and Artur Zolkowski},
  year      = {2025},
  journal   = {arXiv preprint arXiv:2501.03575},
  url       = {https://arxiv.org/abs/2501.03575}, 
}

@article{pddl,
  title     = {PDDL - The Planning Domain Definition Language},
  author    = {Ghallab, Malik and Knoblock, Craig and Wilkins, David and Barrett, Anthony and Christianson, Dave and Friedman, Marc and Kwok, Chung and Golden, Keith and Penberthy, Scott and Smith, David and Sun, Ying and Weld, Daniel},
  year      = {1998},
  month     = {08},
}

@inproceedings{innermonologue,
  title     = {Inner Monologue: Embodied Reasoning through Planning with Language Models},
  author    = {Huang, Wenlong and Xia, Fei and Xiao, Ted and Chan, Harris and Liang, Jacky and Florence, Pete and Zeng, Andy and Tompson, Jonathan and Mordatch, Igor and Chebotar, Yevgen and Sermanet, Pierre and Jackson, Tomas and Brown, Noah and Luu, Linda and Levine, Sergey and Hausman, Karol and Ichter, Brian},
  booktitle = CoRL,
  pages     = {1769--1782},
  year      = {2023},
  url       = {https://proceedings.mlr.press/v205/huang23c.html}
}

@inproceedings{hirobot,
  title     = {Hi Robot: Open-Ended Instruction Following with Hierarchical Vision-Language-Action Models},
  author    = {Shi, Lucy Xiaoyang and Ichter, Brian and Equi, Michael Robert and Ke, Liyiming and Pertsch, Karl and Vuong, Quan and Tanner, James and Walling, Anna and Wang, Haohuan and Fusai, Niccolo and Li-Bell, Adrian and Driess, Danny and Groom, Lachy and Levine, Sergey and Finn, Chelsea},
  booktitle = ICML,
  pages     = {54919--54933},
  year      = {2025},
  url       = {https://proceedings.mlr.press/v267/shi25d.html}
}

@inproceedings{voxposer,
  title     = {VoxPoser: Composable 3D Value Maps for Robotic Manipulation with Language Models},
  author    = {Huang, Wenlong and Wang, Chen and Zhang, Ruohan and Li, Yunzhu and Wu, Jiajun and Fei-Fei, Li},
  booktitle = CoRL,
  pages     = {540--562},
  year      = {2023},
  url       = {https://proceedings.mlr.press/v229/huang23b.html}
}

@inproceedings{reflect,
  title     = {REFLECT: Summarizing Robot Experiences for Failure Explanation and Correction},
  author    = {Liu, Zeyi and Bahety, Arpit and Song, Shuran},
  booktitle = CoRL,
  pages     = {3468--3484},
  year      = {2023},
  url       = {https://proceedings.mlr.press/v229/liu23g.html}
}

@inproceedings{molmobot,
  title     = {{MolmoB0T}: Large-Scale Simulation Enables Zero-Shot Manipulation},
  author    = {Deshpande, Abhay and Guru, Maya and Hendrix, Rose and Jauhri, Snehal
               and Eftekhar, Ainaz and Tripathi, Rohun and Argus, Max
               and Salvador, Jordi and Fang, Haoquan and Wallingford, Matthew
               and Pumacay, Wilbert and Kim, Yejin and Pfeifer, Quinn
               and Lee, Ying-Chun and Wolters, Piper and Rayyan, Omar
               and Zhang, Mingtong and Duan, Jiafei and Farley, Karen
               and Han, Winson and Vanderbilt, Eli and Fox, Dieter
               and Farhadi, Ali and Chalvatzaki, Georgia and Shah, Dhruv
               and Krishna, Ranjay},
  booktitle = CoRL,
  year      = {2026},
  url       = {https://allenai.github.io/MolmoBot/}
}

@inproceedings{lapa,
 author = {Ye, Seonghyeon and Jang, Joel and Jeon, Byeongguk and Joo, Se June and Yang, Jianwei and Peng, Baolin and Mandlekar, Ajay and Tan, Reuben and Chao, Yu-Wei and Lin, Bill Yuchen and Liden, Lars and Lee, Kimin  and Gao, Jianfeng and Zettlemoyer, Luke and Fox, Dieter and Seo, Minjoon},
 booktitle = ICLR,
 pages = {28213--28239},
 title = {Latent Action Pretraining from Videos},
 url = {https://proceedings.iclr.cc/paper_files/paper/2025/file/45d74e190008c7bff2845ffc8e3facd3-Paper-Conference.pdf},
 year = {2025}
}

@article{ssim,
  author  = {Zhou Wang and Bovik, A.C. and Sheikh, H.R. and Simoncelli, E.P.},
  title   = {Image quality assessment: from error visibility to structural similarity}, 
  journal = TIP,
  volume  = {13},
  number  = {4},
  pages   = {600--612},
  year    = {2004},
  url     = {https://doi.org/10.1109/TIP.2003.819861}
}

@inproceedings{lpips,
  title     = {The Unreasonable Effectiveness of Deep Features as a Perceptual Metric},
  author    = {Zhang, Richard and Isola, Phillip and Efros, Alexei A. and Shechtman, Eli and Wang, Oliver},
  booktitle = CVPR,
  pages     = {586--595},
  year      = {2018},
  url       = {https://openaccess.thecvf.com/content_cvpr_2018/html/Zhang_The_Unreasonable_Effectiveness_CVPR_2018_paper.html}
}
}

\appendix
\numberwithin{table}{section}
\counterwithin{figure}{section}
\clearpage
\begingroup
\raggedbottom
\makeatletter
\setlength{\@dblfptop}{0pt}
\setlength{\@dblfpsep}{12pt}
\setlength{\@dblfpbot}{0pt plus 1fil}
\setlength{\@fptop}{0pt}
\renewcommand{\textfraction}{0.15}
\renewcommand{\dblfloatpagefraction}{0.5}
\makeatother
\setcounter{page}{1}
\maketitlesupplementary

\paragraph{Supplementary material contents.}
This supplementary document is structured as follows. Section~\ref{apdx:rel_works} discusses additional related work. Section~\ref{apdx:construction} details the construction of the composite-task benchmark, including object density and initial interactions (Section~\ref{apdx:scene_density}) and the complete task and composition inventory (Section~\ref{apdx:catalog}). Section~\ref{apdx:psg} defines the scene graph predicates and the rules used to diagnose failures. Section~\ref{apdx:assistance} describes the assistive actions and how assisted rollouts are recorded. Section~\ref{apdx:training} provides training details and how the collected training pool evolves over rounds (Table~\ref{apdx:pool_changes}). Section~\ref{apdx:checkpoint_selection} explains checkpoint selection and reports the complete evaluation of every checkpoint. Section~\ref{apdx:additional_evaluation} breaks down composite progress and future prediction and describes the initial-state perturbation protocol. Section~\ref{apdx:assisted_recovery} shows qualitative examples of simulator-assisted recovery.

\section{Additional Related Works}
\label{apdx:rel_works}

\paragraph{Autonomous Data Generation and Recovery.}
To scale dataset collection without additional human teleoperation, MimicGen~\cite{mimicgen} and DexMimicGen~\cite{dexmimicgen} adapt object-centric demonstration segments to new scene configurations, while IntervenGen~\cite{intervengen} synthesizes corrective trajectories from sparse human interventions. Other pipelines combine language-model planning, motion primitives, or task and motion planning to generate offline datasets~\cite{scale_distll,spire}. At a larger scale, MolmoBot~\cite{molmobot} procedurally generates millions of expert trajectories across diverse simulated environments and trains manipulation policies on them by behavior cloning. Like these pipelines, \method generates training data without exhaustive teleoperation, but does so online: each collection round uses the latest WAM, and its successful trajectories update the same policy for the next round. RecoveryChaining~\cite{recoverychaining} learns a recovery policy that acts from the nominal policy's failure state. In \method, we diagnose the completed failed trajectory, restore the atomic stage's starting state, and apply a corrective prefix or object relocation subgoal before continuing with the WAM.

\paragraph{Scene Representations with Predicate Language.}
Symbolic planning languages such as PDDL~\cite{pddl} describe world states as sets of logical predicates over objects. BDDL~\cite{behavior} applies this formalism to embodied household activities, specifying initial and goal conditions with binary and unary predicates such as \texttt{ontop}, \texttt{inside}, and \texttt{open}, and has since been adopted for task specification in LIBERO~\cite{libero}. Structured scene graphs similarly represent object states and spatial relationships for planning~\cite{scenegraph3d,sayplan}. We adapt these formalisms into the RoboCasa benchmark, which evaluates BDDL-style scene predicates from simulator state for automatic semantic failure detection and assistive action selection during rollout collection.

\paragraph{Composite Task Benchmarks.}
To evaluate multi-task manipulation, benchmarks such as CALVIN~\cite{calvin}, LIBERO~\cite{libero}, and RoboCasa~\cite{robocasa} provide diverse composite household tasks. CALVIN chains language instructions in tabletop environments and evaluates policies on sequences of consecutive tasks. LIBERO procedurally generates task suites specified in BDDL, including long-horizon tasks that combine multiple goals. RoboCasa provides large-scale kitchen scenes with thousands of object assets, together with atomic and composite tasks. However, RoboCasa’s composite tasks require mobile base motion, which lies outside the action space of existing WAMs such as Cosmos Policy~\cite{cosmospolicy}. We therefore construct our composite tasks by chaining RoboCasa atomic tasks with a fixed robot base.

\section{Composite Task Construction}
This section provides further details on how the composite task benchmark was created using RoboCasa.
\label{apdx:construction}

\begin{table}[!ht]
\centering\small
\caption{Composite-task dataset statistics. Instances specify scenes and object bindings; distinct sequences count ordered atomic task types. Atomic stages count planned task occurrences, not execution attempts or successes.}
\label{tab:composite_statistics}
\begin{tabular}{@{}lrr@{}}
\hline
 & Train & Evaluation \\
\hline
Atomic task types & 24 & 24 \\
Distinct ordered task-type sequences & 94 & 122 \\
Composite task instances & 1,324 & 652 \\
Total atomic stages & 3,916 & 2,341 \\
Stages per composition & 2--4 & 2--6 \\
\hline
\end{tabular}
\end{table}

\paragraph{Inventory and split interpretation.}
Table~\ref{tab:composite_statistics} summarizes the frozen dataset inventory. Training contains 458 two-stage, 464 three-stage, and 402 four-stage compositions. Evaluation contains 171 two-stage, 157 three-stage, 161 four-stage, 94 five-stage, and 69 six-stage compositions. The union of the splits contains 125 distinct ordered task-type sequences.

\begin{table*}[!t]
\centering\small
\setlength{\tabcolsep}{8pt}
\caption{Object counts and spacing in the initial scenes (mean $\pm$ std across scenes). Each scene is counted once. Of the 1,200 native RoboCasa evaluation scenes, 316 contain a single movable object and are excluded from the distance statistics.}
\label{tab:scene_density}
\begin{tabular}{@{}lrrr@{}}
\toprule
Measurement & RoboCasa evaluation & Composite training & Composite evaluation \\
\midrule
Scenes & 1,200 & 1,324 & 652 \\
Movable objects per scene & $2.52\pm1.09$ & $7.86\pm1.75$ & $8.15\pm1.69$ \\
Movable-object range & 1--4 & 4--11 & 4--11 \\
Scenes used for distances & 884 & 1,324 & 652 \\
Mean pairwise distance (cm) & $52.86\pm25.32$ & $41.40\pm12.80$ & $40.63\pm11.98$ \\
Mean nearest-neighbor distance (cm) & $37.32\pm21.39$ & $14.44\pm4.87$ & $14.40\pm4.85$ \\
Closest-pair distance (cm) & $25.99\pm24.84$ & $6.96\pm3.68$ & $6.44\pm3.71$ \\
\bottomrule
\end{tabular}
\end{table*}

\paragraph{Task programs and scene generation.}
Each composition binds an ordered list of achievable native atomic tasks to specific objects, receptacles, and fixture components in a shared scene. Construction templates include storing several objects before closing a cabinet, clearing a destination before placing another object, transferring objects through a shared receptacle, and manipulating loaded containers. Object identities and bindings persist across stages, and repeated occurrences of a task class may refer to different objects. The robot base remains fixed throughout execution.

We sample assets and scene configurations under the native RoboCasa eligibility rules, using object registry split A for training and split B for evaluation to ensure a fair comparison. Distractors are placed near grasp regions, placement regions, or the workspace boundary; stacking and loaded receptacles introduce movable support relations.
\begin{table}[!t]
\centering\small
\setlength{\tabcolsep}{3pt}
\caption{Distractors and initial physical interactions in composite scenes. Distractors per scene is mean $\pm$ std; other rows give the number (\%) of scenes with the relation, out of 1,324 training and 652 evaluation scenes. A scene can count toward several rows.}
\label{tab:initial_interactions}
\resizebox{\columnwidth}{!}{%
\begin{tabular}{@{}lrr@{}}
\toprule
Measurement & Train & Evaluation \\
\midrule
Distractors per scene & $5.07\pm1.34$ & $5.23\pm1.32$ \\
Movable-object contact & 780 (58.9) & 414 (63.5) \\
Task-target contact & 622 (47.0) & 320 (49.1) \\
Task-target--distractor contact & 73 (5.5) & 32 (4.9) \\
Movable support/containment & 754 (56.9) & 408 (62.6) \\
\bottomrule
\end{tabular}%
}
\end{table}

\paragraph{Initial scene validation.}
Dense object layouts can create unstable contacts at initialization. We screen such cases by letting the simulator advance for at least 10 steps and at most 80 steps before checking whether the objects have settled. The scene passes the check only when every movable object stays below $0.03$\,m/s in linear speed and $0.30$\,rad/s in angular speed for five consecutive steps. 

Scenes are rejected if the simulation produces nonfinite values, objects overlap excessively or fall below the workspace, or required support or containment is missing. Task objects must be within reach of the fixed-base arm and fit inside any required enclosed destination. The first goal must remain unsatisfied at the start of the rollout.

\subsection{Object Density and Initial Interactions}
\label{apdx:scene_density}
Composite scenes are built to be more cluttered than native RoboCasa scenes: distractors are placed near targets and placement regions, so small deviations in the predicted actions can lead to unintended contact. Table~\ref{tab:scene_density} quantifies this. Composite evaluation scenes contain $3.2\times$ as many movable objects as native RoboCasa evaluation scenes ($8.15$ vs.\ $2.52$), and their mean nearest-neighbor distance is 61\% smaller ($14.4$ vs.\ $37.3$\,cm). The two closest objects in a composite scene are typically only 6--7\,cm apart.

Object counts include targets, distractors, and movable receptacles, and exclude the fixtures. We report three spacing statistics: mean pairwise distance (overall spread), mean nearest-neighbor distance (local crowding), and closest-pair distance (the tightest gap in a scene). Distances are measured between 3D object origins, computed per scene, and averaged over scenes with at least two movable objects.

The clutter also means objects are often in contact before the robot moves (Table~\ref{tab:initial_interactions}). In 63.5\% of evaluation scenes, at least two movable objects already touch, and in 62.6\%, one movable object rests on or inside another, as in a loaded receptacle. Moving one object can therefore disturb its neighbors. In the table, \emph{movable-object contact} means any two movable objects touch; \emph{task-target contact} additionally requires one of them to be a task target; \emph{task-target--distractor contact} requires a target to touch a distractor; and \emph{movable support/containment} means one movable object rests on or inside another.

\subsection{Complete Task and Composition Inventory}
\label{apdx:catalog}
Table~\ref{tab:atomic_catalog} lists the 24 atomic task types, and Tables~\ref{tab:sequence_catalog_1}--\ref{tab:sequence_catalog_3} list all ordered sequences. The two splits share 91 sequences. The 31 five- and six-task sequences (C095--C125) appear only in evaluation, and three short sequences (C033, C049, C060) appear only in training. Each sequence is instantiated in multiple scenes, which can differ in objects, assets, object-to-task bindings, and initial layout.

\begin{table}[!tp]
\centering\footnotesize
\setlength{\tabcolsep}{4pt}
\caption{RoboCasa atomic task types in the composite dataset. Train and Eval count how often each task appears across all compositions in the split. Step budget is RoboCasa's maximum number of controls per attempt.}
\label{tab:atomic_catalog}
\begin{tabular*}{\columnwidth}{@{\extracolsep{\fill}}clrrr@{}}
\hline
ID & Native task class & Train & Eval & Step budget \\
\hline
01 & \texttt{CloseDoubleDoor} & 92 & 73 & 700 \\
02 & \texttt{CloseDrawer} & 72 & 39 & 500 \\
03 & \texttt{CloseSingleDoor} & 105 & 65 & 500 \\
04 & \texttt{CoffeePressButton} & 106 & 42 & 300 \\
05 & \texttt{CoffeeServeMug} & 117 & 55 & 600 \\
06 & \texttt{CoffeeSetupMug} & 108 & 45 & 600 \\
07 & \texttt{OpenDoubleDoor} & 158 & 107 & 1000 \\
08 & \texttt{OpenDrawer} & 72 & 38 & 500 \\
09 & \texttt{OpenSingleDoor} & 126 & 88 & 500 \\
10 & \texttt{PnPCabToCounter} & 443 & 276 & 500 \\
11 & \texttt{PnPCounterToCab} & 486 & 267 & 500 \\
12 & \texttt{PnPCounterToMicrowave} & 244 & 106 & 600 \\
13 & \texttt{PnPCounterToSink} & 406 & 255 & 700 \\
14 & \texttt{PnPCounterToStove} & 201 & 123 & 500 \\
15 & \texttt{PnPMicrowaveToCounter} & 169 & 67 & 500 \\
16 & \texttt{PnPSinkToCounter} & 290 & 190 & 500 \\
17 & \texttt{PnPStoveToCounter} & 128 & 90 & 500 \\
18 & \texttt{TurnOffMicrowave} & 64 & 36 & 500 \\
19 & \texttt{TurnOffSinkFaucet} & 69 & 83 & 500 \\
20 & \texttt{TurnOffStove} & 54 & 48 & 500 \\
21 & \texttt{TurnOnMicrowave} & 60 & 36 & 500 \\
22 & \texttt{TurnOnSinkFaucet} & 178 & 118 & 500 \\
23 & \texttt{TurnOnStove} & 109 & 67 & 500 \\
24 & \texttt{TurnSinkSpout} & 59 & 27 & 500 \\
\hline
 & Total planned stages & 3,916 & 2,341 & \\
\hline
\end{tabular*}
\end{table}

\begin{table}[!tp]
\centering\small
\setlength{\tabcolsep}{3pt}
\caption{Ordered task sequences C001--C050. Each sequence lists task IDs from Table~\ref{tab:atomic_catalog} in execution order. Train and Eval give the number of scenes instantiating the sequence; 0 marks a sequence absent from that split.}
\label{tab:sequence_catalog_1}
\resizebox{\columnwidth}{!}{%
\begin{tabular}{@{}rlrr@{\hspace{1em}}rlrr@{}}
\hline
ID & Ordered sequence & Train & Eval & ID & Ordered sequence & Train & Eval \\
\hline
C001 & $01\!\to\!07$ & 7 & 1 & C026 & $18\!\to\!09$ & 7 & 3 \\
C002 & $02\!\to\!08$ & 8 & 2 & C027 & $19\!\to\!16$ & 8 & 4 \\
C003 & $03\!\to\!09$ & 1 & 1 & C028 & $21\!\to\!18$ & 7 & 3 \\
C004 & $04\!\to\!05$ & 8 & 3 & C029 & $22\!\to\!16$ & 8 & 4 \\
C005 & $05\!\to\!06$ & 18 & 9 & C030 & $24\!\to\!13$ & 16 & 2 \\
C006 & $06\!\to\!04$ & 18 & 5 & C031 & $01\!\to\!07\!\to\!10$ & 6 & 3 \\
C007 & $07\!\to\!10$ & 41 & 17 & C032 & $02\!\to\!08\!\to\!02$ & 8 & 3 \\
C008 & $07\!\to\!11$ & 12 & 5 & C033 & $03\!\to\!09\!\to\!10$ & 2 & 0 \\
C009 & $08\!\to\!02$ & 8 & 3 & C034 & $04\!\to\!05\!\to\!06$ & 8 & 3 \\
C010 & $09\!\to\!10$ & 14 & 9 & C035 & $05\!\to\!06\!\to\!04$ & 19 & 7 \\
C011 & $09\!\to\!11$ & 7 & 2 & C036 & $06\!\to\!04\!\to\!05$ & 18 & 6 \\
C012 & $10\!\to\!10$ & 18 & 10 & C037 & $07\!\to\!10\!\to\!10$ & 14 & 4 \\
C013 & $10\!\to\!11$ & 18 & 4 & C038 & $07\!\to\!10\!\to\!11$ & 22 & 12 \\
C014 & $11\!\to\!10$ & 26 & 10 & C039 & $07\!\to\!11\!\to\!11$ & 12 & 2 \\
C015 & $11\!\to\!11$ & 18 & 4 & C040 & $08\!\to\!02\!\to\!08$ & 8 & 1 \\
C016 & $12\!\to\!03$ & 18 & 6 & C041 & $09\!\to\!10\!\to\!10$ & 5 & 4 \\
C017 & $12\!\to\!12$ & 18 & 6 & C042 & $09\!\to\!10\!\to\!11$ & 15 & 7 \\
C018 & $13\!\to\!13$ & 18 & 11 & C043 & $09\!\to\!11\!\to\!11$ & 6 & 3 \\
C019 & $13\!\to\!16$ & 26 & 12 & C044 & $10\!\to\!10\!\to\!11$ & 19 & 6 \\
C020 & $14\!\to\!17$ & 18 & 7 & C045 & $10\!\to\!11\!\to\!01$ & 13 & 3 \\
C021 & $14\!\to\!23$ & 18 & 7 & C046 & $10\!\to\!11\!\to\!03$ & 5 & 1 \\
C022 & $15\!\to\!12$ & 19 & 2 & C047 & $11\!\to\!10\!\to\!11$ & 26 & 9 \\
C023 & $16\!\to\!13$ & 19 & 5 & C048 & $11\!\to\!11\!\to\!01$ & 12 & 4 \\
C024 & $16\!\to\!16$ & 18 & 7 & C049 & $11\!\to\!11\!\to\!03$ & 7 & 0 \\
C025 & $17\!\to\!14$ & 18 & 7 & C050 & $12\!\to\!03\!\to\!21$ & 19 & 5 \\
\hline
\end{tabular}}
\end{table}
\begin{table}[!tp]
\centering\small
\setlength{\tabcolsep}{3pt}
\caption{Ordered task sequences C051--C100, continued from Table~\ref{tab:sequence_catalog_1}. Sequences C095--C100 appear only in evaluation.}
\label{tab:sequence_catalog_2}
\resizebox{\columnwidth}{!}{%
\begin{tabular}{@{}rlrr@{\hspace{1em}}rlrr@{}}
\hline
ID & Ordered sequence & Train & Eval & ID & Ordered sequence & Train & Eval \\
\hline
C051 & $12\!\to\!12\!\to\!15$ & 18 & 7 & C076 & $09\!\to\!11\!\to\!11\!\to\!03$ & 7 & 1 \\
C052 & $13\!\to\!13\!\to\!22$ & 18 & 10 & C077 & $10\!\to\!10\!\to\!11\!\to\!11$ & 18 & 3 \\
C053 & $13\!\to\!16\!\to\!13$ & 26 & 12 & C078 & $11\!\to\!10\!\to\!11\!\to\!01$ & 21 & 8 \\
C054 & $14\!\to\!17\!\to\!14$ & 19 & 7 & C079 & $11\!\to\!10\!\to\!11\!\to\!03$ & 5 & 2 \\
C055 & $14\!\to\!23\!\to\!20$ & 18 & 6 & C080 & $12\!\to\!03\!\to\!21\!\to\!18$ & 18 & 8 \\
C056 & $15\!\to\!12\!\to\!15$ & 18 & 4 & C081 & $12\!\to\!12\!\to\!15\!\to\!15$ & 18 & 9 \\
C057 & $16\!\to\!13\!\to\!22$ & 19 & 5 & C082 & $13\!\to\!13\!\to\!22\!\to\!19$ & 18 & 9 \\
C058 & $16\!\to\!16\!\to\!13$ & 18 & 10 & C083 & $13\!\to\!16\!\to\!13\!\to\!22$ & 25 & 10 \\
C059 & $17\!\to\!14\!\to\!23$ & 19 & 5 & C084 & $14\!\to\!17\!\to\!14\!\to\!23$ & 18 & 7 \\
C060 & $18\!\to\!09\!\to\!15$ & 8 & 0 & C085 & $14\!\to\!23\!\to\!20\!\to\!17$ & 18 & 9 \\
C061 & $19\!\to\!16\!\to\!13$ & 8 & 2 & C086 & $15\!\to\!12\!\to\!15\!\to\!12$ & 18 & 10 \\
C062 & $21\!\to\!18\!\to\!09$ & 8 & 2 & C087 & $16\!\to\!13\!\to\!22\!\to\!19$ & 19 & 10 \\
C063 & $22\!\to\!16\!\to\!13$ & 8 & 1 & C088 & $16\!\to\!16\!\to\!13\!\to\!22$ & 18 & 4 \\
C064 & $24\!\to\!13\!\to\!22$ & 15 & 3 & C089 & $17\!\to\!14\!\to\!23\!\to\!20$ & 18 & 7 \\
C065 & $01\!\to\!07\!\to\!10\!\to\!11$ & 5 & 1 & C090 & $18\!\to\!09\!\to\!15\!\to\!12$ & 8 & 2 \\
C066 & $02\!\to\!08\!\to\!02\!\to\!08$ & 8 & 2 & C091 & $19\!\to\!16\!\to\!13\!\to\!22$ & 8 & 3 \\
C067 & $03\!\to\!09\!\to\!10\!\to\!11$ & 3 & 1 & C092 & $21\!\to\!18\!\to\!09\!\to\!15$ & 8 & 3 \\
C068 & $04\!\to\!05\!\to\!06\!\to\!04$ & 8 & 3 & C093 & $22\!\to\!16\!\to\!13\!\to\!19$ & 8 & 3 \\
C069 & $05\!\to\!06\!\to\!04\!\to\!05$ & 19 & 12 & C094 & $24\!\to\!13\!\to\!22\!\to\!24$ & 14 & 4 \\
C070 & $07\!\to\!10\!\to\!10\!\to\!11$ & 11 & 5 & C095 & $02\!\to\!08\!\to\!02\!\to\!08\!\to\!02$ & 0 & 1 \\
C071 & $07\!\to\!10\!\to\!11\!\to\!01$ & 17 & 12 & C096 & $07\!\to\!10\!\to\!10\!\to\!11\!\to\!11$ & 0 & 5 \\
C072 & $07\!\to\!11\!\to\!11\!\to\!01$ & 11 & 6 & C097 & $07\!\to\!10\!\to\!11\!\to\!01\!\to\!07$ & 0 & 3 \\
C073 & $08\!\to\!02\!\to\!08\!\to\!02$ & 8 & 2 & C098 & $08\!\to\!02\!\to\!08\!\to\!02\!\to\!08$ & 0 & 2 \\
C074 & $09\!\to\!10\!\to\!10\!\to\!11$ & 7 & 1 & C099 & $09\!\to\!10\!\to\!10\!\to\!11\!\to\!11$ & 0 & 2 \\
C075 & $09\!\to\!10\!\to\!11\!\to\!03$ & 20 & 4 & C100 & $09\!\to\!10\!\to\!11\!\to\!03\!\to\!09$ & 0 & 4 \\
\hline
\end{tabular}}
\end{table}
\begin{table}[!tp]
\centering\small
\renewcommand{\arraystretch}{0.95}
\caption{Ordered task sequences C101--C125, continued from Table~\ref{tab:sequence_catalog_2}. All sequences in this table appear only in evaluation.}
\label{tab:sequence_catalog_3}
\begin{tabular*}{\columnwidth}{@{\extracolsep{\fill}}rlrr@{}}
\hline
ID & Ordered sequence & Train & Eval \\
\hline
C101 & $10\!\to\!10\!\to\!11\!\to\!11\!\to\!01$ & 0 & 10 \\
C102 & $10\!\to\!10\!\to\!11\!\to\!11\!\to\!03$ & 0 & 1 \\
C103 & $11\!\to\!10\!\to\!11\!\to\!01\!\to\!07$ & 0 & 5 \\
C104 & $11\!\to\!10\!\to\!11\!\to\!03\!\to\!09$ & 0 & 7 \\
C105 & $12\!\to\!03\!\to\!21\!\to\!18\!\to\!09$ & 0 & 8 \\
C106 & $13\!\to\!13\!\to\!22\!\to\!19\!\to\!16$ & 0 & 7 \\
C107 & $13\!\to\!16\!\to\!13\!\to\!22\!\to\!19$ & 0 & 9 \\
C108 & $14\!\to\!17\!\to\!14\!\to\!23\!\to\!20$ & 0 & 11 \\
C109 & $16\!\to\!13\!\to\!22\!\to\!19\!\to\!16$ & 0 & 6 \\
C110 & $16\!\to\!16\!\to\!13\!\to\!22\!\to\!19$ & 0 & 4 \\
C111 & $17\!\to\!14\!\to\!23\!\to\!20\!\to\!17$ & 0 & 5 \\
C112 & $24\!\to\!13\!\to\!22\!\to\!24\!\to\!19$ & 0 & 4 \\
C113 & $02\!\to\!08\!\to\!02\!\to\!08\!\to\!02\!\to\!08$ & 0 & 1 \\
C114 & $07\!\to\!10\!\to\!10\!\to\!11\!\to\!11\!\to\!01$ & 0 & 4 \\
C115 & $07\!\to\!10\!\to\!11\!\to\!01\!\to\!07\!\to\!10$ & 0 & 6 \\
C116 & $08\!\to\!02\!\to\!08\!\to\!02\!\to\!08\!\to\!02$ & 0 & 3 \\
C117 & $09\!\to\!10\!\to\!10\!\to\!11\!\to\!11\!\to\!03$ & 0 & 2 \\
C118 & $09\!\to\!10\!\to\!11\!\to\!03\!\to\!09\!\to\!10$ & 0 & 4 \\
C119 & $11\!\to\!10\!\to\!11\!\to\!01\!\to\!07\!\to\!10$ & 0 & 7 \\
C120 & $11\!\to\!10\!\to\!11\!\to\!03\!\to\!09\!\to\!10$ & 0 & 3 \\
C121 & $12\!\to\!03\!\to\!21\!\to\!18\!\to\!09\!\to\!15$ & 0 & 7 \\
C122 & $13\!\to\!13\!\to\!22\!\to\!19\!\to\!16\!\to\!16$ & 0 & 10 \\
C123 & $13\!\to\!16\!\to\!13\!\to\!22\!\to\!19\!\to\!16$ & 0 & 9 \\
C124 & $14\!\to\!17\!\to\!14\!\to\!23\!\to\!20\!\to\!17$ & 0 & 10 \\
C125 & $24\!\to\!13\!\to\!22\!\to\!24\!\to\!19\!\to\!16$ & 0 & 3 \\
\hline
\end{tabular*}
\end{table}

\clearpage
\section{Scene Graph and Error Diagnostic Rules}
This section provides further details on the scene graph predicates and the rules used to diagnose failures.
\label{apdx:psg}

\paragraph{Entities and predicates.}
Nodes represent movable objects (e.g., an apple), fixtures and their relevant components (e.g., a cabinet door or a stove burner), and the gripper. Edges are predicates that hold at frame $t$. Unary predicates describe the state of a single entity, such as $\operatorname{open}(\mathrm{door})$ or $\operatorname{toggled\_on}(\mathrm{burner})$. Binary predicates describe a relation between two entities, such as $\operatorname{inside}(\mathrm{apple},\mathrm{cabinet})$ or $\operatorname{grasped}(\mathrm{apple},g)$. Each predicate is evaluated from simulator measurements, such as object poses, contacts, and joint positions, with fixed thresholds; for example, $\operatorname{open}(\mathrm{door})$ is true once the door joint reaches $90\%$ of its travel. Table~\ref{tab:predicates} lists the complete vocabulary. The scene graph is used only for failure diagnosis and assistance during data collection; the WAM never receives it and observes only RGB images, proprioception, and the task instruction.

\begin{table*}[!tp]
\centering\small
\caption{Scene graph predicates. Each predicate is evaluated from simulator measurements at frame $t$. $x$ and $y$ denote scene entities and $g$ the gripper. A predicate whose required measurement is unavailable is marked unknown rather than false.}
\label{tab:predicates}
\begin{tabular}{@{}p{0.23\textwidth}p{0.72\textwidth}@{}}
\hline
Predicate & Definition \\
\hline
\multicolumn{2}{@{}l}{\textbf{\textit{Binary}}} \\
$\operatorname{ontop}(x,y)$ & $x$ rests on $y$, determined from contact location, contact orientation, and support force. \\
$\operatorname{inside}(x,y)$ & The center of $x$ lies within the interior of $y$, given by an annotated volume for fixtures and a geometric enclosure test for movable containers. \\
$\operatorname{touching}(x,y)$ & The simulator reports a contact between $x$ and $y$. \\
$\operatorname{nextto}(x,y)$ & $x$ and $y$ overlap vertically, are side by side along at least one horizontal axis, and their gap is small relative to their sizes. \\
$\operatorname{under}(x,y)$ & The horizontal footprints of $x$ and $y$ overlap, and the center of $x$ is more than $1$\,cm below that of $y$. \\
$\operatorname{left\_of}(x,y)$ & The center of $x$ is more than $1$\,cm to the left of $y$ in the robot base frame. \\
$\operatorname{grasped}(x,g)$ & The simulator's grasp check reports that $g$ holds $x$. \\
\hline
\multicolumn{2}{@{}l}{\textbf{\textit{Unary}}} \\
$\operatorname{open}(x)$ & True if every joint of $x$ reaches at least $90\%$ of its travel for doors or $95\%$ for drawers; false if every joint is at most $5\%$; unknown otherwise. \\
$\operatorname{toggled\_on}(x)$ & The appliance or component $x$ is on, according to its simulator state. \\
$\operatorname{empty}(x)$ & No object rests on $x$ (plates, trays, cutting boards) or lies inside $x$ (enclosed receptacles). \\
$\operatorname{upright}(x)$ & The upright axis of $x$ is within $15^\circ$ of vertical. \\
\hline
\end{tabular}
\end{table*}

\paragraph{Failure definitions.}
To design the simulator assistance, we run pretrained Cosmos Policy on the composite training tasks and group its failures into the categories in Table~\ref{tab:failure_rules}. Each category is defined by a rule over scene graph predicates, so failures can be diagnosed automatically and mapped to an assistive action during collection. The error attribution rules are mutually exclusive, so each failed stage is assigned to exactly one category.

Consider an attempt that spans frames $t\in\{a,\ldots,T\}$, with target object $x$ and gripper $g$. We track whether the gripper holds the target at frame $t$, $\mathrm{Held}(t)$; whether it acquires the target at any point, $\mathrm{Acq}$; and whether it holds a non-target object $y$ at frame $t$, $\mathrm{Other}(t)$:
\begin{align}
 \mathrm{Held}(t)&=\operatorname{grasped}(x,g,t),\\
 \mathrm{Acq}&=\exists t:\mathrm{Held}(t),\\
 \mathrm{Other}(t)&=\exists y\ne x:\operatorname{grasped}(y,g,t)
\end{align}
Wrong-object handling, $\mathrm{Wrong}$, is true when the gripper ends the attempt holding a non-target object, or grasps a non-target object at some point but not the target:
\begin{align}
 \mathrm{Wrong}=\mathrm{Other}(T)\lor\big(\exists t:\mathrm{Other}(t)\land\neg\mathrm{Acq}\big)
\end{align}

The remaining terms describe whether the stage reached its goal and whether the attempt caused side effects. Let $\mathrm{Goal}(t)$ be the task's physical goal condition at frame $t$, listed in Table~\ref{tab:physical_conditions}, and let $\mathrm{Clr}(t)$ be its gripper clearance requirement. $\mathrm{Clr}(t)$ requires the gripper to be more than $0.25$\,m from the target for object tasks and more than $0.15$\,m from the button for microwave and coffee button tasks; for all other tasks, $\mathrm{Clr}(t)$ is true. A stage fails when the goal and clearance are not both satisfied at the end, i.e., $\mathrm{Fail}=\neg(\mathrm{Goal}(T)\land \mathrm{Clr}(T))$. For stove tasks, we also check whether a burner other than the required one $b_\mathrm{req}$ was turned on during the attempt:
\begin{equation}
\begin{split}
\mathrm{WrongBurner}={}&\exists b\ne b_\mathrm{req}:\\
&\neg\operatorname{toggled\_on}(b,a)\land\operatorname{toggled\_on}(b,T).
\end{split}
\end{equation}
The rules in Table~\ref{tab:failure_rules} match all 1,285 failures exactly once and match none of the 696 successful stages.

\begin{table*}[!tp]
\centering\small
\caption{Primary failure definitions and counts among 1,285 failed atomic stages. Object rows apply only to tasks with a bound target object; fixture and control rows use their corresponding task contexts. All abbreviations are expanded in the text and Table~\ref{tab:physical_conditions}.}
\label{tab:failure_rules}
\begin{tabular}{@{}p{0.25\textwidth}rp{0.60\textwidth}@{}}
\hline
Category & Count (\%) & Condition \\
\hline
Target never acquired & 679 (52.84) & Object task: $\mathrm{Fail}\land\neg \mathrm{Wrong}\land\neg \mathrm{Goal}(T)\land\neg \mathrm{Acq}$. \\
Wrong-object handling & 216 (16.81) & Object task: $\mathrm{Fail}\land \mathrm{Wrong}$. \\
Door/drawer incomplete & 135 (10.51) & Door/drawer task: $\neg \mathrm{Goal}(T)$. \\
Target lost or released off-goal & 127 (9.88) & Object task: $\mathrm{Fail}\land\neg \mathrm{Wrong}\land\neg \mathrm{Goal}(T)\land \mathrm{Acq}\land\neg \mathrm{Held}(T)$. \\
Appliance/control incomplete & 81 (6.30) & Stove task: $\neg \mathrm{Goal}(T)\land\neg \mathrm{WrongBurner}$; other appliance/control task: $\neg \mathrm{Goal}(T)$. \\
Target held, delivery incomplete & 19 (1.48) & Object task: $\mathrm{Fail}\land\neg \mathrm{Wrong}\land\neg \mathrm{Goal}(T)\land \mathrm{Held}(T)$. \\
Unintended burner remains active & 16 (1.25) & Stove task: $\mathrm{Fail}\land\neg \mathrm{Goal}(T)\land \mathrm{WrongBurner}$. \\
Hand clearance incomplete & 9 (0.70) & Object task: $\mathrm{Fail}\land\neg \mathrm{Wrong}\land \mathrm{Goal}(T)\land\neg \mathrm{Held}(T)\land\neg \mathrm{Clr}(T)$; button task: $\mathrm{Fail}\land \mathrm{Goal}(T)\land\neg \mathrm{Clr}(T)$. \\
Target held at destination & 3 (0.23) & Object task: $\mathrm{Fail}\land\neg \mathrm{Wrong}\land \mathrm{Goal}(T)\land \mathrm{Held}(T)$. \\
\hline
\end{tabular}
\end{table*}

\paragraph{Failure audit.}
We ran the pretrained policy once on the 1,324 training compositions, which reached 1,981 atomic stages: 696 succeeded and 1,285 failed. The rules in Table~\ref{tab:failure_rules} assign each of the 1,285 failures to exactly one category and assign none of the 696 successes, showcasing the categories are mutually exclusive and cover every failure. We define assistance for the six most common failure categories, which cover 1,257 of the 1,285 failures (97.8\%); the three rarest categories (28 failures) receive no assistance.

\paragraph{Retained requirements.}
In a composite task, executing a later stage can undo the goal of an earlier one, for example by knocking a previously stored object out of the cabinet. We therefore keep checking the goals of earlier stages while later stages execute. An earlier stage $j$ \emph{regresses} during the current attempt if its goal held at the start of the attempt and no longer holds at the end, $\mathrm{Goal}_j(a)\land\neg\mathrm{Goal}_j(T)$, using the conditions in Table~\ref{tab:physical_conditions}. Goals that a later stage is meant to reverse, such as an open drawer that a later stage closes, are not checked. A regression is recorded separately from the current stage's outcome, so it can occur whether the current stage succeeds or fails. The current stage succeeds only if it passes RoboCasa's success check, including gripper clearance. Earlier stages must continue to satisfy their goal conditions, but not gripper clearance, since the gripper may be near an earlier object while working on the current stage. A composite task counts as fully successful only if every stage succeeds and no retained goal has regressed.

\begin{table*}[!tp]
\centering\small
\caption{Expanded physical conditions $\mathrm{Goal}(t)$. Write $K(u,v,t)=\operatorname{touching}(u,v,t)\lor\operatorname{touching}(v,u,t)$, and let $r$ denote the task-bound receiving receptacle. Distance, angle, and normalized joint-travel measurements supplement the predicate vocabulary.}
\label{tab:physical_conditions}
\begin{tabular}{@{}p{0.27\textwidth}p{0.68\textwidth}@{}}
\hline
Task & Physical condition \\
\hline
Counter to cabinet / sink & $\operatorname{inside}(x,\mathrm{cabinet},t)$ / $\operatorname{inside}(x,\mathrm{sink},t)$. \\
Cabinet to counter; coffee serving & $K(x,\mathrm{counter},t)$. \\
Counter to microwave & $K(x,r,t)\land K(r,\mathrm{microwave},t)$. \\
Sink to counter & $K(x,r,t)\land d_{xy}(x,r,t)<0.7\,\mathrm{radius}(r)\land K(r,\mathrm{counter},t)$. \\
Microwave to counter & $K(x,r,t)\land d_{xy}(x,r,t)<0.7\,\mathrm{radius}(r)$. \\
Stove transfers & $K(x,r,t)\land d_{xy}(x,r,t)<0.07\,\mathrm{m}$. \\
Coffee setup & $d_{xy}(x,\mathrm{pouring\ site},t)<0.04\,\mathrm{m}\land |\Delta z(x,\mathrm{pouring\ site},t)|<0.10\,\mathrm{m}$. \\
Door/drawer opening & For every bound joint $j$, normalized travel $q_j(t)\geq0.90$ for doors or $q_j(t)\geq0.95$ for drawers. \\
Door/drawer closing & For every bound joint $j$, $q_j(t)\leq0.05$. \\
Microwave / coffee button & $\operatorname{toggled\_on}(\mathrm{appliance},t)$ for on/serve; $\neg\operatorname{toggled\_on}(\mathrm{microwave},t)$ for off. \\
Faucet on/off & On: $0.40<\mathrm{wrap}(\alpha(t))<\pi$; off: negation of that interval, where $\alpha$ is the handle angle. \\
Selected burner on/off & On: $0.35\leq|\beta(t)|\leq2\pi-0.35$; off: negation of that interval. $\beta$ is the selected knob angle. \\
Spout direction & Left: $\pi\leq\mathrm{wrap}(\alpha(t))\leq11\pi/6$; right: $\pi/6\leq\mathrm{wrap}(\alpha(t))<\pi$. Here $\alpha$ is the spout angle and $\mathrm{wrap}$ maps into $[0,2\pi)$. \\
\hline
\end{tabular}
\end{table*}

\section{Simulator Assistance and Recording}
\label{apdx:assistance}

\begin{table*}[!tp]
\centering\footnotesize
\caption{Assistive actions. $X$ is the bound object, destination, or fixture component. Arm motions keep the current gripper command and are executed through the native robot controls.}
\label{tab:assistive_actions}
\begin{tabular}{@{}p{0.25\textwidth}p{0.70\textwidth}@{}}
\hline
Action & Execution \\
\hline
Move closer to $X$ & Move to a stand-off waypoint near the current position of $X$. \\
Move above $X$ & Move to a waypoint directly above $X$. \\
Move away from $X$ & Retreat to increase the distance from $X$. \\
Move back & Return the arm toward its configuration at the start of the rollout; the rest of the scene is not reset. \\
Relocate an interfering object & The WAM moves the non-target object, then executes the original task. Relocation is complete once the object is on the counter and more than $10$\,cm (collision-box gap) from the target. \\
\hline
\end{tabular}
\end{table*}

This section describes the assistive actions, how they are executed, budgeted, and recorded for training.

\paragraph{Assistive actions.}
Table~\ref{tab:assistive_actions} lists all assistive actions. Approach actions move toward a bound entity: the target object if it is not held, its destination if it is held, or the relevant handle, button, or control for fixture tasks. If another movable object lies within $10$\,cm (collision-box gap) of the bound entity, the selector moves the gripper above it; otherwise, it simply moves the gripper closer to the target object. Move away and move back are used when the measured state calls for a different approach configuration. A region whose geometry is unknown is never treated as clear. The selection logic is deterministic and does not query a language or vision-language model.

\paragraph{Execution and budgets.}
Arm motions are planned as waypoints that respect joint limits and collision geometry, and are executed through the native seven-dimensional action interface (six Cartesian pose commands and one gripper command). The simulator steps normally throughout; neither the robot nor any object is teleported. Move closer, move above, and move away are capped at 100 steps, and move back at 150 steps. At most 100 assistance steps count against the task's step budget $C$: if an assistive motion takes $m$ steps, the policy has $C-\min(100,m)$ steps left to complete the task. Approach actions are tried with offsets of $5$ and $10$\,cm, and move back is tried once; each is followed by a single policy continuation. Every assisted attempt starts from the saved start state of the stage, not from the end of a previous failed attempt. If an assistive motion does not reach its waypoint, we record the pose it actually reached.

\paragraph{Object relocation.}
For wrong-object failures, we relocate the non-target object currently held by the gripper or, if none is held, the non-target object grasped most recently. The same WAM performs the relocation, conditioned on the instruction ``Move the \{object\} to the counter.'' Relocation is skipped only if every non-target object involved is not held and lies more than $10$\,cm from the target. The relocation and the original task each receives one arm-movement assistance, with no further nested assistance. A successful earlier stage is not re-executed for compute efficiency.

\paragraph{Instructions.}
The WAM receives one atomic instruction at a time through its native T5 text encoder; the full list of composite instructions is not given to the model. Each arm-movement assistance has a corresponding directive: ``Move closer to the \{entity\}.'', ``Move above the \{entity\}.'', ``Move away from the \{entity\}.'', or ``Move back.'' During the assistive motion, the recorded instruction is the original task instruction followed by ``First,'' and the directive, for example, ``Pick the apple from the counter and place it in the cabinet. First, move closer to the apple.'' Once the policy resumes, the instruction reverts to the original. The directive only labels the recorded motion, which is still executed by the simulator rather than by the policy following the text.

\paragraph{Recordings and stage retention.}
A recording with $L$ executed steps contains $L+1$ synchronized observations from all cameras, together with proprioception, executed actions, instruction boundaries, scene graph evidence, and stage outcomes. Before each assisted attempt, we restore the full simulator and controller state. If the unassisted attempt succeeds, we keep its recording and final state; otherwise, a successful assisted attempt is kept instead. Successful stages remain fixed in later collection rounds, and the next stage starts from their final state. If no attempt succeeds, collection for that composition stops at the failed stage, and a later round retries it with the updated WAM.

\section{Training and On-policy Updates}
\label{apdx:training}
We use the released RoboCasa Cosmos Policy checkpoint and preserve its native model, VAE encoding, augmentation, noising, normalization, and optimizer implementation~\cite{cosmospolicy}.
The specified update budget and learning-rate schedule are applied continuously across collection rounds.

\paragraph{Native objectives.}
We keep Cosmos Policy's three training objectives and their sampling probabilities. Policy examples (probability $0.5$) use successful trajectories to predict actions, along with future observations, proprioception, and value. Dynamics examples (probability $0.25$) condition on recorded actions to predict future observations, proprioception, and value. Value examples (probability $0.25$) condition on the current state, actions, and future state to predict the discounted return. As in the original recipe, dynamics and value examples are drawn equally from successful and unsuccessful trajectories. These probabilities determine how often each example type is sampled and are not additional loss weights. Actions from unsuccessful trajectories are never used as imitation targets.

\paragraph{Training data.}
The training pool contains the original RoboCasa trajectories (successful and unsuccessful), all successful composite-stage recordings collected so far, and the most recent unsuccessful recordings for stages that have not yet succeeded. Original and collected data use the same objectives and are pooled by outcome, with no source-specific sampling weight. When both the unassisted and assisted attempts at a stage fail, they are treated as a single failure entry: at sampling time, we choose the unassisted or the assisted alternative with equal probability and then sample a recording within it. This keeps assisted collection from doubling the sampling weight of a failed stage. In successful assisted attempts, the assistive motion is used for action supervision along with the rest of the trajectory. Invalid simulator transitions are excluded.

\begin{table}[!tp]
\centering\footnotesize
\caption{Training and collection settings. We follow the default setting of Cosmos Policy's released code.}
\label{tab:training_settings}
\begin{tabular}{@{}lr@{}}
\hline
Setting & Value \\
\hline
Global batch size & 800 \\
Optimizer updates & 40,500 \\
Updates per collection/training block & 1,620 \\
Warmup updates & 1,000 \\
Peak learning rate & $10^{-4}$ \\
First-cycle length & 27,000 updates \\
Learning rate at end of linear decay & $3\times10^{-5}$ \\
Learning rate after cycle transition & $6\times10^{-6}$ \\
Reward discount & $0.99$ \\
Action prediction horizon & 32 \\
Collection execution prefix & 16 \\
\hline
\end{tabular}
\end{table}

\begin{table}[!tp]
\centering\footnotesize
\setlength{\tabcolsep}{5pt}
\caption{Change in the number of collected composite-stage recordings at each refresh. $\Delta$ Success counts newly successful stages, which are kept for the rest of training. $\Delta$ Failure is the net change in the failure pool, holding the latest failed recording for each unfinished stage. A failure is removed when its stage later succeeds, added when a newly reached stage fails, and replaced when a stage fails again. For \method, unassisted and assisted failures of the same stage are counted separately.}
\label{tab:pool_changes}
\begin{tabular}{@{}lrrrr@{}}
\toprule
& \multicolumn{2}{c}{\opsi} & \multicolumn{2}{c}{\method} \\
\cmidrule(lr){2-3}\cmidrule(lr){4-5}
Index $e$ & $\Delta$ Success & $\Delta$ Failure & $\Delta$ Success & $\Delta$ Failure \\
\midrule
0 (initial) & $+696$ & $+1,285$ & $+1,022$ & $+2,420$ \\
\midrule
1 & $+62$ & $-2$ & $+147$ & $-50$ \\
2 & $+73$ & $-10$ & $+159$ & $-62$ \\
3 & $+73$ & $-12$ & $+106$ & $-74$ \\
4 & $+38$ & $-2$ & $+91$ & $-52$ \\
5 & $+31$ & $-6$ & $+71$ & $-30$ \\
6 & $+35$ & $-7$ & $+51$ & $-28$ \\
7 & $+12$ & $-4$ & $+40$ & $-16$ \\
8 & $+11$ & $-3$ & $+35$ & $-14$ \\
9 & $+24$ & $-5$ & $+44$ & $-24$ \\
10 & $+18$ & $-5$ & $+22$ & $-12$ \\
11 & $+13$ & $-2$ & $+15$ & $-8$ \\
12 & $+10$ & $-1$ & $+19$ & $-16$ \\
13 & $+7$ & $-1$ & $+23$ & $-14$ \\
14 & $+5$ & $-1$ & $+19$ & $-8$ \\
15 & $+3$ & $-1$ & $+13$ & $-10$ \\
16 & $+6$ & $-1$ & $+14$ & $-10$ \\
17 & $+11$ & $-2$ & $+8$ & $-6$ \\
18 & $+7$ & $-1$ & $+5$ & $-6$ \\
19 & $+3$ & $0$ & $+8$ & $-4$ \\
20 & $0$ & $0$ & $+4$ & $-4$ \\
21 & $+6$ & $0$ & $+1$ & $0$ \\
22 & $0$ & $0$ & $+2$ & $-4$ \\
23 & $0$ & $0$ & $+1$ & $0$ \\
24 & $0$ & $0$ & $+3$ & $-2$ \\
\bottomrule
\end{tabular}
\end{table}

\paragraph{Training schedule.}
As shown in Table~\ref{tab:training_settings}, we train for 25 blocks of 1,620 optimizer updates. Between blocks, we refresh collection with the latest checkpoint, keeping all previously successful stages. The learning rate warms up to $10^{-4}$ over 1,000 updates, decays linearly to $3\times10^{-5}$ by update 27,000, and then drops to $6\times10^{-6}$ for the remaining updates, following the original cycle schedule. 

\paragraph{Changes in the collected training pool.}
\label{apdx:pool_changes}
Table~\ref{tab:pool_changes} shows how the collected composite-stage pool changes over training for \opsi and \method. Row $0$ is the initial pool collected before the first training block, and rows $1$--$24$ are the refreshes after each block of 1,620 updates. Counts exclude the fixed RoboCasa pool (1,199 successful and 92 unsuccessful trajectories), instruction-boundary segments, and successful stages without recorded actions. In total, \opsi collects 1,144 successful recordings and \method collects 1,923. \method adds new successes at every refresh, whereas \opsi adds none in four of the last five.

\section{Full Evaluation Results}
\label{apdx:checkpoint_selection}
We evaluate all five runs at each of their 25 checkpoints, spaced 1,620 updates apart, and select the checkpoint with the highest average RoboCasa success (16 executed actions, 3,600 trials over three seeds). Composite success, pass@3, and prediction metrics are not used for selection. The selected epochs are 14 for \extended, 19 for \offline and \offasst, and 21 for \opsi and \method (22,680, 30,780, and 34,020 updates). Because selection and reporting use the same RoboCasa evaluation set, we also report the final checkpoint (epoch 25), which involves no selection: \method reaches 67.6\% RoboCasa, 51.3\% first-stage, and 2.9\% full-composition success, compared with 67.2\%, 45.4\%, and 2.1\% for the best baseline in each column.

Tables~\ref{tab:checkpoint_extended}--\ref{tab:checkpoint_aopsi} report task success and prediction metrics for every checkpoint, with the pretrained model as a reference. Success is reported as average [pass@3] in percent, where pass@3 counts a scene as solved if any of its three trials succeeds. Average success uses 3,600 RoboCasa and 1,956 composite trials, and pass@3 uses 1,200 and 652 scenes. Prediction metrics use 32-action execution and are averaged over the three camera viewpoints. Bold marks the best of the 25 checkpoints in each column, with average and pass@3 ranked separately; $\dagger$ marks the selected checkpoint.

\begin{table*}[p]
\centering\small
\setlength{\tabcolsep}{4pt}
\caption{Checkpoint evaluation for \extended. Success (\%) is average [pass@3] with 16 executed actions per call. First and Full denote first-stage and full-composition success. Prediction metrics use the 32-action pass. PSNR is in dB. Bold marks within-run optima. $\dagger$ marks the selected checkpoint.}
\label{tab:checkpoint_extended}
\resizebox{0.94\textwidth}{!}{%
\begin{tabular}{@{}lccc*{6}{r}@{}}
\toprule
& \multicolumn{3}{c}{Task success} & \multicolumn{3}{c}{RoboCasa prediction} & \multicolumn{3}{c}{Composite prediction} \\
\cmidrule(lr){2-4}\cmidrule(lr){5-7}\cmidrule(lr){8-10}
Epoch & RoboCasa & First & Full & PSNR $\uparrow$ & SSIM $\uparrow$ & LPIPS $\downarrow$ & PSNR $\uparrow$ & SSIM $\uparrow$ & LPIPS $\downarrow$ \\
\midrule
Pretrained & 65.7 [73.4] & 41.7 [49.7] & 1.7 [2.5] & 19.83 & 0.7724 & 0.1735 & 18.32 & 0.7476 & 0.2216 \\
\midrule
1 & 61.7 [72.2] & 39.1 \textbf{[50.6]} & 1.3 [2.1] & 19.38 & 0.7658 & 0.2035 & 18.09 & 0.7447 & 0.2485 \\
2 & 59.4 [73.5] & 37.9 [48.8] & 1.0 [2.0] & 19.33 & 0.7544 & 0.2316 & 18.35 & 0.7349 & 0.2727 \\
3 & 60.4 [72.0] & 37.8 [46.8] & 0.9 [1.8] & 19.38 & 0.7640 & 0.2105 & 18.29 & 0.7461 & 0.2499 \\
4 & 62.7 [72.5] & \textbf{40.3} [49.5] & 1.3 [2.0] & 19.58 & 0.7687 & 0.1989 & 18.35 & 0.7482 & 0.2429 \\
5 & 59.9 [71.4] & 37.4 [46.9] & 1.5 [2.6] & 19.56 & 0.7663 & 0.1984 & 18.35 & 0.7462 & 0.2421 \\
6 & 64.1 [73.9] & 36.6 [48.8] & 0.8 [1.7] & 19.77 & 0.7697 & 0.1990 & 18.57 & 0.7490 & 0.2434 \\
7 & 63.5 [73.8] & 38.7 [47.7] & 1.2 [2.5] & 19.88 & 0.7716 & 0.1964 & 18.53 & 0.7503 & 0.2449 \\
8 & 61.9 [72.3] & 37.4 [47.2] & 1.8 \textbf{[3.1]} & 19.55 & 0.7688 & 0.1967 & 18.39 & 0.7513 & 0.2410 \\
9 & 64.8 [74.5] & 40.1 [49.5] & 1.1 [2.3] & 19.79 & 0.7702 & 0.1988 & 18.54 & 0.7496 & 0.2465 \\
10 & 64.4 [73.9] & 38.4 [46.3] & 1.4 [2.6] & 19.82 & 0.7729 & 0.1981 & 18.58 & 0.7545 & 0.2447 \\
11 & 64.8 [73.1] & 39.3 [48.0] & 1.5 [2.3] & 19.81 & 0.7728 & 0.1902 & 18.62 & \textbf{0.7554} & 0.2344 \\
12 & 62.7 [71.2] & 36.9 [45.2] & 1.4 [2.1] & 19.98 & 0.7740 & 0.1863 & \textbf{18.72} & 0.7533 & 0.2327 \\
13 & 63.7 [72.2] & 36.8 [45.9] & 1.6 [2.6] & 19.74 & 0.7668 & 0.1981 & 18.43 & 0.7442 & 0.2460 \\
14$\dagger$ & \textbf{65.3} \textbf{[74.7]} & 37.1 [46.3] & 1.4 [2.3] & 19.82 & 0.7723 & 0.1897 & 18.57 & 0.7532 & 0.2348 \\
15 & 63.5 [71.7] & 37.6 [45.7] & 1.3 [2.3] & 20.00 & 0.7734 & 0.1951 & 18.70 & 0.7525 & 0.2412 \\
16 & 64.9 [73.0] & 39.2 [46.6] & 1.2 [1.8] & 19.97 & 0.7737 & 0.1852 & 18.60 & 0.7526 & 0.2328 \\
17 & 65.1 [71.6] & 39.7 [48.2] & 1.7 [2.3] & 20.02 & 0.7745 & 0.1828 & 18.62 & 0.7529 & 0.2332 \\
18 & 63.5 [70.4] & 38.7 [46.8] & 1.5 [2.5] & \textbf{20.02} & 0.7747 & 0.1813 & 18.62 & 0.7523 & 0.2308 \\
19 & 63.8 [70.2] & 38.8 [46.3] & 1.7 [2.5] & 20.00 & 0.7741 & 0.1828 & 18.64 & 0.7524 & 0.2317 \\
20 & 64.0 [70.2] & 39.3 [46.3] & 1.4 [2.1] & 20.01 & 0.7740 & 0.1801 & 18.66 & 0.7529 & 0.2292 \\
21 & 63.9 [69.6] & 38.8 [46.8] & 1.4 [1.7] & 20.02 & \textbf{0.7747} & 0.1785 & 18.62 & 0.7517 & 0.2296 \\
22 & 63.9 [69.8] & 38.3 [45.2] & 2.1 \textbf{[3.1]} & 19.97 & 0.7747 & \textbf{0.1759} & 18.58 & 0.7524 & \textbf{0.2247} \\
23 & 63.8 [69.8] & 37.4 [45.1] & \textbf{2.1} [2.9] & 20.00 & 0.7738 & 0.1786 & 18.62 & 0.7514 & 0.2286 \\
24 & 64.2 [70.9] & 37.6 [46.3] & 1.6 [2.6] & 19.99 & 0.7738 & 0.1775 & 18.59 & 0.7506 & 0.2276 \\
25 & 63.1 [68.8] & 38.0 [45.2] & \textbf{2.1} \textbf{[3.1]} & 20.01 & 0.7740 & 0.1799 & 18.67 & 0.7524 & 0.2283 \\
\bottomrule
\end{tabular}}
\end{table*}

\begin{table*}[p]
\centering\small
\setlength{\tabcolsep}{4pt}
\caption{Checkpoint evaluation for \offline. Success (\%) is average [pass@3] with 16 executed actions per call. First and Full denote first-stage and full-composition success. Prediction metrics use the 32-action pass. PSNR is in dB. Bold marks within-run optima. $\dagger$ marks the selected checkpoint.}
\label{tab:checkpoint_offline}
\resizebox{0.94\textwidth}{!}{%
\begin{tabular}{@{}lccc*{6}{r}@{}}
\toprule
& \multicolumn{3}{c}{Task success} & \multicolumn{3}{c}{RoboCasa prediction} & \multicolumn{3}{c}{Composite prediction} \\
\cmidrule(lr){2-4}\cmidrule(lr){5-7}\cmidrule(lr){8-10}
Epoch & RoboCasa & First & Full & PSNR $\uparrow$ & SSIM $\uparrow$ & LPIPS $\downarrow$ & PSNR $\uparrow$ & SSIM $\uparrow$ & LPIPS $\downarrow$ \\
\midrule
Pretrained & 65.7 [73.4] & 41.7 [49.7] & 1.7 [2.5] & 19.83 & 0.7724 & 0.1735 & 18.32 & 0.7476 & 0.2216 \\
\midrule
1 & 50.6 [65.5] & 35.3 [47.7] & 1.4 \textbf{[3.2]} & 19.93 & 0.7747 & 0.1914 & 19.48 & 0.7700 & 0.2114 \\
2 & 59.4 [72.0] & 40.8 \textbf{[52.5]} & \textbf{1.7} [3.1] & 20.12 & 0.7744 & 0.1764 & 19.62 & 0.7694 & 0.1930 \\
3 & 53.9 [67.2] & 38.0 [46.9] & 0.9 [1.7] & 20.17 & 0.7766 & 0.1772 & 19.60 & 0.7692 & 0.1958 \\
4 & 60.8 [72.0] & 40.4 [48.8] & 1.2 [2.3] & 20.33 & 0.7801 & 0.1727 & 19.67 & 0.7720 & 0.1947 \\
5 & 60.8 [70.8] & 39.7 [48.3] & 0.9 [1.5] & 20.53 & 0.7829 & 0.1706 & 19.95 & 0.7765 & 0.1896 \\
6 & 57.4 [68.2] & 40.3 [50.5] & 1.2 [2.0] & 20.19 & 0.7778 & 0.1778 & 19.60 & 0.7705 & 0.2008 \\
7 & 62.7 [72.2] & 40.8 [49.2] & 1.1 [1.7] & 20.68 & 0.7861 & 0.1673 & 20.10 & 0.7786 & 0.1892 \\
8 & 63.0 \textbf{[72.5]} & 40.4 [49.7] & 1.3 [2.0] & 20.75 & 0.7863 & 0.1622 & 20.09 & 0.7775 & 0.1848 \\
9 & 62.9 [71.6] & \textbf{43.1} [51.1] & 1.4 [2.0] & 20.68 & 0.7857 & 0.1653 & 20.23 & 0.7805 & 0.1842 \\
10 & 62.7 [72.3] & 39.9 [47.4] & 1.0 [1.4] & 20.72 & 0.7854 & 0.1651 & 20.02 & 0.7765 & 0.1863 \\
11 & 62.2 [71.7] & 40.4 [49.2] & 1.0 [1.4] & 20.94 & 0.7898 & 0.1600 & 20.35 & 0.7818 & 0.1821 \\
12 & 62.9 [70.0] & 41.6 [49.8] & 1.3 [2.0] & 20.92 & 0.7879 & 0.1621 & 20.12 & 0.7767 & 0.1877 \\
13 & 62.3 [70.9] & 41.1 [49.1] & 1.4 [2.3] & 20.81 & 0.7873 & 0.1597 & 20.08 & 0.7776 & 0.1819 \\
14 & 63.7 [70.8] & 42.0 [50.9] & 1.4 [2.3] & 20.97 & 0.7905 & 0.1586 & 20.37 & 0.7819 & 0.1804 \\
15 & 63.1 [70.5] & 41.5 [48.5] & 1.6 [2.6] & 21.07 & 0.7935 & 0.1549 & 20.36 & 0.7840 & 0.1765 \\
16 & 62.9 [70.3] & 41.7 [48.0] & 1.2 [2.1] & 21.08 & 0.7916 & 0.1562 & 20.34 & 0.7818 & 0.1817 \\
17 & 65.6 [71.8] & 41.9 [48.0] & 1.5 [2.1] & 21.25 & 0.7948 & 0.1539 & \textbf{20.53} & 0.7844 & 0.1811 \\
18 & 64.9 [71.5] & 40.4 [46.8] & 1.3 [1.8] & 21.25 & 0.7952 & 0.1477 & 20.51 & 0.7850 & 0.1725 \\
19$\dagger$ & \textbf{65.9} [72.2] & 41.7 [47.5] & 1.4 [2.3] & \textbf{21.28} & \textbf{0.7959} & 0.1466 & 20.52 & 0.7855 & 0.1713 \\
20 & 65.5 [71.5] & 40.4 [46.5] & 1.5 [2.0] & 21.24 & 0.7949 & 0.1483 & 20.48 & 0.7842 & 0.1744 \\
21 & 65.6 [72.0] & 42.6 [48.5] & 1.6 [2.0] & 21.23 & 0.7951 & \textbf{0.1442} & 20.51 & \textbf{0.7860} & \textbf{0.1675} \\
22 & 64.1 [70.1] & 42.5 [47.7] & 1.5 [2.0] & 21.24 & 0.7951 & 0.1462 & 20.50 & 0.7856 & 0.1699 \\
23 & 64.8 [70.7] & 41.8 [47.7] & 1.5 [2.1] & 21.22 & 0.7944 & 0.1458 & 20.45 & 0.7839 & 0.1709 \\
24 & 65.1 [70.9] & 41.6 [47.7] & 1.4 [2.0] & 21.25 & 0.7951 & 0.1446 & 20.51 & 0.7852 & 0.1689 \\
25 & 64.8 [70.9] & 41.7 [48.6] & 1.5 [2.0] & 21.20 & 0.7942 & 0.1449 & 20.47 & 0.7847 & 0.1684 \\
\bottomrule
\end{tabular}}
\end{table*}

\begin{table*}[p]
\centering\small
\setlength{\tabcolsep}{4pt}
\caption{Checkpoint evaluation for \offasst. Success (\%) is average [pass@3] with 16 executed actions per call. First and Full denote first-stage and full-composition success. Prediction metrics use the 32-action pass. PSNR is in dB. Bold marks within-run optima. $\dagger$ marks the selected checkpoint.}
\label{tab:checkpoint_offasst}
\resizebox{0.94\textwidth}{!}{%
\begin{tabular}{@{}lccc*{6}{r}@{}}
\toprule
& \multicolumn{3}{c}{Task success} & \multicolumn{3}{c}{RoboCasa prediction} & \multicolumn{3}{c}{Composite prediction} \\
\cmidrule(lr){2-4}\cmidrule(lr){5-7}\cmidrule(lr){8-10}
Epoch & RoboCasa & First & Full & PSNR $\uparrow$ & SSIM $\uparrow$ & LPIPS $\downarrow$ & PSNR $\uparrow$ & SSIM $\uparrow$ & LPIPS $\downarrow$ \\
\midrule
Pretrained & 65.7 [73.4] & 41.7 [49.7] & 1.7 [2.5] & 19.83 & 0.7724 & 0.1735 & 18.32 & 0.7476 & 0.2216 \\
\midrule
1 & 51.2 [69.4] & 34.8 [49.2] & 0.9 [1.5] & 19.57 & 0.7666 & 0.1950 & 19.04 & 0.7587 & 0.2171 \\
2 & 54.8 [69.1] & 39.2 [50.3] & 1.0 [2.3] & 20.03 & 0.7733 & 0.1808 & 19.89 & 0.7732 & 0.1926 \\
3 & 59.0 [71.8] & 40.2 [53.7] & 1.1 [1.8] & 20.18 & 0.7774 & 0.1803 & 19.79 & 0.7743 & 0.1994 \\
4 & 63.7 [74.3] & \textbf{47.4} \textbf{[57.7]} & 1.3 [2.1] & 20.43 & 0.7806 & 0.1760 & 19.97 & 0.7741 & 0.1954 \\
5 & 62.2 [73.7] & 43.0 [54.8] & 1.2 [2.5] & 20.37 & 0.7812 & 0.1710 & 19.86 & 0.7758 & 0.1893 \\
6 & 59.1 [70.6] & 44.5 [55.4] & 1.4 [3.1] & 20.61 & 0.7844 & 0.1677 & 20.12 & 0.7800 & 0.1830 \\
7 & 63.3 [73.4] & 46.5 [56.9] & 2.2 \textbf{[3.8]} & 20.64 & 0.7851 & 0.1659 & 20.26 & 0.7821 & 0.1824 \\
8 & 63.4 [73.6] & 42.8 [52.5] & 1.1 [1.8] & 20.73 & 0.7847 & 0.1674 & 20.24 & 0.7789 & 0.1894 \\
9 & 65.3 [73.4] & 46.5 [54.6] & 1.4 [2.8] & 20.93 & 0.7891 & 0.1612 & 20.57 & 0.7858 & 0.1767 \\
10 & 64.2 [73.7] & 44.4 [53.4] & 1.2 [2.0] & 20.83 & 0.7888 & 0.1611 & 20.42 & 0.7851 & 0.1779 \\
11 & 66.9 [74.8] & 45.4 [54.0] & 1.3 [1.8] & 20.89 & 0.7901 & 0.1570 & 20.45 & 0.7857 & 0.1763 \\
12 & 66.2 [74.1] & 45.2 [53.2] & 1.6 [2.6] & 21.10 & 0.7913 & 0.1596 & 20.45 & 0.7838 & 0.1806 \\
13 & 65.8 \textbf{[75.6]} & 43.3 [53.2] & 1.6 [2.6] & 21.18 & 0.7925 & 0.1542 & 20.57 & 0.7848 & 0.1742 \\
14 & 65.8 [73.6] & 46.8 [53.4] & \textbf{2.4} [3.2] & 21.26 & 0.7953 & 0.1519 & 20.70 & 0.7897 & 0.1703 \\
15 & 66.6 [73.2] & 47.1 [54.0] & 2.0 [2.9] & 21.27 & 0.7954 & 0.1509 & 20.65 & 0.7877 & 0.1710 \\
16 & 67.3 [74.4] & 47.2 [55.1] & 2.0 [3.4] & 21.28 & 0.7947 & 0.1505 & 20.69 & 0.7882 & 0.1707 \\
17 & 67.2 [74.0] & 45.3 [52.3] & 1.6 [2.6] & 21.38 & 0.7959 & 0.1500 & 20.80 & 0.7890 & 0.1724 \\
18 & 67.2 [73.8] & 45.9 [52.6] & 1.8 [3.1] & 21.41 & 0.7971 & 0.1457 & 20.78 & 0.7901 & 0.1678 \\
19$\dagger$ & \textbf{67.7} [73.3] & 47.1 [54.3] & 1.9 [2.5] & \textbf{21.41} & \textbf{0.7980} & 0.1433 & \textbf{20.83} & \textbf{0.7912} & 0.1650 \\
20 & 67.3 [73.9] & 46.6 [53.2] & 2.0 [2.9] & 21.41 & 0.7977 & 0.1445 & 20.81 & 0.7909 & 0.1662 \\
21 & 67.1 [73.4] & 45.2 [52.1] & 1.9 [2.6] & 21.38 & 0.7969 & 0.1440 & 20.75 & 0.7893 & 0.1669 \\
22 & 66.2 [72.7] & 46.3 [53.7] & 2.0 [2.6] & 21.38 & 0.7969 & \textbf{0.1420} & 20.82 & 0.7911 & \textbf{0.1629} \\
23 & 66.8 [72.7] & 46.7 [54.0] & 1.9 [2.8] & 21.35 & 0.7963 & 0.1440 & 20.76 & 0.7897 & 0.1659 \\
24 & 67.1 [73.2] & 46.3 [53.2] & 1.7 [2.3] & 21.39 & 0.7971 & 0.1436 & 20.78 & 0.7904 & 0.1661 \\
25 & 67.2 [72.7] & 45.4 [52.5] & 1.9 [2.9] & 21.34 & 0.7964 & 0.1426 & 20.73 & 0.7895 & 0.1640 \\
\bottomrule
\end{tabular}}
\end{table*}

\begin{table*}[p]
\centering\small
\setlength{\tabcolsep}{4pt}
\caption{Checkpoint evaluation for \opsi. Success (\%) is average [pass@3] with 16 executed actions per call. First and Full denote first-stage and full-composition success. Prediction metrics use the 32-action pass. PSNR is in dB. Bold marks within-run optima. $\dagger$ marks the selected checkpoint.}
\label{tab:checkpoint_opsi}
\resizebox{0.94\textwidth}{!}{%
\begin{tabular}{@{}lccc*{6}{r}@{}}
\toprule
& \multicolumn{3}{c}{Task success} & \multicolumn{3}{c}{RoboCasa prediction} & \multicolumn{3}{c}{Composite prediction} \\
\cmidrule(lr){2-4}\cmidrule(lr){5-7}\cmidrule(lr){8-10}
Epoch & RoboCasa & First & Full & PSNR $\uparrow$ & SSIM $\uparrow$ & LPIPS $\downarrow$ & PSNR $\uparrow$ & SSIM $\uparrow$ & LPIPS $\downarrow$ \\
\midrule
Pretrained & 65.7 [73.4] & 41.7 [49.7] & 1.7 [2.5] & 19.83 & 0.7724 & 0.1735 & 18.32 & 0.7476 & 0.2216 \\
\midrule
1 & 47.2 [65.0] & 32.0 [43.7] & 0.4 [0.9] & 19.46 & 0.7641 & 0.1989 & 18.95 & 0.7574 & 0.2207 \\
2 & 50.7 [66.8] & 36.6 [49.2] & 1.0 [1.8] & 19.95 & 0.7735 & 0.1869 & 19.53 & 0.7702 & 0.1978 \\
3 & 60.2 [71.5] & 43.4 \textbf{[54.3]} & 1.1 [2.1] & 20.35 & 0.7789 & 0.1736 & 19.91 & 0.7748 & 0.1879 \\
4 & 57.9 [70.5] & 39.5 [50.8] & 1.2 \textbf{[2.5]} & 20.44 & 0.7803 & 0.1672 & 20.13 & 0.7798 & 0.1762 \\
5 & 58.0 [70.0] & 40.2 [50.5] & 0.8 [1.5] & 20.55 & 0.7843 & 0.1674 & 20.34 & 0.7864 & 0.1735 \\
6 & 61.1 \textbf{[73.3]} & 42.9 [51.5] & 0.9 [1.4] & 20.65 & 0.7845 & 0.1653 & 20.37 & 0.7856 & 0.1740 \\
7 & 57.0 [67.2] & 38.4 [47.5] & 1.1 [2.3] & 20.86 & 0.7880 & 0.1661 & 20.72 & 0.7917 & 0.1690 \\
8 & 58.1 [68.7] & 39.2 [46.0] & 0.8 [1.2] & 20.80 & 0.7859 & 0.1662 & 20.67 & 0.7902 & 0.1713 \\
9 & 63.1 [70.7] & 42.4 [51.4] & \textbf{1.4} \textbf{[2.5]} & 20.93 & 0.7894 & 0.1578 & 20.63 & 0.7908 & 0.1647 \\
10 & 61.8 [70.7] & 42.0 [48.8] & 1.1 [2.1] & 21.08 & 0.7921 & 0.1594 & 20.97 & 0.7952 & 0.1643 \\
11 & 61.4 [69.9] & 41.8 [49.5] & 1.2 [1.8] & 21.12 & 0.7921 & 0.1529 & 21.00 & 0.7966 & 0.1550 \\
12 & 57.0 [65.5] & 40.5 [47.2] & 0.9 [1.7] & 20.96 & 0.7890 & 0.1581 & 20.88 & 0.7938 & 0.1593 \\
13 & 62.7 [71.2] & 43.4 [50.3] & 1.0 [1.5] & 21.26 & 0.7948 & 0.1502 & 21.08 & 0.7985 & 0.1531 \\
14 & 60.4 [67.8] & 43.6 [50.2] & 1.1 [1.5] & 21.20 & 0.7940 & 0.1551 & 21.19 & 0.7994 & 0.1566 \\
15 & 61.4 [68.8] & 42.7 [48.9] & 1.2 [1.7] & 21.35 & 0.7965 & 0.1503 & 21.18 & 0.8007 & 0.1532 \\
16 & 60.6 [68.8] & 42.5 [49.1] & 1.0 [1.5] & 21.33 & 0.7950 & 0.1484 & 21.07 & 0.7977 & 0.1531 \\
17 & 62.9 [70.1] & 44.4 [49.7] & 1.1 [1.5] & 21.49 & 0.7981 & 0.1425 & 21.44 & 0.8039 & 0.1438 \\
18 & 63.1 [69.7] & 44.3 [49.5] & 1.1 [1.5] & 21.55 & 0.7988 & 0.1411 & 21.51 & 0.8051 & 0.1411 \\
19 & 63.4 [70.3] & 44.8 [50.6] & 1.0 [1.5] & 21.57 & 0.7995 & 0.1380 & 21.47 & 0.8049 & 0.1384 \\
20 & 63.6 [69.7] & 44.8 [50.8] & 1.1 [1.8] & \textbf{21.59} & \textbf{0.8004} & \textbf{0.1370} & 21.52 & 0.8061 & \textbf{0.1373} \\
21$\dagger$ & \textbf{64.2} [70.8] & 43.8 [49.1] & 0.9 [1.7] & 21.55 & 0.7990 & 0.1394 & 21.48 & 0.8052 & 0.1392 \\
22 & 62.7 [68.8] & 43.8 [49.2] & 0.9 [1.4] & 21.55 & 0.7988 & 0.1402 & 21.48 & 0.8049 & 0.1397 \\
23 & 63.7 [70.7] & 44.2 [49.5] & 1.3 [1.8] & 21.58 & 0.7994 & 0.1384 & 21.49 & 0.8053 & 0.1380 \\
24 & 63.4 [69.6] & 44.7 [49.4] & \textbf{1.4} [2.0] & 21.54 & 0.7981 & 0.1398 & 21.49 & 0.8045 & 0.1400 \\
25 & 63.4 [69.1] & \textbf{45.2} [49.8] & 1.4 [1.7] & 21.56 & 0.7988 & 0.1388 & \textbf{21.53} & \textbf{0.8064} & 0.1374 \\
\bottomrule
\end{tabular}}
\end{table*}

\begin{table*}[p]
\centering\small
\setlength{\tabcolsep}{4pt}
\caption{Checkpoint evaluation for \method. Success (\%) is average [pass@3] with 16 executed actions per call. First and Full denote first-stage and full-composition success. Prediction metrics use the 32-action pass. PSNR is in dB. Bold marks within-run optima. $\dagger$ marks the selected checkpoint.}
\label{tab:checkpoint_aopsi}
\resizebox{0.94\textwidth}{!}{%
\begin{tabular}{@{}lccc*{6}{r}@{}}
\toprule
& \multicolumn{3}{c}{Task success} & \multicolumn{3}{c}{RoboCasa prediction} & \multicolumn{3}{c}{Composite prediction} \\
\cmidrule(lr){2-4}\cmidrule(lr){5-7}\cmidrule(lr){8-10}
Epoch & RoboCasa & First & Full & PSNR $\uparrow$ & SSIM $\uparrow$ & LPIPS $\downarrow$ & PSNR $\uparrow$ & SSIM $\uparrow$ & LPIPS $\downarrow$ \\
\midrule
Pretrained & 65.7 [73.4] & 41.7 [49.7] & 1.7 [2.5] & 19.83 & 0.7724 & 0.1735 & 18.32 & 0.7476 & 0.2216 \\
\midrule
1 & 41.8 [56.6] & 32.0 [44.5] & 0.7 [1.7] & 19.33 & 0.7644 & 0.2081 & 19.03 & 0.7605 & 0.2215 \\
2 & 56.2 [69.9] & 40.5 [55.8] & 1.2 [2.6] & 20.06 & 0.7754 & 0.1859 & 19.93 & 0.7749 & 0.1975 \\
3 & 57.2 [68.5] & 47.6 [58.4] & 1.3 [2.5] & 20.28 & 0.7779 & 0.1770 & 20.36 & 0.7813 & 0.1832 \\
4 & 59.4 [73.2] & 45.3 [57.8] & 1.9 [3.4] & 20.54 & 0.7837 & 0.1680 & 20.37 & 0.7838 & 0.1778 \\
5 & 64.1 [73.8] & 48.2 [59.0] & 1.9 [3.1] & 20.78 & 0.7858 & 0.1664 & 20.57 & 0.7860 & 0.1738 \\
6 & 64.3 [74.3] & 48.4 [60.6] & 2.1 [4.1] & 20.94 & 0.7900 & 0.1608 & 20.97 & 0.7921 & 0.1652 \\
7 & 62.7 [74.2] & 47.9 [57.7] & 1.9 [2.6] & 21.04 & 0.7897 & 0.1598 & 20.90 & 0.7909 & 0.1684 \\
8 & 65.4 [75.4] & 49.5 [59.2] & 1.9 [3.1] & 21.06 & 0.7918 & 0.1548 & 21.11 & 0.7964 & 0.1541 \\
9 & 61.7 [73.0] & 51.3 \textbf{[62.0]} & 2.8 \textbf{[4.3]} & 20.91 & 0.7882 & 0.1591 & 20.93 & 0.7918 & 0.1624 \\
10 & 63.8 [74.6] & 50.2 [59.5] & 2.5 [3.7] & 21.20 & 0.7932 & 0.1499 & 21.19 & 0.7963 & 0.1503 \\
11 & 65.5 [74.9] & 49.5 [58.0] & 2.2 [3.5] & 21.15 & 0.7921 & 0.1539 & 21.16 & 0.7965 & 0.1550 \\
12 & 64.5 [74.1] & 49.6 [58.4] & 2.1 [3.1] & 21.18 & 0.7929 & 0.1549 & 21.22 & 0.7965 & 0.1568 \\
13 & 66.9 [74.9] & \textbf{53.9} \textbf{[62.0]} & 2.6 [3.7] & 21.45 & 0.7974 & 0.1450 & 21.39 & 0.7994 & 0.1479 \\
14 & 66.3 [75.2] & 52.4 [61.7] & 2.5 [3.1] & 21.37 & 0.7955 & 0.1464 & 21.41 & 0.7992 & 0.1480 \\
15 & 66.6 [74.3] & 51.7 [60.0] & 2.7 [4.0] & 21.35 & 0.7963 & 0.1467 & 21.50 & 0.8021 & 0.1451 \\
16 & 67.8 \textbf{[75.6]} & 51.2 [59.5] & 2.5 [3.7] & 21.46 & 0.7978 & 0.1449 & 21.57 & 0.8025 & 0.1449 \\
17 & 67.4 [74.8] & 51.3 [58.0] & 2.5 [3.5] & 21.76 & 0.8022 & 0.1393 & 21.96 & 0.8082 & 0.1368 \\
18 & 67.9 [75.1] & 51.8 [58.7] & 2.9 [3.8] & 21.82 & 0.8032 & 0.1361 & 22.08 & 0.8100 & 0.1325 \\
19 & 67.4 [74.5] & 51.9 [58.6] & 2.7 [3.7] & 21.80 & 0.8031 & 0.1340 & 22.12 & 0.8106 & 0.1292 \\
20 & 67.9 [74.4] & 51.7 [58.1] & \textbf{3.3} \textbf{[4.3]} & 21.80 & 0.8028 & 0.1346 & 22.14 & 0.8111 & 0.1286 \\
21$\dagger$ & \textbf{68.5} [74.7] & 52.7 [59.0] & 3.1 \textbf{[4.3]} & 21.83 & 0.8030 & 0.1347 & 22.13 & 0.8107 & 0.1297 \\
22 & 67.8 [73.7] & 52.2 [58.1] & 2.9 [3.8] & 21.85 & \textbf{0.8037} & \textbf{0.1307} & 22.12 & 0.8109 & \textbf{0.1263} \\
23 & 67.6 [73.4] & 52.3 [58.7] & 3.2 \textbf{[4.3]} & \textbf{21.85} & 0.8031 & 0.1345 & \textbf{22.18} & \textbf{0.8112} & 0.1276 \\
24 & 67.7 [74.0] & 51.9 [58.1] & 2.6 [4.0] & 21.84 & 0.8028 & 0.1355 & 22.10 & 0.8101 & 0.1309 \\
25 & 67.6 [73.3] & 51.3 [56.9] & 2.9 [4.0] & 21.81 & 0.8029 & 0.1319 & 22.08 & 0.8103 & 0.1274 \\
\bottomrule
\end{tabular}}
\end{table*}

\clearpage

\clearpage
\section{Evaluation Breakdowns and Perturbation Protocol}
\label{apdx:additional_evaluation}
This section breaks down composite progress and prediction quality at the selected checkpoints (marked $\dagger$ in Tables~\ref{tab:checkpoint_extended}--\ref{tab:checkpoint_aopsi}) and describes how we perturb initial states. All results use the evaluation protocol of Appendix~\ref{apdx:checkpoint_selection}.

\subsection{Progress through Composite Tasks}
Table~\ref{tab:cumulative_composite_progress} reports the fraction of trials that complete at least $k$ atomic tasks, among all trials whose composition has at least $k$ tasks. Unlike conditional stage success, the denominators are fixed across models, so the rates are directly comparable. \method makes the most progress for $k\leq4$: for example, it completes at least two stages in 187 of 1,956 trials (9.6\%), compared with 86 (4.4\%) for \extended. For $k\geq5$, the cohorts are small and successes are rare, so differences are statistically less meaningful; at $k=5$, the best rate of 1.2\% corresponds to 6 successes of 489 trials, and at $k=6$, 1.4\% corresponds to 3 successes of 207 trials.

\begin{table}[!htb]
\centering\small
\setlength{\tabcolsep}{6pt}
\caption{Cumulative composite progress $P(\geq k)$ (\%): the fraction of trials completing at least $k$ atomic tasks, among trials whose composition contains at least $k$ tasks. The eligible cohort shrinks with $k$, so rates need not decrease monotonically. Bold marks the best value per column, retaining ties.}
\label{tab:cumulative_composite_progress}
\scriptsize\setlength{\tabcolsep}{2pt}
\begin{tabular*}{\columnwidth}{@{\extracolsep{\fill}}lcccccc@{}}
\toprule
Model & $\geq1$ & $\geq2$ & $\geq3$ & $\geq4$ & $\geq5$ & $\geq6$ \\
\midrule
\pretrained & 41.7 & 5.7 & 1.8 & 0.8 & \textbf{1.2} & \textbf{1.4} \\
\extended & 37.1 & 4.4 & 1.9 & 0.7 & 0.8 & 1.0 \\
\offline & 41.7 & 4.9 & 2.1 & 0.6 & 0.0 & 0.0 \\
\offasst & 47.1 & 7.4 & 3.0 & 0.9 & 0.0 & 0.0 \\
\opsi & 43.8 & 4.8 & 1.5 & 0.1 & 0.0 & 0.0 \\
\method & \textbf{52.7} & \textbf{9.6} & \textbf{3.3} & \textbf{1.2} & 0.8 & \textbf{1.4} \\
\midrule
Trials & 1956 & 1956 & 1443 & 972 & 489 & 207 \\
\bottomrule
\end{tabular*}
\end{table}

\subsection{Future Prediction by Episode Outcome}
Table~\ref{tab:selected_prediction_outcome} splits the prediction metrics by whether the episode succeeded. Relative to \extended, \method improves all three metrics in both groups on both benchmarks, and the improvements are larger on unsuccessful episodes. Prediction gains are therefore not limited to completed tasks: \method also better predicts the outcomes of failed executions, which the mostly successful demonstrations rarely cover. Because each model reaches different states, the groups contain different episodes for each model.

\begin{table*}[tp]
\centering\small
\setlength{\tabcolsep}{4pt}
\caption{Future prediction after executing all 32 predicted actions, split by the outcome of the same episode. Composite success requires the full composition. $N$ counts scored episodes; six successful RoboCasa episodes per model have no complete forecast chunk and are excluded. Best in \textbf{bold}, second \underline{underlined}, ranked before rounding within each outcome and benchmark.}
\label{tab:selected_prediction_outcome}
\begin{tabular}{@{}llrrrrrrrr@{}}
\toprule
& & \multicolumn{4}{c}{RoboCasa} & \multicolumn{4}{c}{Composite} \\
\cmidrule(lr){3-6}\cmidrule(lr){7-10}
Outcome & Model & $N$ & PSNR (dB) $\uparrow$ & SSIM $\uparrow$ & LPIPS $\downarrow$ & $N$ & PSNR (dB) $\uparrow$ & SSIM $\uparrow$ & LPIPS $\downarrow$ \\
\midrule
Successful & \pretrained & 2341 & 20.63 & 0.789 & 0.147 & 30 & 20.90 & 0.782 & 0.161 \\
 & \extended & 2262 & 20.59 & 0.788 & 0.164 & 26 & 20.03 & 0.774 & 0.196 \\
 & \offline & 2304 & 22.02 & 0.809 & 0.124 & 28 & 22.64 & 0.822 & 0.126 \\
 & \offasst & 2435 & 22.09 & 0.811 & 0.122 & 32 & 21.98 & 0.812 & 0.128 \\
 & \opsi & 2237 & \underline{22.19} & \textbf{0.811} & \textbf{0.119} & 18 & \underline{23.11} & \underline{0.827} & \underline{0.125} \\
 & \method & 2403 & \textbf{22.21} & \underline{0.811} & \underline{0.123} & 50 & \textbf{23.26} & \textbf{0.828} & \textbf{0.108} \\
\midrule
Unsuccessful & \pretrained & 1253 & 18.32 & 0.742 & 0.222 & 1926 & 18.28 & 0.747 & 0.223 \\
 & \extended & 1332 & 18.52 & 0.746 & 0.234 & 1930 & 18.55 & 0.753 & 0.235 \\
 & \offline & 1290 & 19.97 & 0.772 & 0.186 & 1928 & 20.49 & 0.785 & 0.172 \\
 & \offasst & 1159 & 19.99 & 0.771 & 0.189 & 1924 & 20.81 & 0.791 & 0.166 \\
 & \opsi & 1357 & \underline{20.49} & \underline{0.779} & \underline{0.173} & 1938 & \underline{21.46} & \underline{0.805} & \underline{0.139} \\
 & \method & 1191 & \textbf{21.07} & \textbf{0.787} & \textbf{0.158} & 1906 & \textbf{22.10} & \textbf{0.810} & \textbf{0.130} \\
\bottomrule
\end{tabular}
\end{table*}

\subsection{Initial-State Perturbation Protocol}
\label{apdx:perturbation_protocol}
For each scene, policy seed, and perturbation type, we sample one valid perturbed initial state. For object perturbations, we translate the task object (the first-stage target for composite tasks) by a distance drawn uniformly from $\{2,5,10\}$\,cm in a direction drawn uniformly from $[0,2\pi)$, preserving its orientation and support. Object perturbation is not applied for tasks without a movable target, such as door and control tasks. For arm perturbations, each joint independently keeps its angle with probability $0.6$ or is offset by $+5^\circ$, $-5^\circ$, $+10^\circ$, or $-10^\circ$ with probability $0.1$ each, and draws in which no joint is perturbed are rejected. A candidate perturbation is rejected if it violates joint limits, creates interpenetration, already satisfies the initial goal, or, where applicable, makes the target unreachable.

\section{Qualitative Analysis of Simulator-Assisted Recovery}
\label{apdx:assisted_recovery}
This section shows examples of simulator-assisted recovery from the collected training rollouts. Each figure pairs a failed policy attempt (top) with a successful assisted attempt (bottom) that starts from the same initial state and is shown from the same camera view. In the assisted attempt, the simulator executes arm-movement assistance, while object relocation is performed by the policy itself; the policy then continues toward the original task goal. An attempt counts as successful only if the goals of earlier stages also remain satisfied. These are training rollouts, not evaluation trajectories, which are always unassisted.

We group the examples by assistance type, failure type, and atomic task type. Solid boxes are used to mark visible targets and dashed boxes for occluded targets.

\subsection{Examples by Assistance Type}
Figures~\ref{fig:assisted-assistance-type-above-01-PnPSinkToCounter-ep24-7bc65eeb-figure-2x4}--\ref{fig:assisted-assistance-type-closer-03-TurnOffStove-ep16-a35567c7-figure-2x4} show examples of each assistive action (Table~\ref{tab:assistive_actions}). In each example, the unassisted attempt fails, the assistance is applied from the same start state, and the policy then completes the stage on its own.
\begin{itemize}
\item \textbf{Move closer:} the simulator moves the gripper to a stand-off point near the target, destination, or fixture handle. This is the default approach when no other object lies within $10$\,cm of it.
\item \textbf{Move above:} the simulator moves the gripper to a point directly above the target. This approach is used when another object lies within $10$\,cm, so that the gripper descends onto the target instead of pushing through clutter.
\item \textbf{Move back:} the simulator returns the arm toward its configuration at the start of the rollout, allowing the policy to tackle the task again in its default orientation when the arm has ended up in a poor configuration.
\item \textbf{Relocate an interfering object:} after a wrong-object failure, the policy itself moves the non-target object to the counter, then performs the original task.
\end{itemize}

\subsection{Examples by Failure Category}
Figures~\ref{fig:assisted-failure-category-appliance-control-01-TurnOnSinkFaucet-ep22-07871434-figure-2x4}--\ref{fig:assisted-failure-category-release-clearance-03-CoffeePressButton-ep6-2afa2343-figure-2x4} show examples spanning eight failure types. In each example, the unassisted attempt fails in the way described below, and the assisted attempt recovers and completes the stage.
\begin{itemize}
\item \textbf{Target acquisition failure:} the gripper never grasps the target object, for example by closing beside it or approaching from an angle that cannot reach it.
\item \textbf{Wrong-object handling:} the gripper grasps or moves a nearby non-target object instead of the target.
\item \textbf{Incomplete door or drawer motion:} the policy reaches the handle but does not open or close the door or drawer far enough to meet the goal.
\item \textbf{Incomplete appliance control:} the policy does not bring an appliance or control to the requested state, such as turning a faucet or stove knob, or pressing a microwave or coffee-machine button.
\item \textbf{Incorrect placement:} the policy carries the target to the destination but releases it outside the goal region.
\item \textbf{Object dropped to the floor:} the target slips out of the gripper or falls off its support and lands on the floor. In the example shown, the object hits the floor out of view; the label comes from simulator state, and the images show the observations before and after, without the object.
\item \textbf{Insufficient release clearance:} the goal state is reached, but the gripper does not move far enough from the object or button afterward to meet the clearance requirement.
\item \textbf{Violation of an earlier goal:} while working on the current stage, the policy undoes the goal of an earlier stage (e.g. knocking a stored object out of a cabinet). This can happen even when the current stage's goal is satisfied.
\end{itemize}

\subsection{Examples by Atomic Task Type}
Figures~\ref{fig:assisted-task-type-CloseDoubleDoor-figure-2x4}--\ref{fig:assisted-task-type-TurnSinkSpout-figure-2x4} show one assisted-recovery example for each of the 24 atomic task types in Table~\ref{tab:atomic_catalog}. The tasks fall into four families:
\begin{itemize}
\item \textbf{Doors and drawers} (6 tasks): opening and closing single doors, double doors, and drawers. These require grasping a handle and moving it along the joint until the door or drawer is fully open or closed.
\item \textbf{Pick-and-place} (8 tasks): moving an object between the counter and a cabinet, sink, microwave, or stove, in either direction. These involve the most clutter, since the target is often surrounded by distractors.
\item \textbf{Coffee machine} (3 tasks): placing a mug beneath the dispenser, pressing the start button, and removing the mug from the machine.
\item \textbf{Controls} (7 tasks): turning the microwave, stove burners, and sink faucet on or off, and turning the sink spout.
\end{itemize}

\begin{figure*}[p]
\centering
\begin{minipage}[t]{0.48\textwidth}
\vspace{0pt}
\centering

\includegraphics[width=\linewidth]{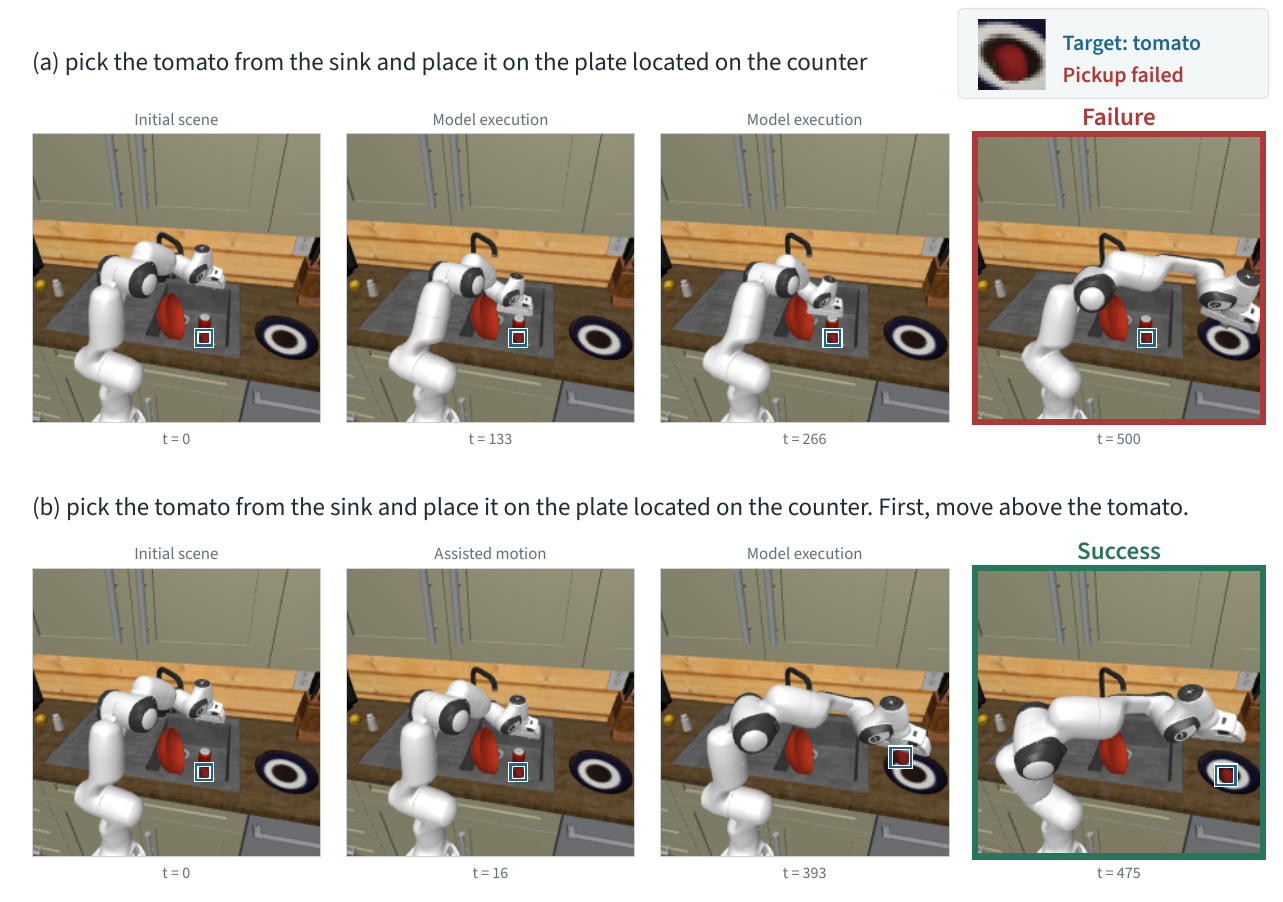}

\caption{\textbf{Moving above the target.} This task corresponds to \texttt{PnPSinkToCounter} in RoboCasa atomic tasks.}

\label{fig:assisted-assistance-type-above-01-PnPSinkToCounter-ep24-7bc65eeb-figure-2x4}
\end{minipage}
\hfill
\begin{minipage}[t]{0.48\textwidth}
\vspace{0pt}
\centering

\includegraphics[width=\linewidth]{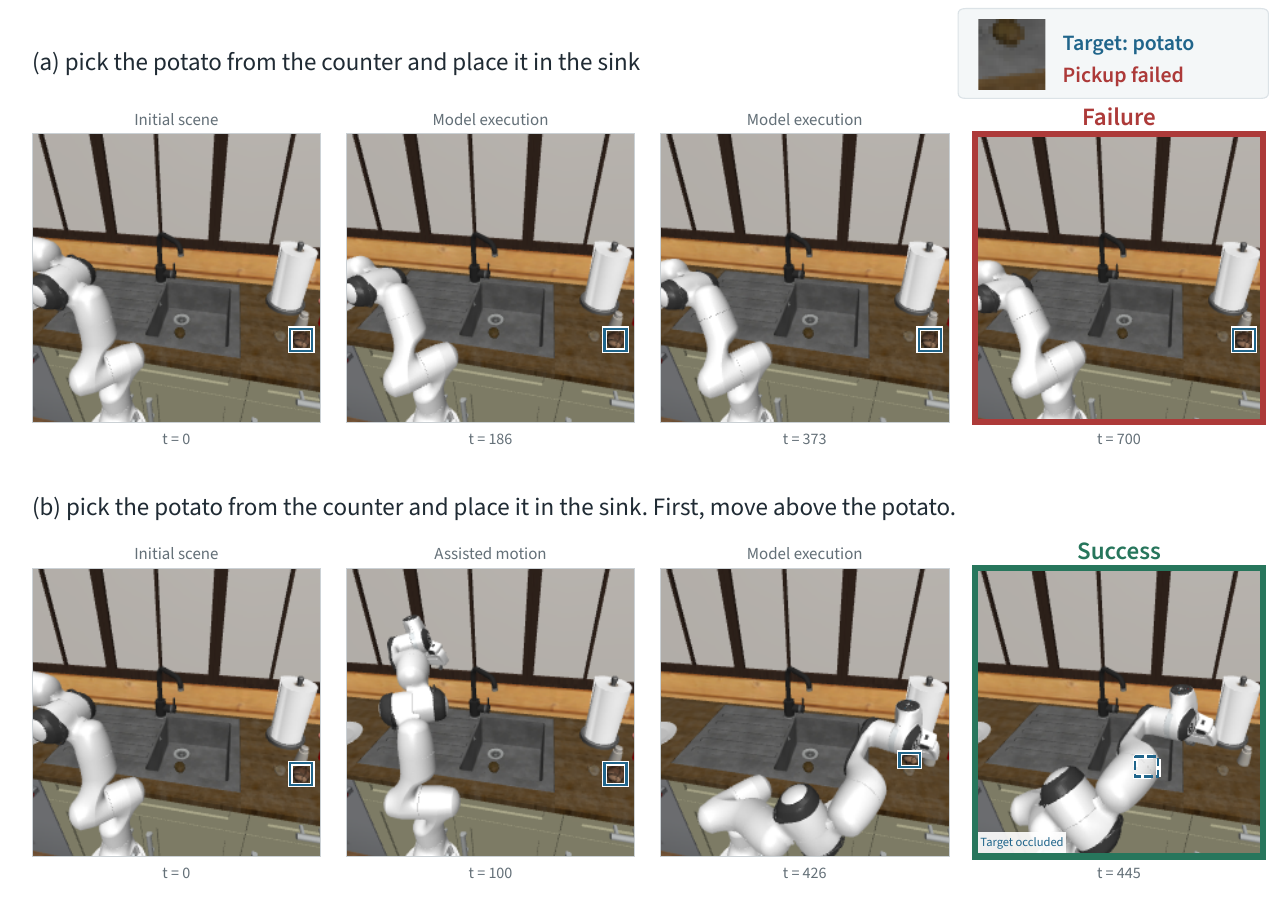}

\caption{\textbf{Moving above the target.} This task corresponds to \texttt{PnPCounterToSink} in RoboCasa atomic tasks.}

\label{fig:assisted-assistance-type-above-02-PnPCounterToSink-ep22-8855833b-figure-2x4}
\end{minipage}
\par\vspace{3pt}
\begin{minipage}[t]{0.48\textwidth}
\vspace{0pt}
\centering

\includegraphics[width=\linewidth]{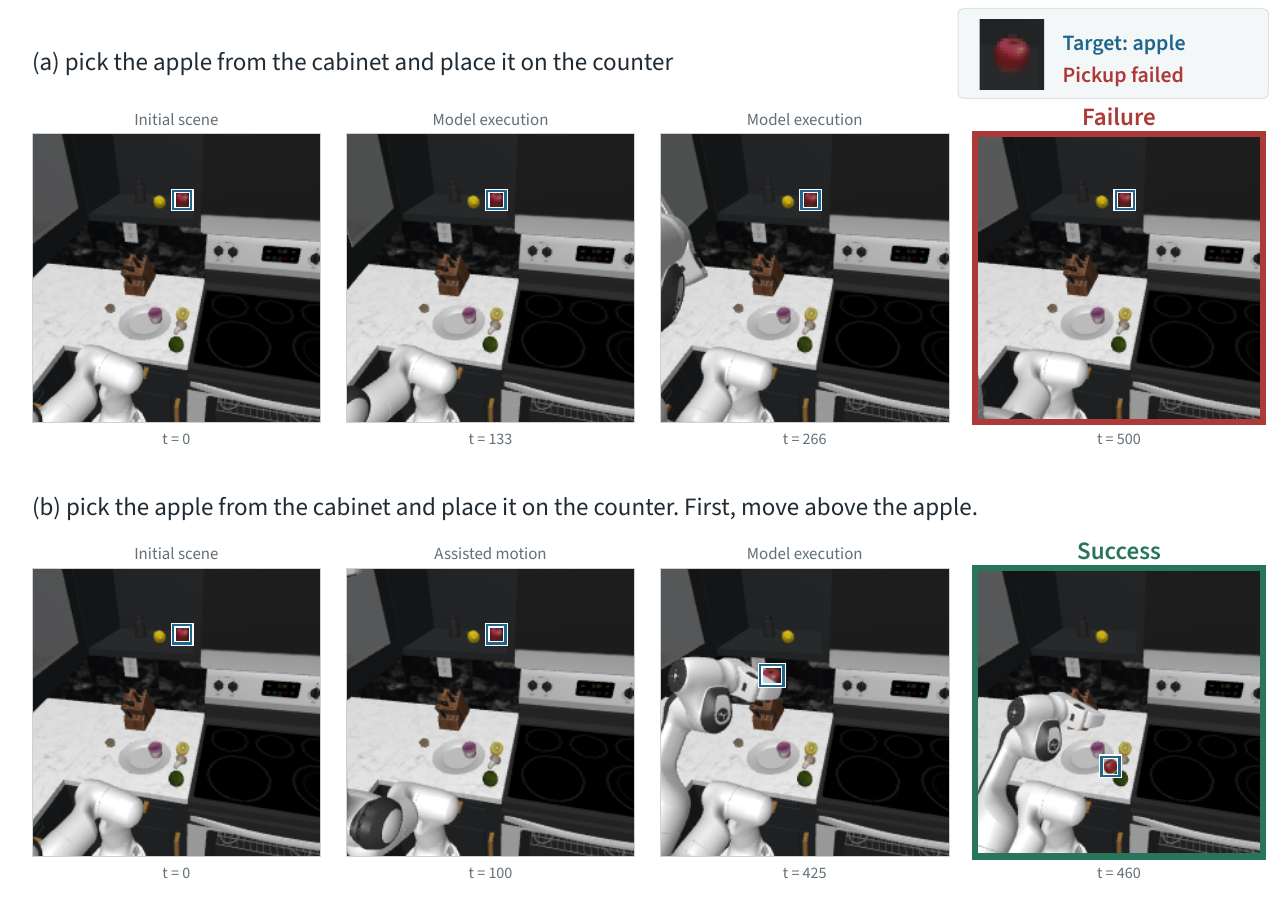}

\caption{\textbf{Moving above the target.} This task corresponds to \texttt{PnPCabToCounter} in RoboCasa atomic tasks.}

\label{fig:assisted-assistance-type-above-03-PnPCabToCounter-ep20-9653affa-figure-2x4}
\end{minipage}
\hfill
\begin{minipage}[t]{0.48\textwidth}
\vspace{0pt}
\centering

\includegraphics[width=\linewidth]{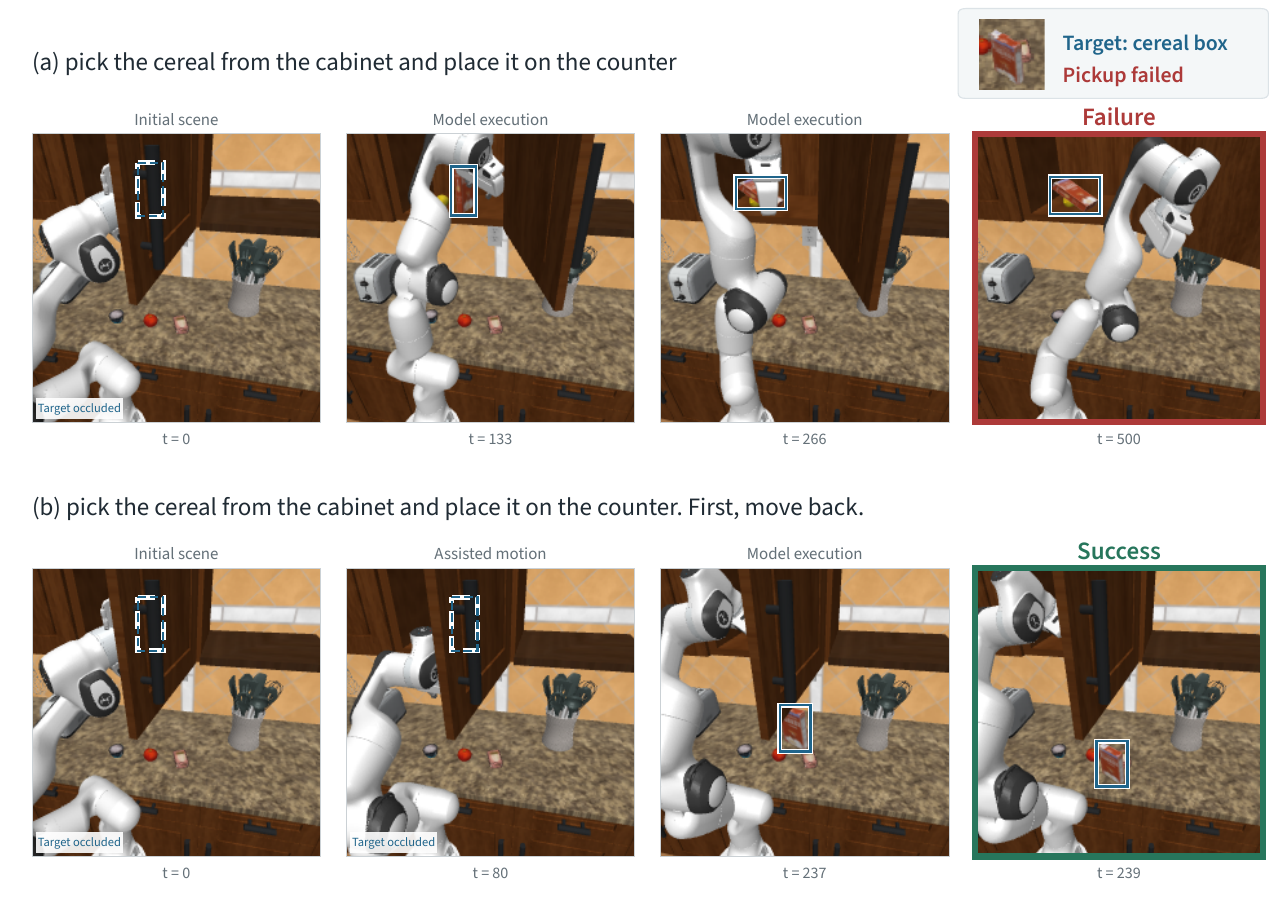}

\caption{\textbf{Returning the arm toward its initial pose.} This task corresponds to \texttt{PnPCabToCounter} in RoboCasa atomic tasks.}

\label{fig:assisted-assistance-type-back-01-PnPCabToCounter-ep0-5d4579d5-figure-2x4}
\end{minipage}
\par\vspace{3pt}
\begin{minipage}[t]{0.48\textwidth}
\vspace{0pt}
\centering

\includegraphics[width=\linewidth]{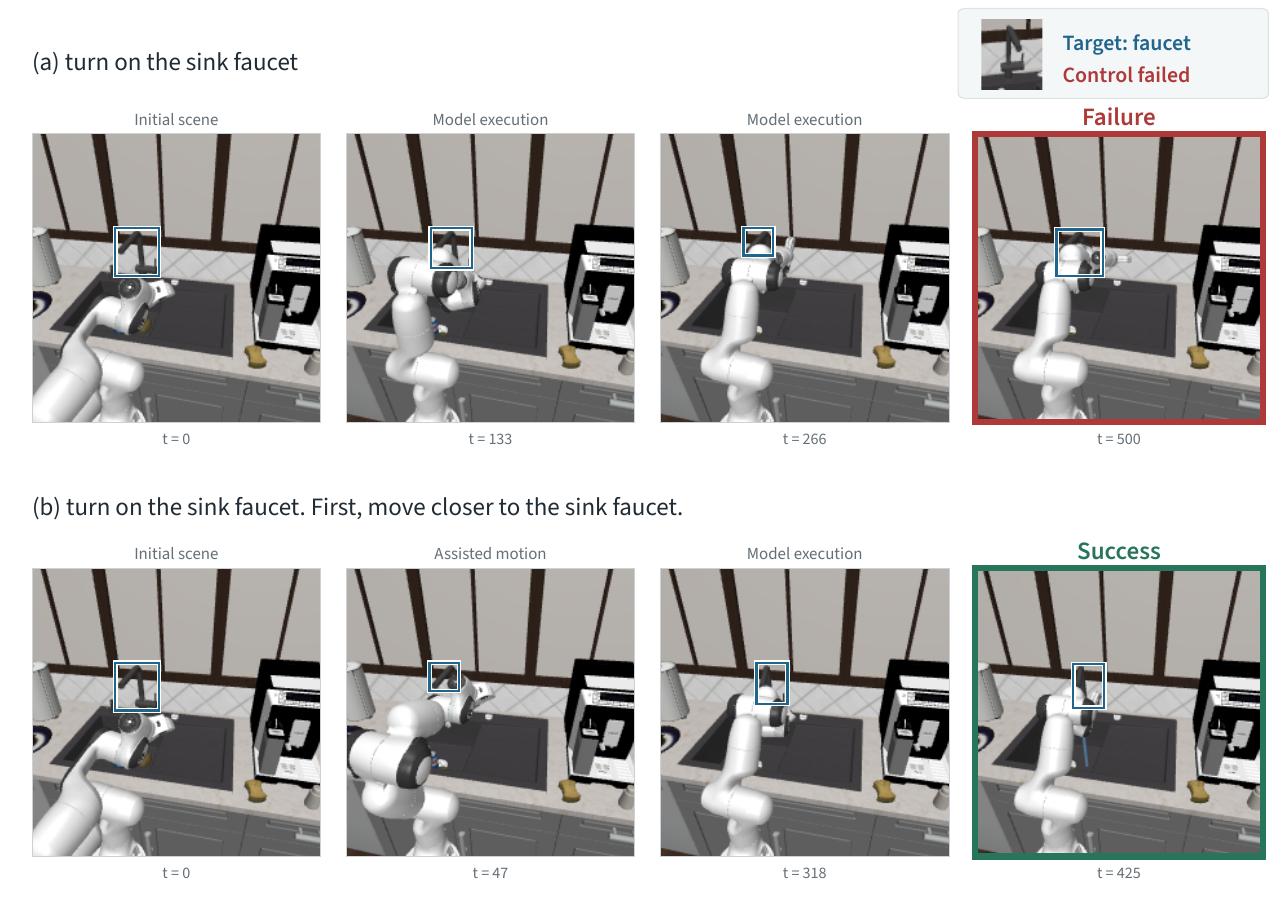}

\caption{\textbf{Moving closer to the target.} This task corresponds to \texttt{TurnOnSinkFaucet} in RoboCasa atomic tasks.}

\label{fig:assisted-assistance-type-closer-01-TurnOnSinkFaucet-ep22-07871434-figure-2x4}
\end{minipage}
\hfill
\begin{minipage}[t]{0.48\textwidth}
\vspace{0pt}
\centering

\includegraphics[width=\linewidth]{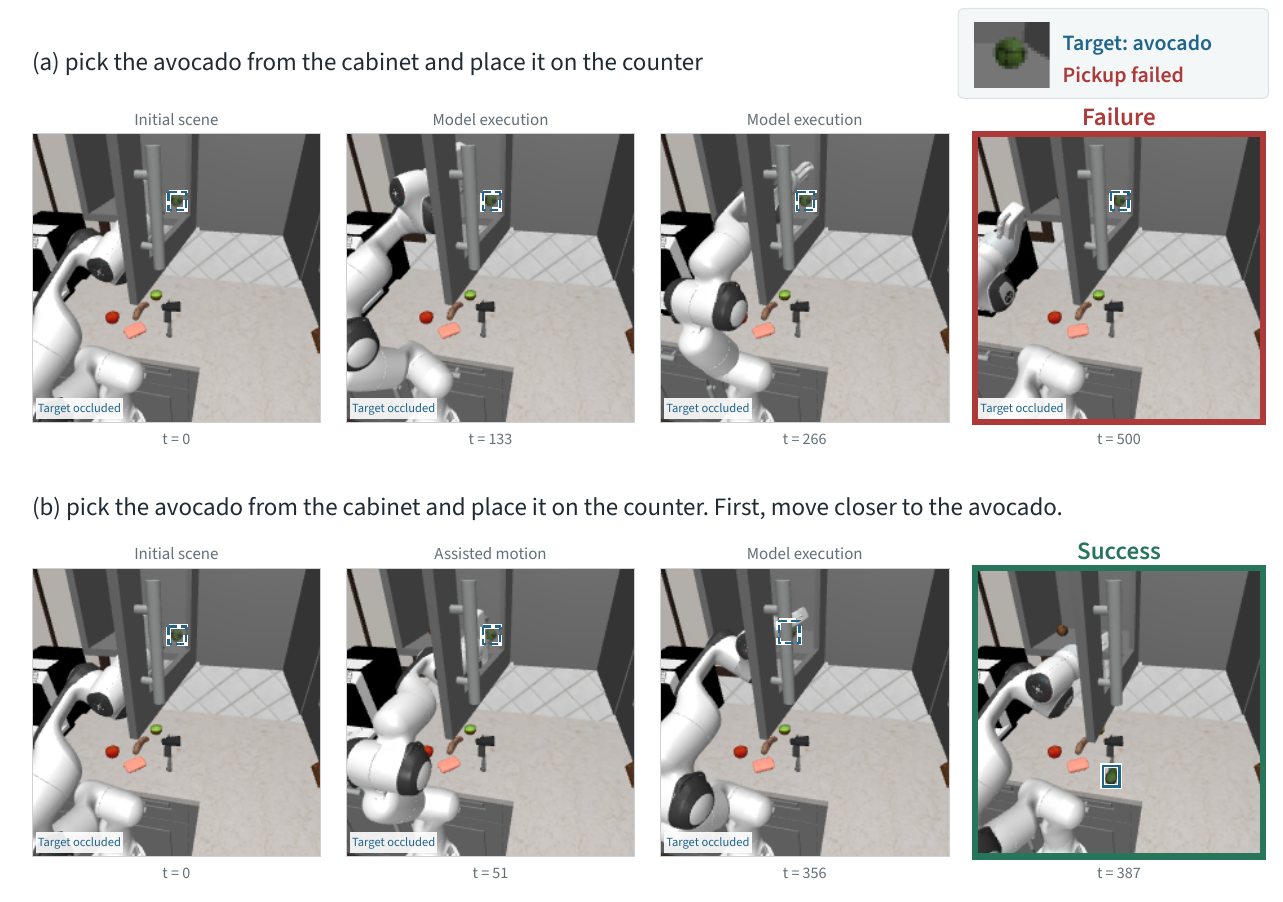}

\caption{\textbf{Moving closer to the target.} This task corresponds to \texttt{PnPCabToCounter} in RoboCasa atomic tasks.}

\label{fig:assisted-assistance-type-closer-02-PnPCabToCounter-ep18-cd4eb79f-figure-2x4}
\end{minipage}
\end{figure*}
\begin{figure*}[p]
\centering

\includegraphics[width=\textwidth]{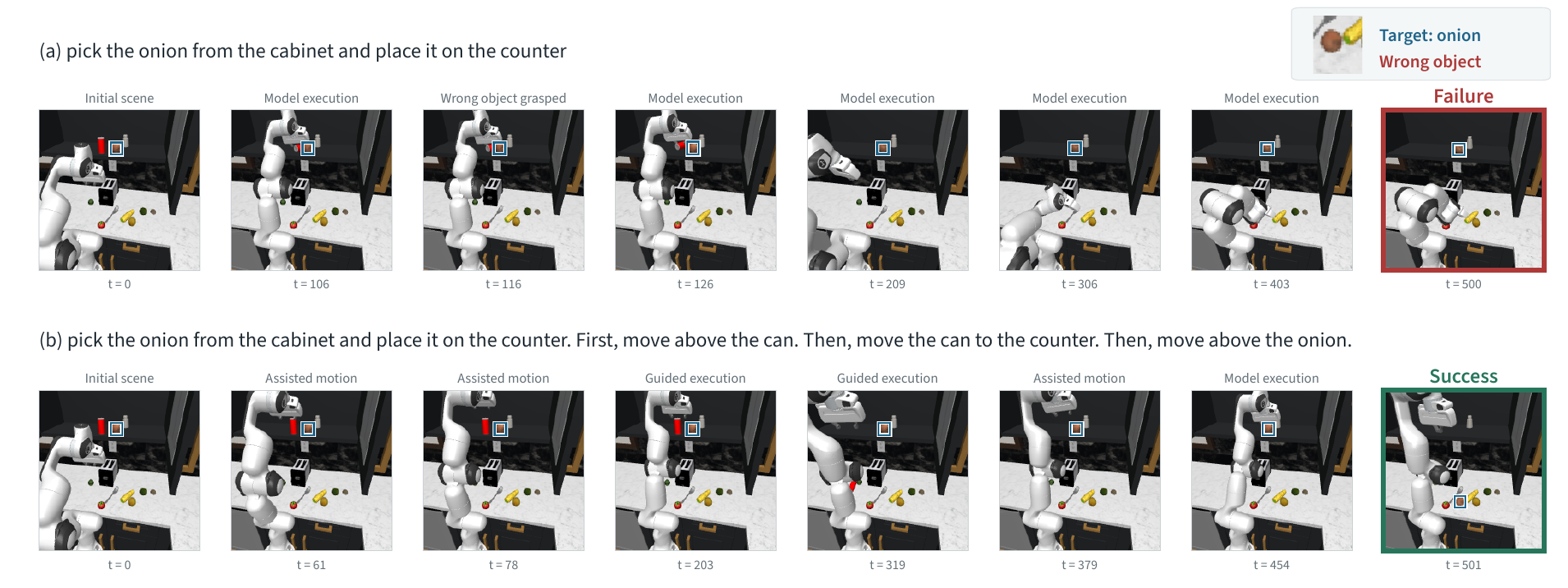}

\caption{\textbf{Relocating an interfering object.} This task corresponds to \texttt{PnPCabToCounter} in RoboCasa atomic tasks.}

\label{fig:assisted-assistance-type-corrective-instruction-01-PnPCabToCounter-ep16-d64523ad-figure-2x8}
\par\vspace{3pt}

\includegraphics[width=\textwidth]{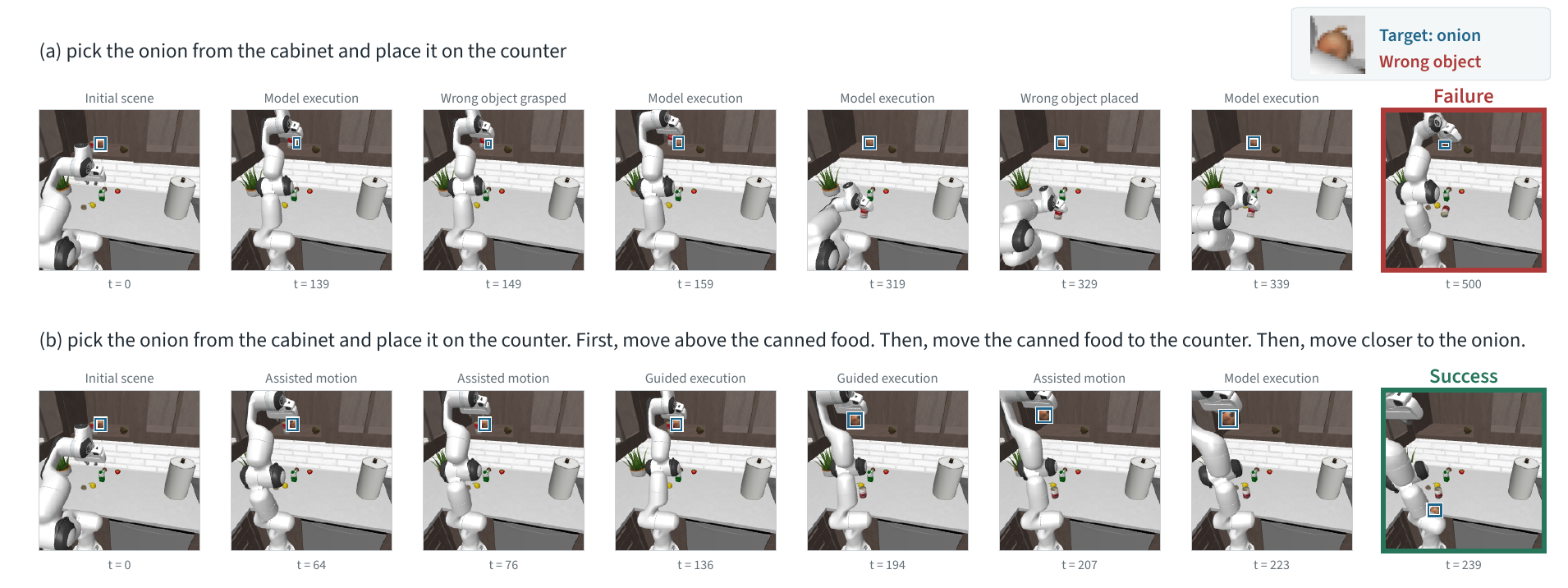}

\caption{\textbf{Relocating an interfering object.} This task corresponds to \texttt{PnPCabToCounter} in RoboCasa atomic tasks.}

\label{fig:assisted-assistance-type-corrective-instruction-02-PnPCabToCounter-ep13-b0269aad-figure-2x8}
\par\vspace{3pt}
\begin{minipage}[t]{0.48\textwidth}
\vspace{0pt}
\centering

\includegraphics[width=\linewidth]{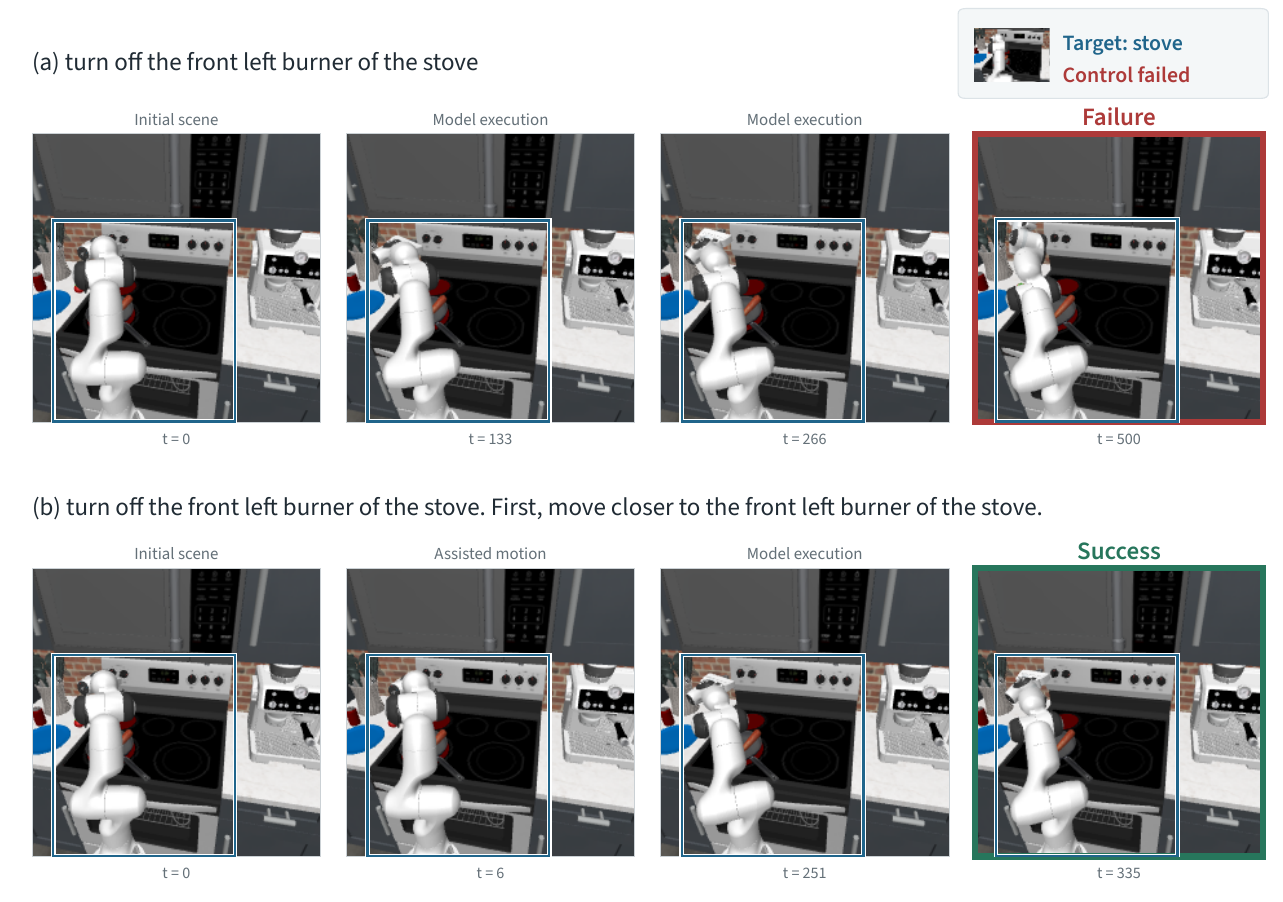}

\caption{\textbf{Moving closer to the target.} This task corresponds to \texttt{TurnOffStove} in RoboCasa atomic tasks.}

\label{fig:assisted-assistance-type-closer-03-TurnOffStove-ep16-a35567c7-figure-2x4}
\end{minipage}
\hfill
\begin{minipage}[t]{0.48\textwidth}
\vspace{0pt}
\centering

\includegraphics[width=\linewidth]{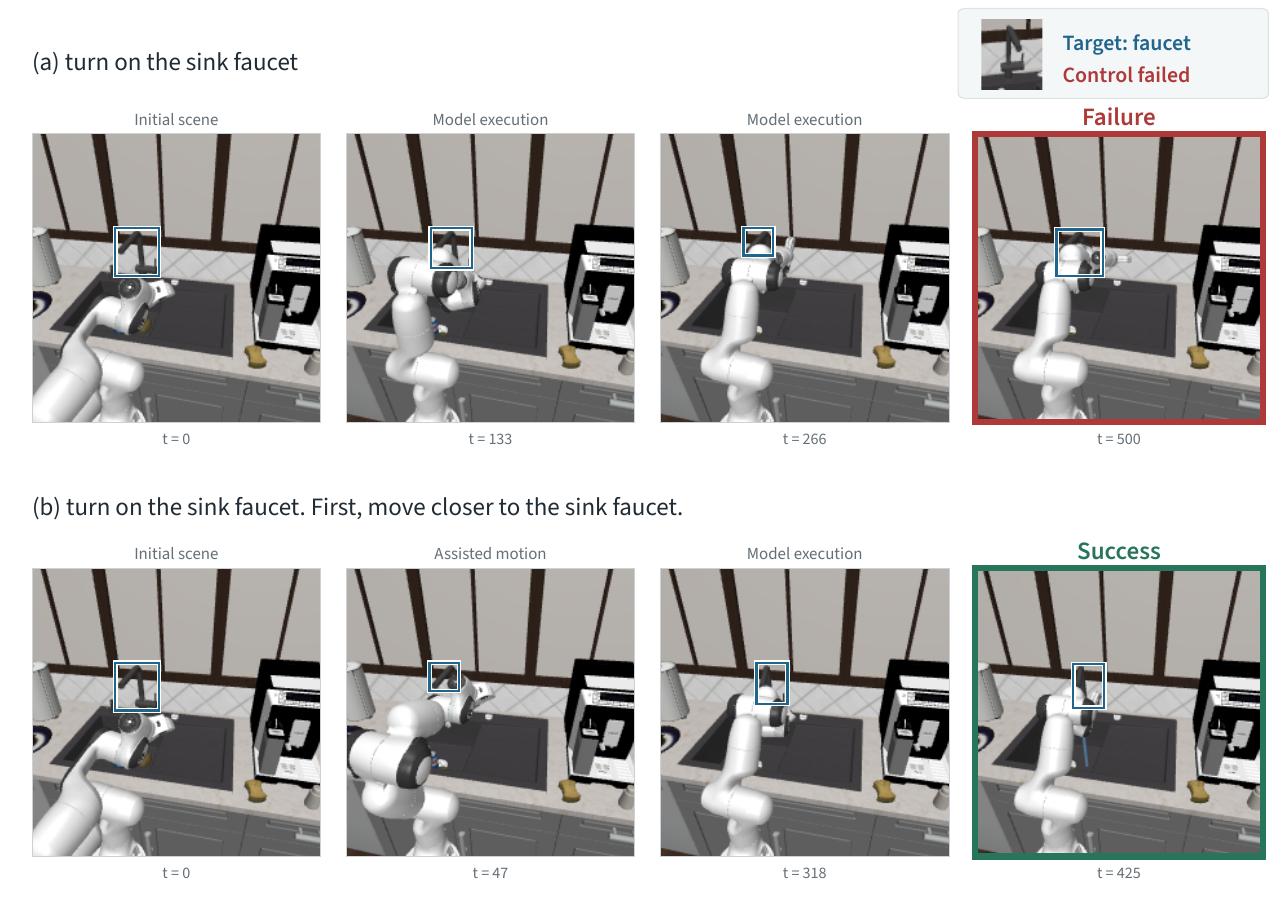}

\caption{\textbf{Incomplete appliance control.} This task corresponds to \texttt{TurnOnSinkFaucet} in RoboCasa atomic tasks.}

\label{fig:assisted-failure-category-appliance-control-01-TurnOnSinkFaucet-ep22-07871434-figure-2x4}
\end{minipage}
\end{figure*}
\begin{figure*}[p]
\centering
\begin{minipage}[t]{0.48\textwidth}
\vspace{0pt}
\centering

\includegraphics[width=\linewidth]{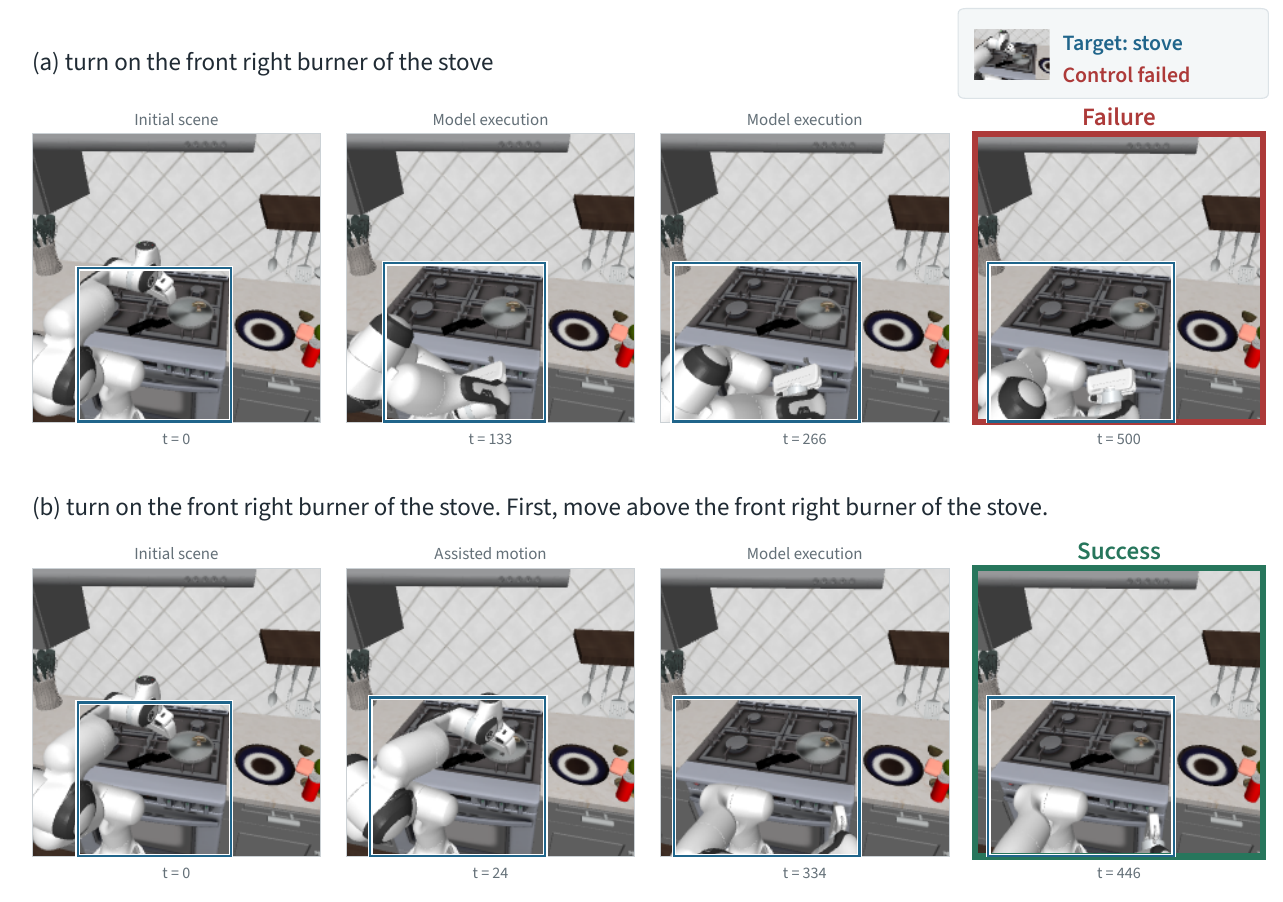}

\caption{\textbf{Incomplete appliance control.} This task corresponds to \texttt{TurnOnStove} in RoboCasa atomic tasks.}

\label{fig:assisted-failure-category-appliance-control-02-TurnOnStove-ep17-9f7877a6-figure-2x4}
\end{minipage}
\hfill
\begin{minipage}[t]{0.48\textwidth}
\vspace{0pt}
\centering

\includegraphics[width=\linewidth]{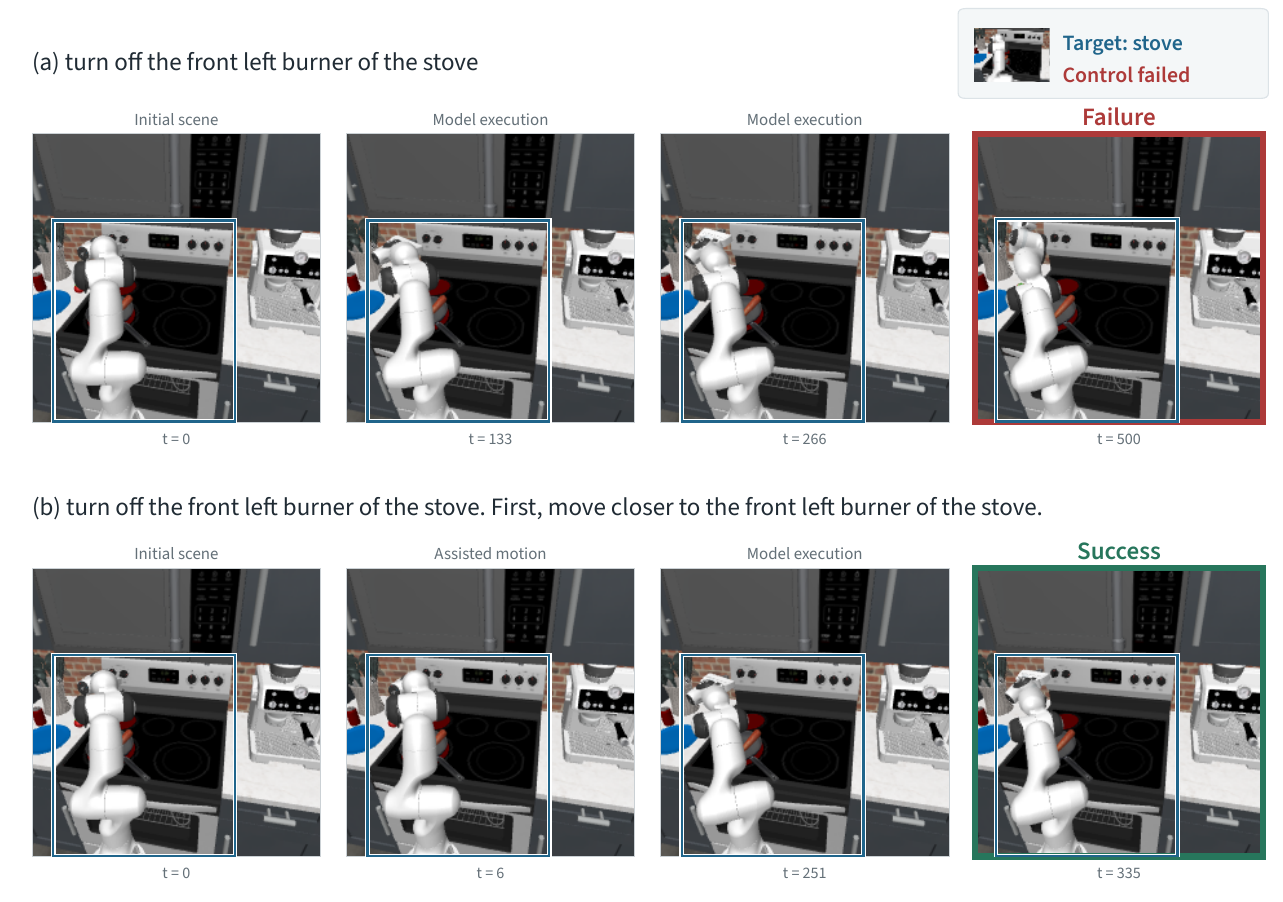}

\caption{\textbf{Incomplete appliance control.} This task corresponds to \texttt{TurnOffStove} in RoboCasa atomic tasks.}

\label{fig:assisted-failure-category-appliance-control-03-TurnOffStove-ep16-a35567c7-figure-2x4}
\end{minipage}
\par\vspace{3pt}
\begin{minipage}[t]{0.48\textwidth}
\vspace{0pt}
\centering

\includegraphics[width=\linewidth]{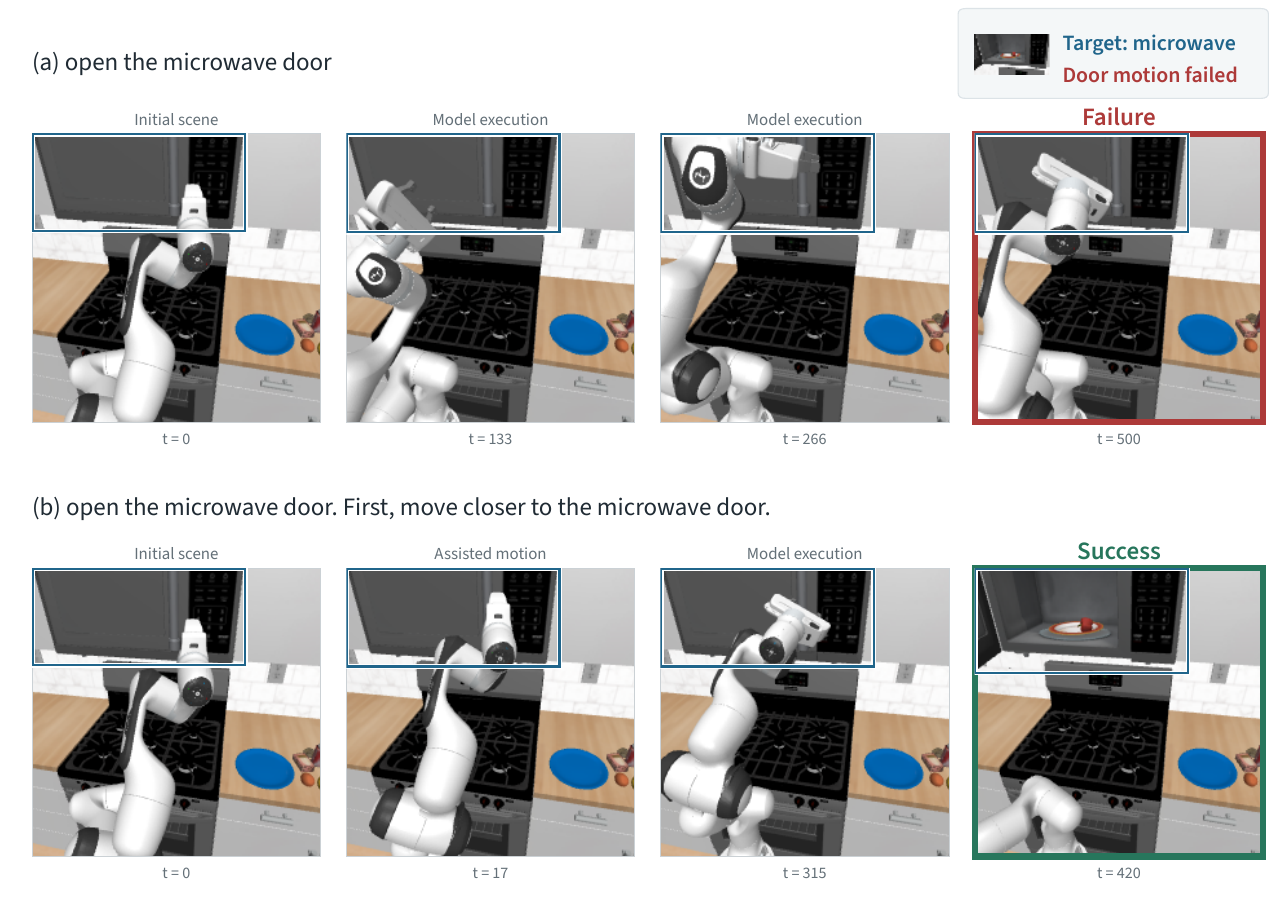}

\caption{\textbf{Incomplete door or drawer motion.} This task corresponds to \texttt{OpenSingleDoor} in RoboCasa atomic tasks.}

\label{fig:assisted-failure-category-door-access-01-OpenSingleDoor-ep14-0f414a46-figure-2x4}
\end{minipage}
\hfill
\begin{minipage}[t]{0.48\textwidth}
\vspace{0pt}
\centering

\includegraphics[width=\linewidth]{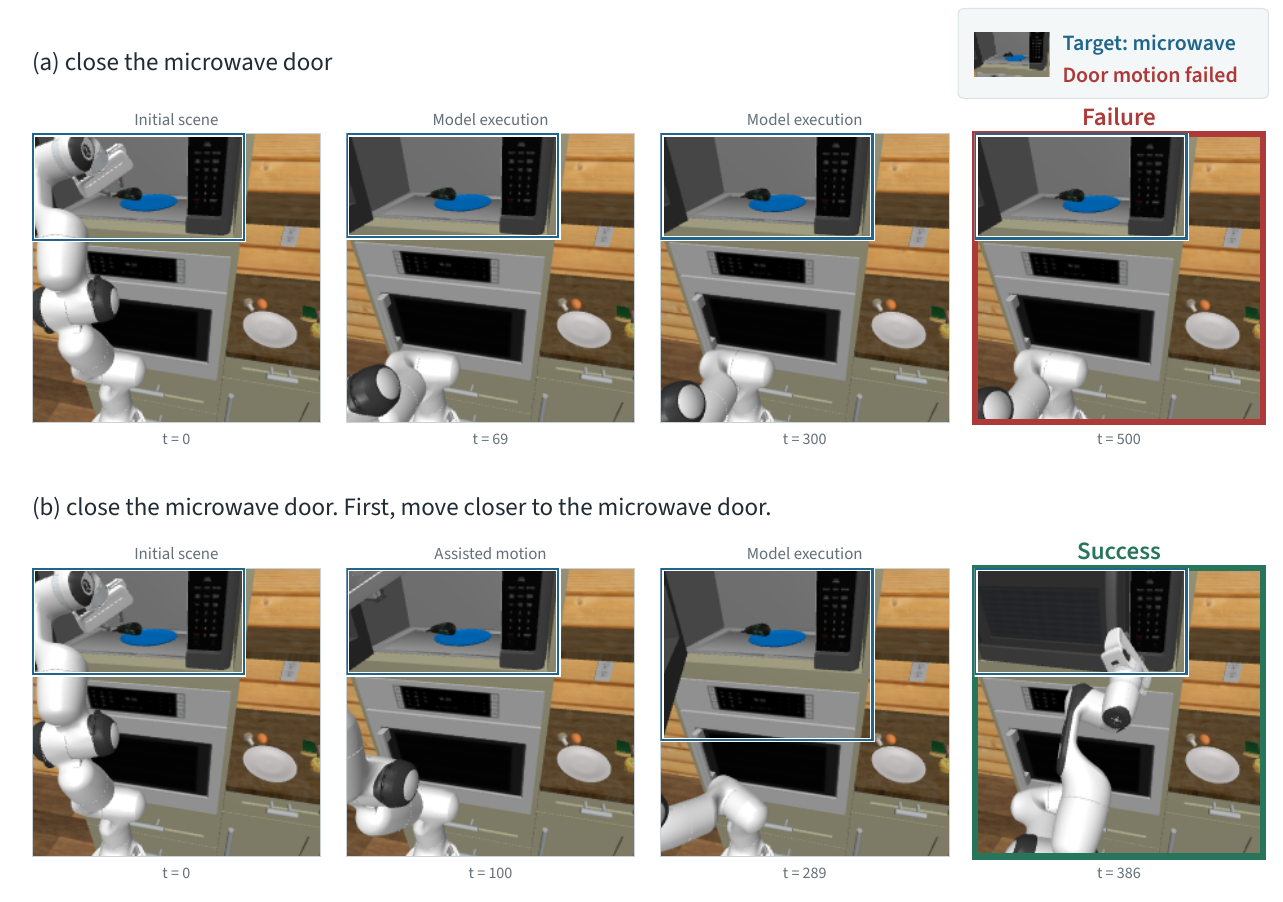}

\caption{\textbf{Incomplete door or drawer motion.} This task corresponds to \texttt{CloseSingleDoor} in RoboCasa atomic tasks.}

\label{fig:assisted-failure-category-door-access-02-CloseSingleDoor-ep12-4a73e9b2-figure-2x4}
\end{minipage}
\par\vspace{3pt}
\begin{minipage}[t]{0.48\textwidth}
\vspace{0pt}
\centering

\includegraphics[width=\linewidth]{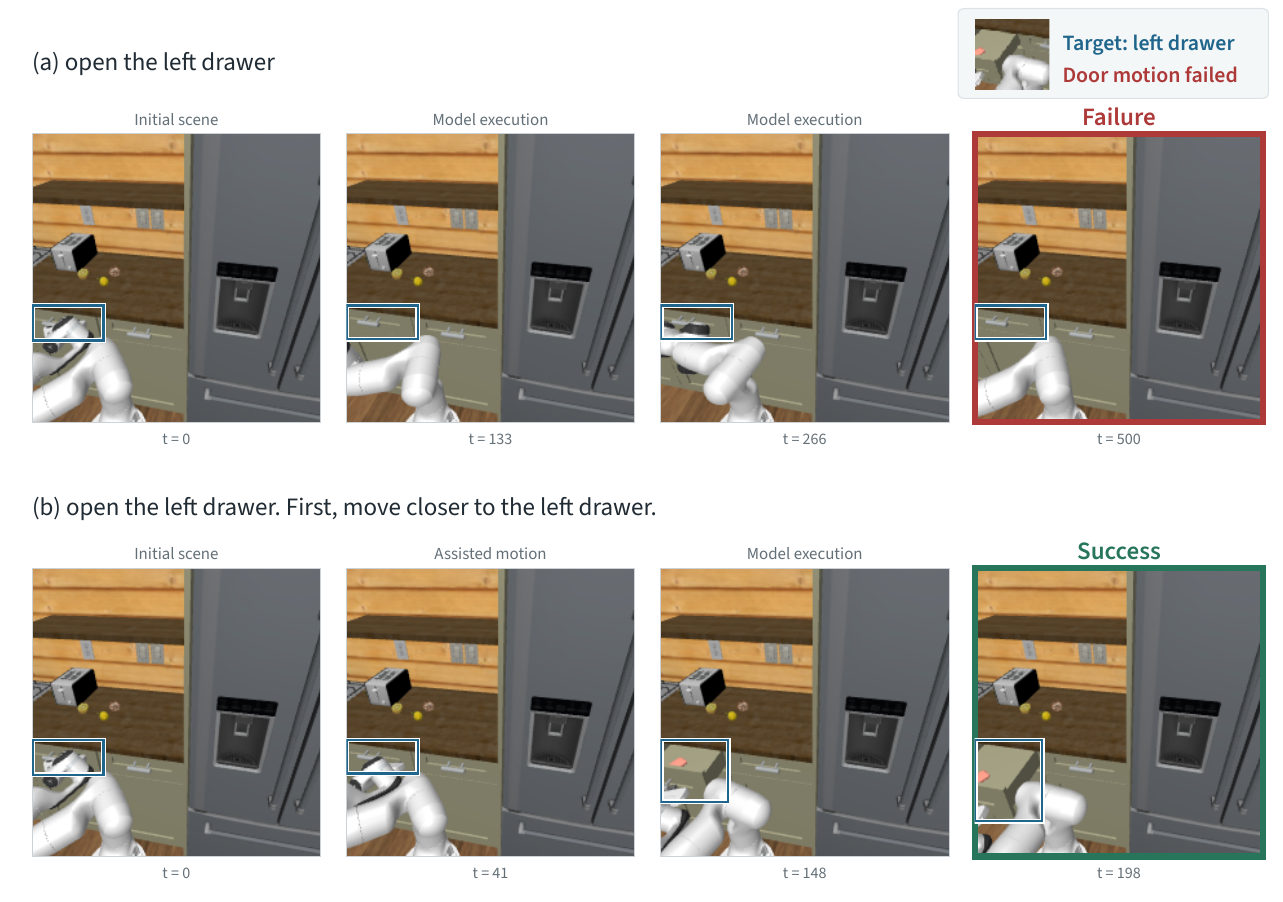}

\caption{\textbf{Incomplete door or drawer motion.} This task corresponds to \texttt{OpenDrawer} in RoboCasa atomic tasks.}

\label{fig:assisted-failure-category-door-access-03-OpenDrawer-ep9-25c41b02-figure-2x4}
\end{minipage}
\hfill
\begin{minipage}[t]{0.48\textwidth}
\vspace{0pt}
\centering

\includegraphics[width=\linewidth]{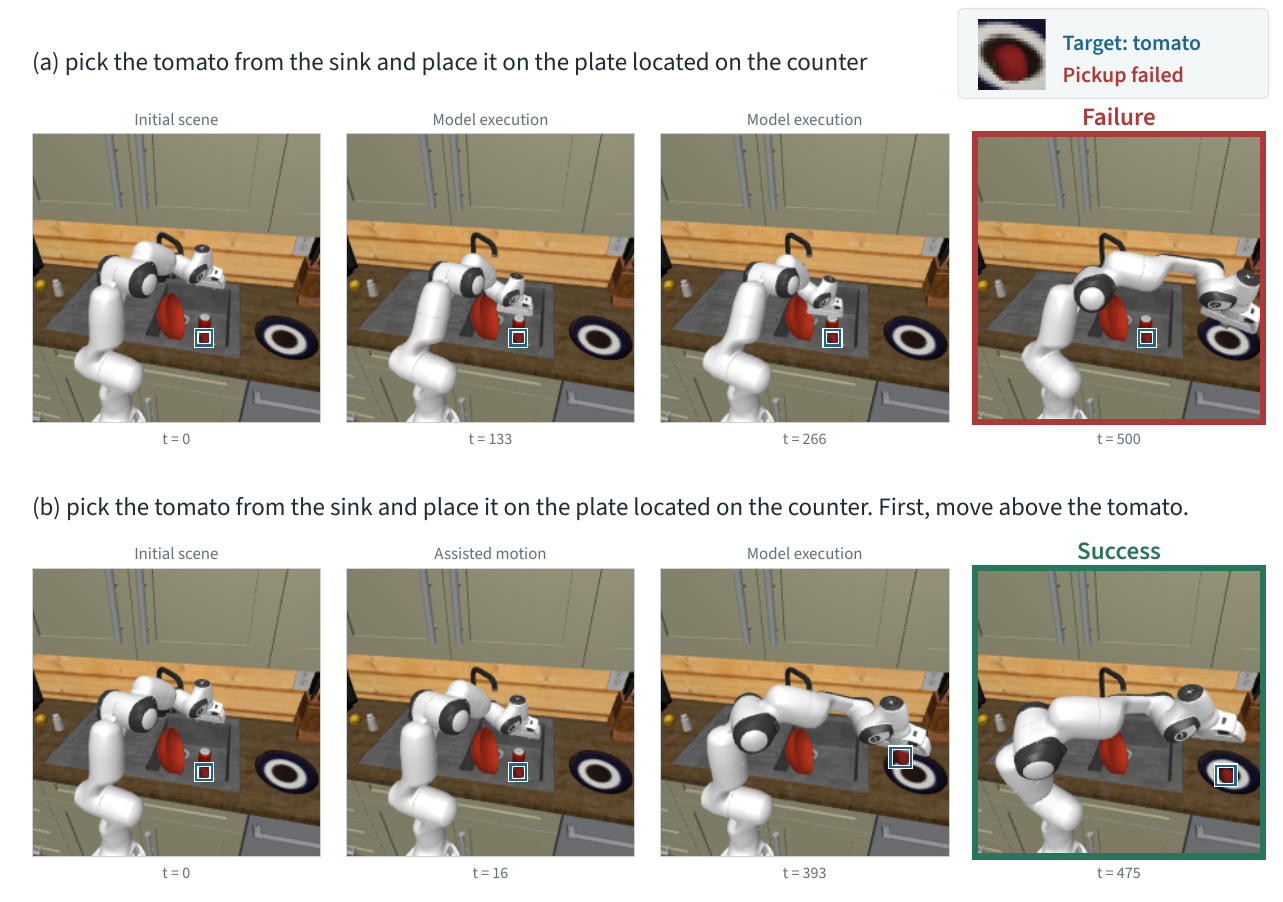}

\caption{\textbf{Target acquisition failure.} This task corresponds to \texttt{PnPSinkToCounter} in RoboCasa atomic tasks.}

\label{fig:assisted-failure-category-pickup-failed-01-PnPSinkToCounter-ep24-7bc65eeb-figure-2x4}
\end{minipage}
\end{figure*}
\begin{figure*}[p]
\centering
\begin{minipage}[t]{0.48\textwidth}
\vspace{0pt}
\centering

\includegraphics[width=\linewidth]{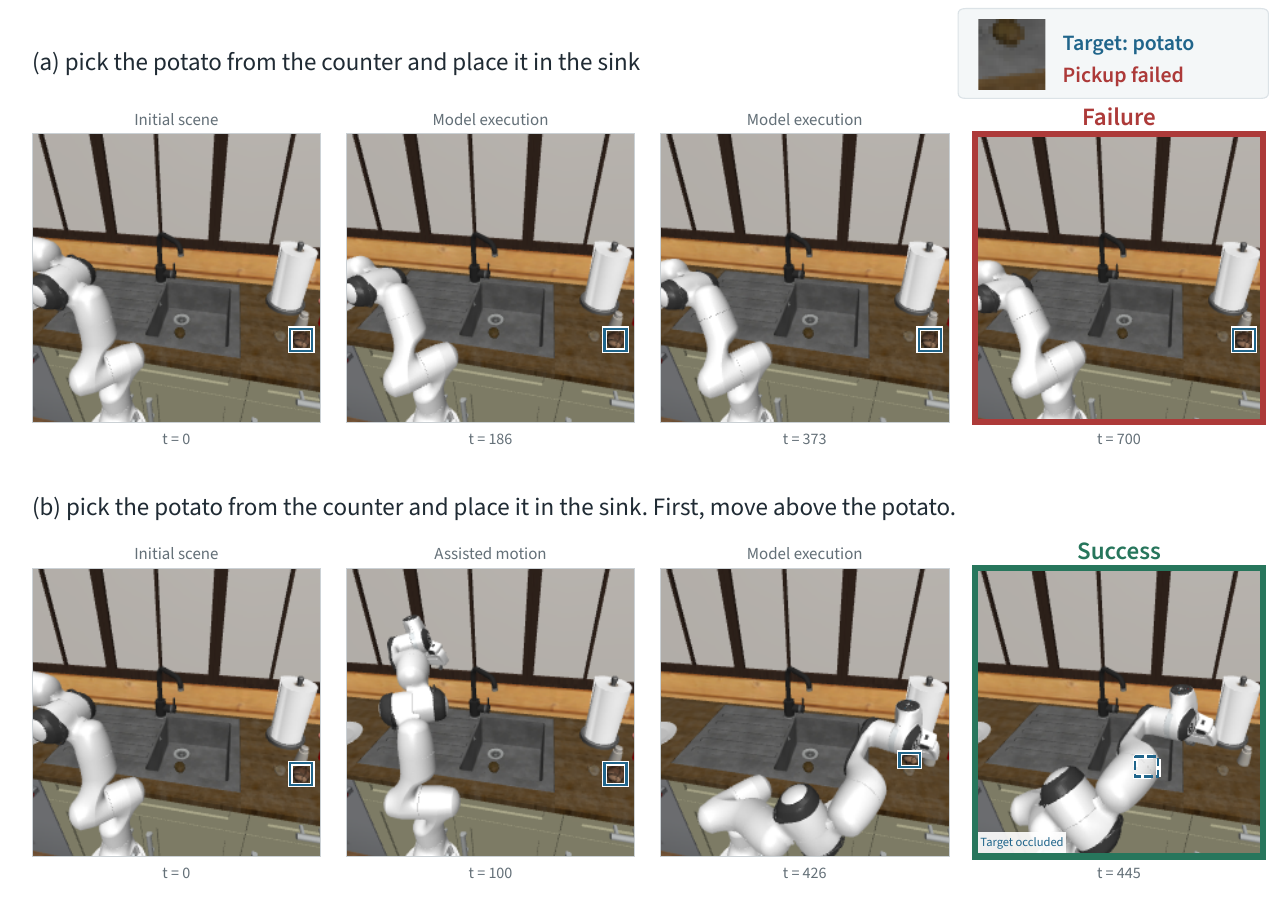}

\caption{\textbf{Target acquisition failure.} This task corresponds to \texttt{PnPCounterToSink} in RoboCasa atomic tasks.}

\label{fig:assisted-failure-category-pickup-failed-02-PnPCounterToSink-ep22-8855833b-figure-2x4}
\end{minipage}
\hfill
\begin{minipage}[t]{0.48\textwidth}
\vspace{0pt}
\centering

\includegraphics[width=\linewidth]{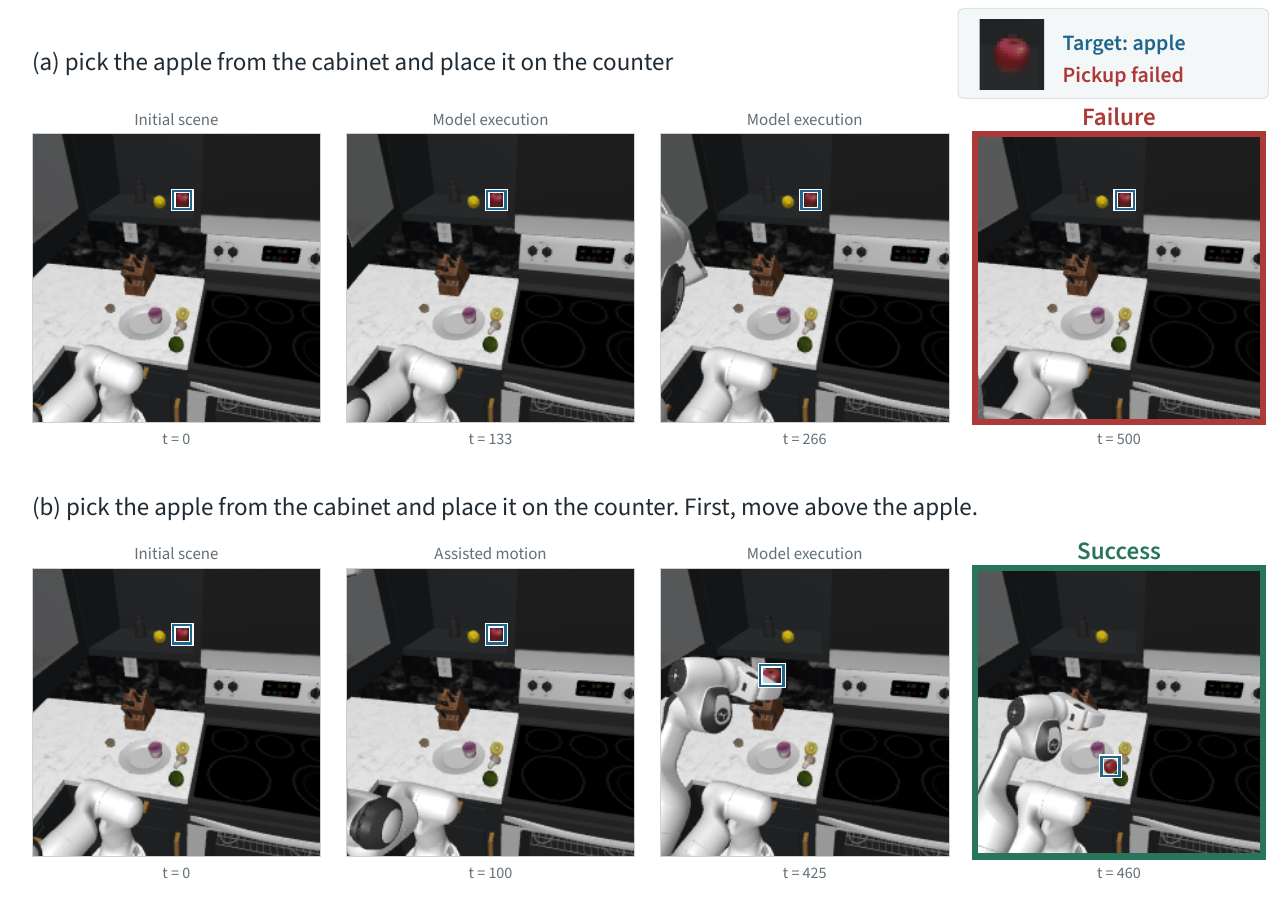}

\caption{\textbf{Target acquisition failure.} This task corresponds to \texttt{PnPCabToCounter} in RoboCasa atomic tasks.}

\label{fig:assisted-failure-category-pickup-failed-03-PnPCabToCounter-ep20-9653affa-figure-2x4}
\end{minipage}
\par\vspace{3pt}
\begin{minipage}[t]{0.48\textwidth}
\vspace{0pt}
\centering

\includegraphics[width=\linewidth]{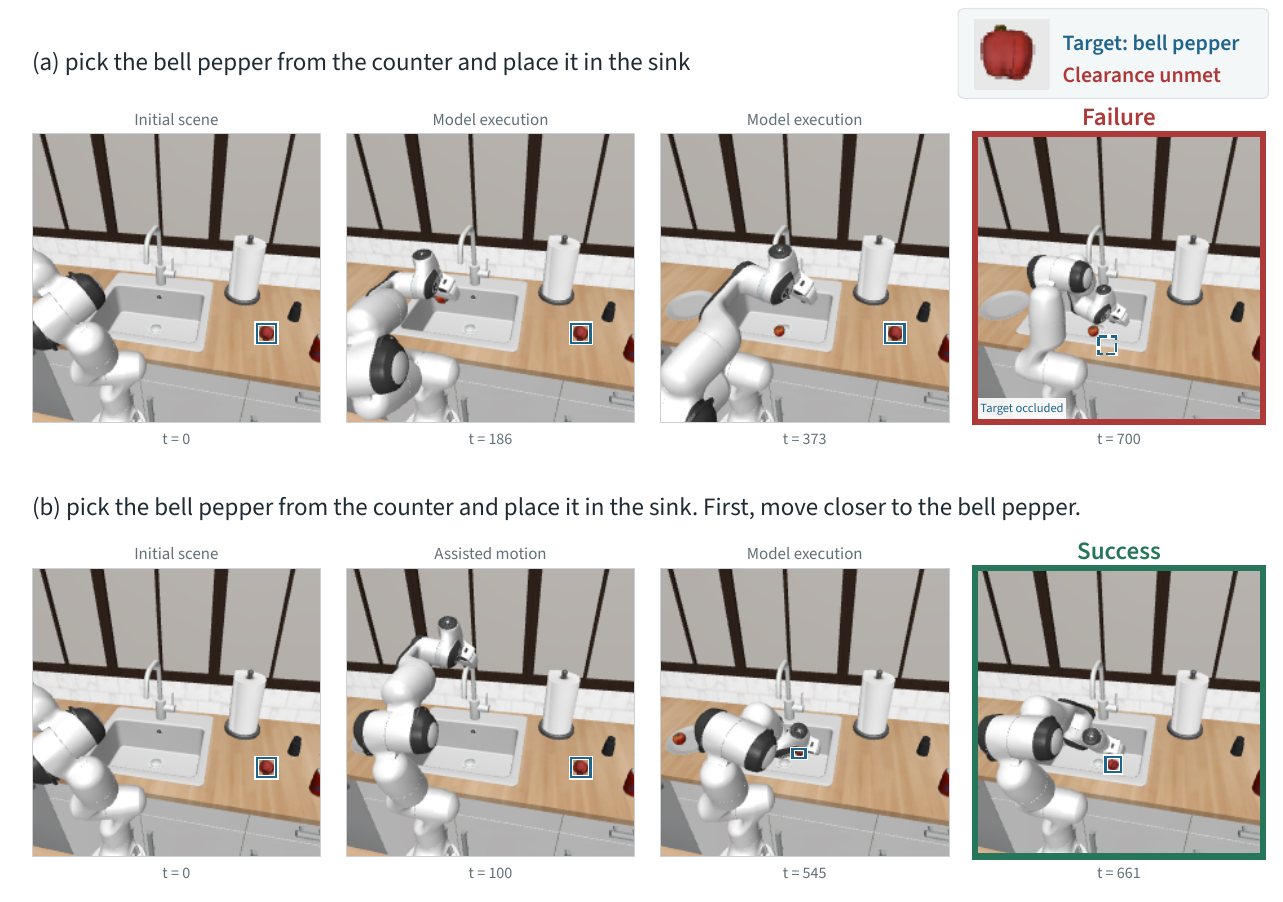}

\caption{\textbf{Insufficient release clearance.} This task corresponds to \texttt{PnPCounterToSink} in RoboCasa atomic tasks.}

\label{fig:assisted-failure-category-release-clearance-01-PnPCounterToSink-ep9-c50ceabc-figure-2x4}
\end{minipage}
\hfill
\begin{minipage}[t]{0.48\textwidth}
\vspace{0pt}
\centering

\includegraphics[width=\linewidth]{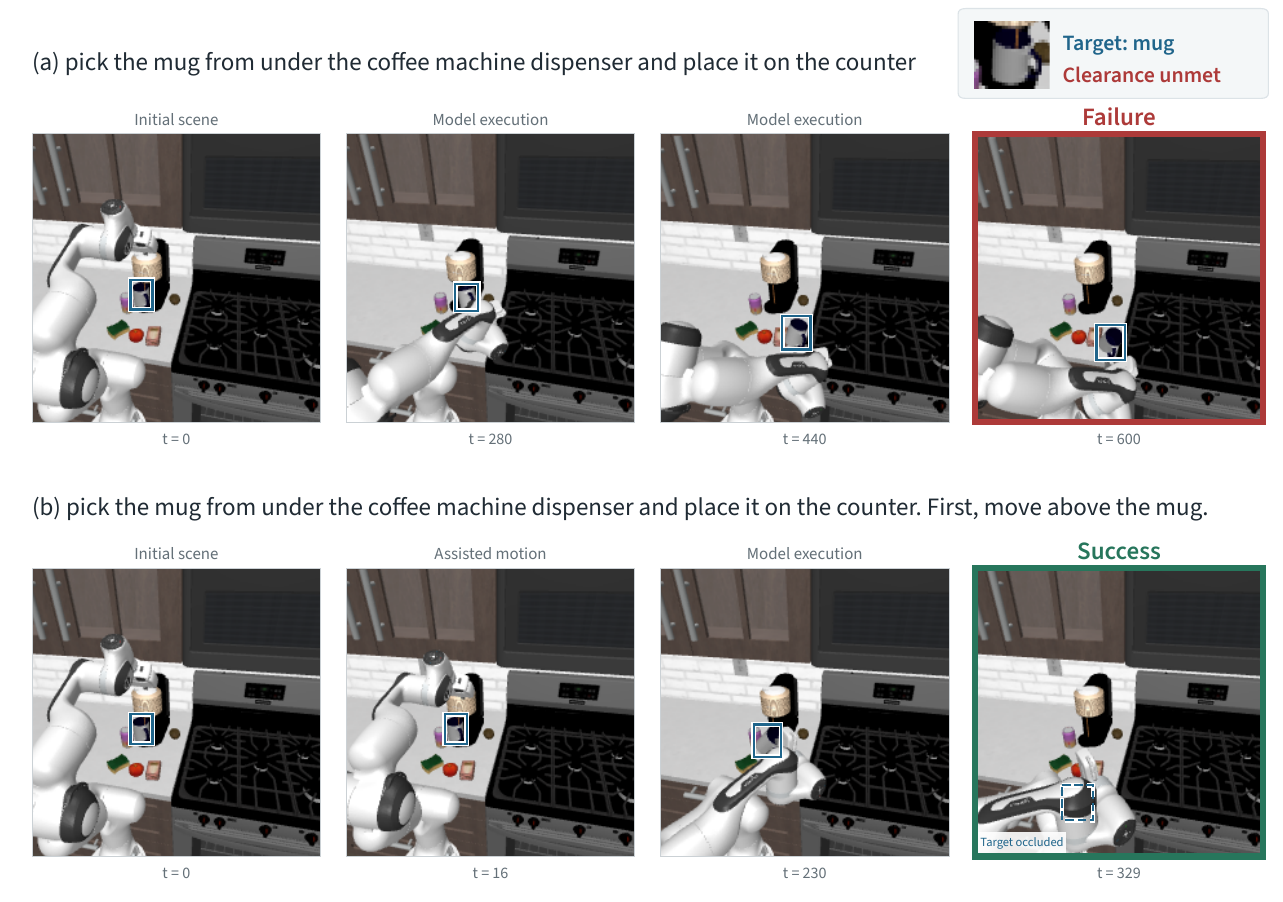}

\caption{\textbf{Insufficient release clearance.} This task corresponds to \texttt{CoffeeServeMug} in RoboCasa atomic tasks.}

\label{fig:assisted-failure-category-release-clearance-02-CoffeeServeMug-ep6-1b86e5b1-figure-2x4}
\end{minipage}
\par\vspace{3pt}

\includegraphics[width=\textwidth]{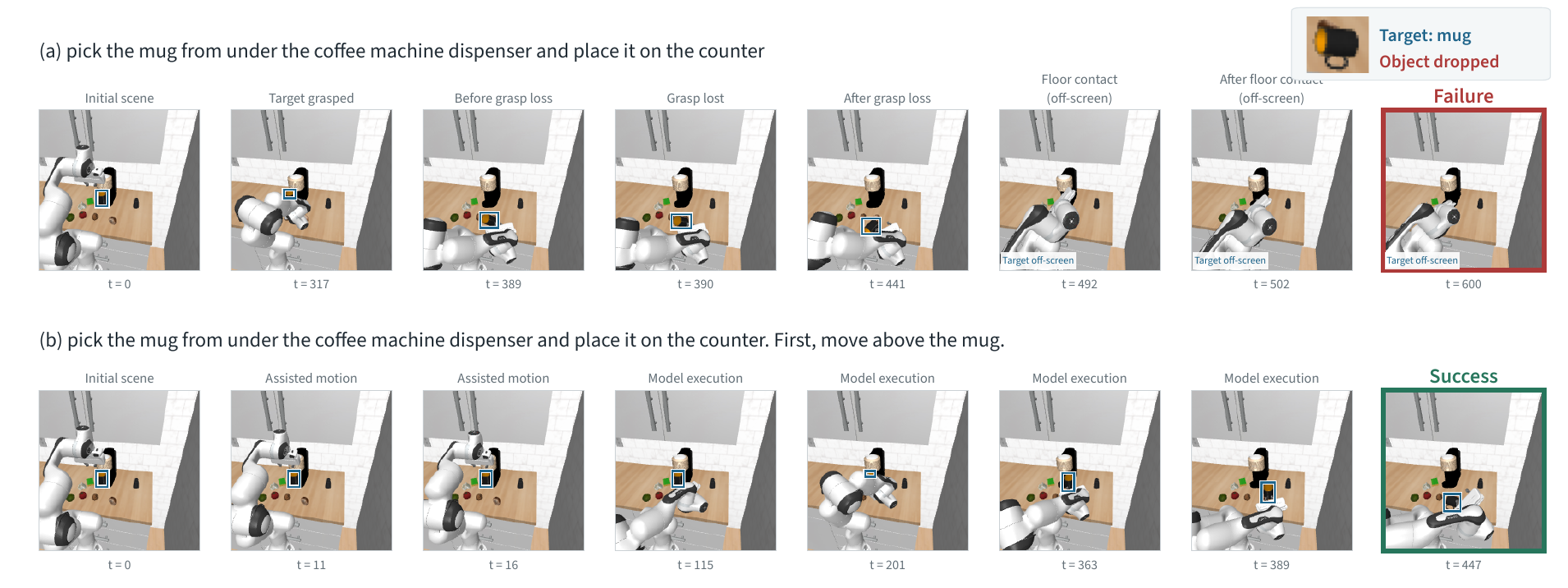}

\caption{\textbf{Object dropped to the floor.} This task corresponds to \texttt{CoffeeServeMug} in RoboCasa atomic tasks. Floor contact is off-screen and identified from recorded simulator evidence.}

\label{fig:assisted-failure-category-floor-drop-01-CoffeeServeMug-ep2-47b305a3-figure-2x8}
\end{figure*}
\begin{figure*}[p]
\centering

\includegraphics[width=\textwidth]{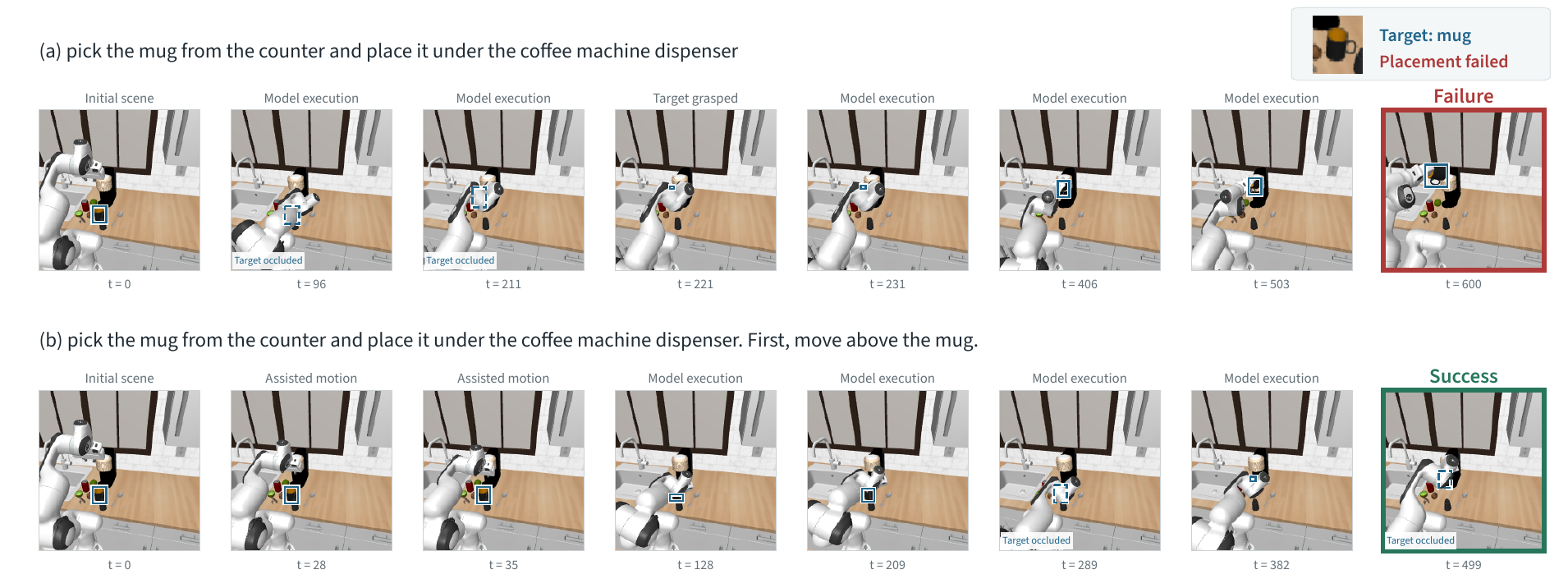}

\caption{\textbf{Incorrect placement.} This task corresponds to \texttt{CoffeeSetupMug} in RoboCasa atomic tasks.}

\label{fig:assisted-failure-category-placement-position-01-CoffeeSetupMug-ep17-05463875-figure-2x8}
\par\vspace{3pt}

\includegraphics[width=\textwidth]{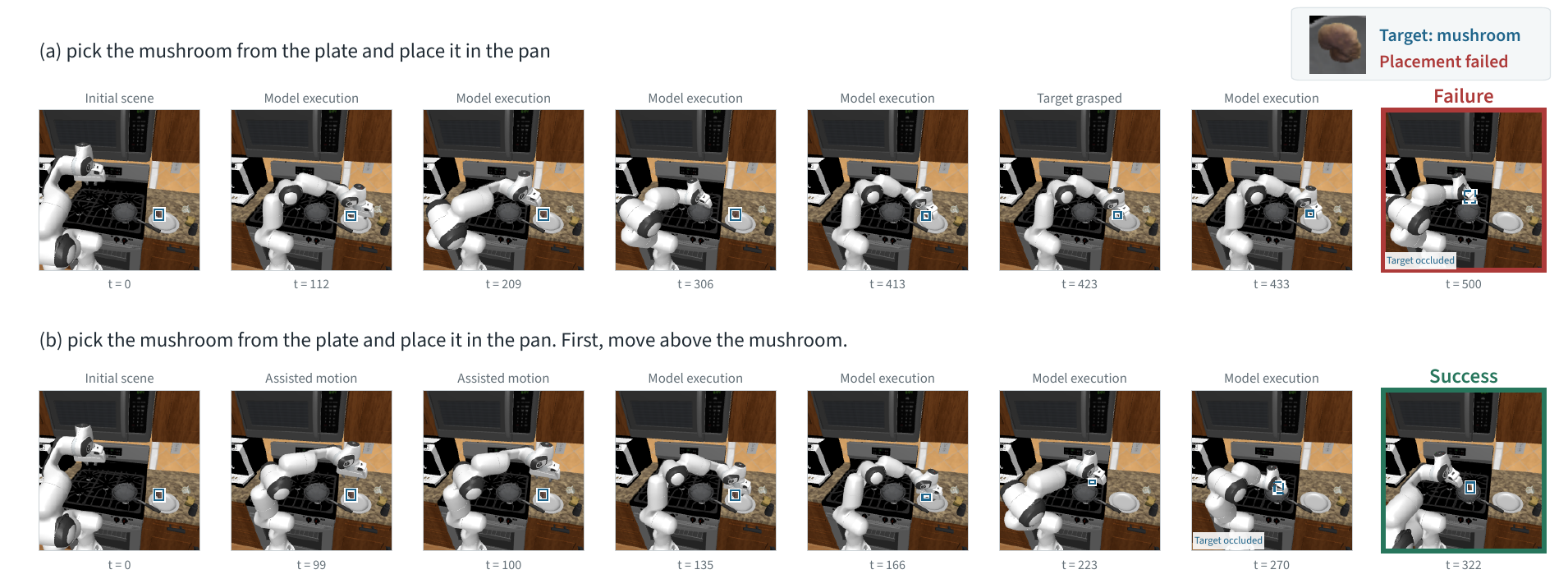}

\caption{\textbf{Incorrect placement.} This task corresponds to \texttt{PnPCounterToStove} in RoboCasa atomic tasks.}

\label{fig:assisted-failure-category-placement-position-02-PnPCounterToStove-ep13-3caf5da8-figure-2x8}
\par\vspace{3pt}

\includegraphics[width=\textwidth]{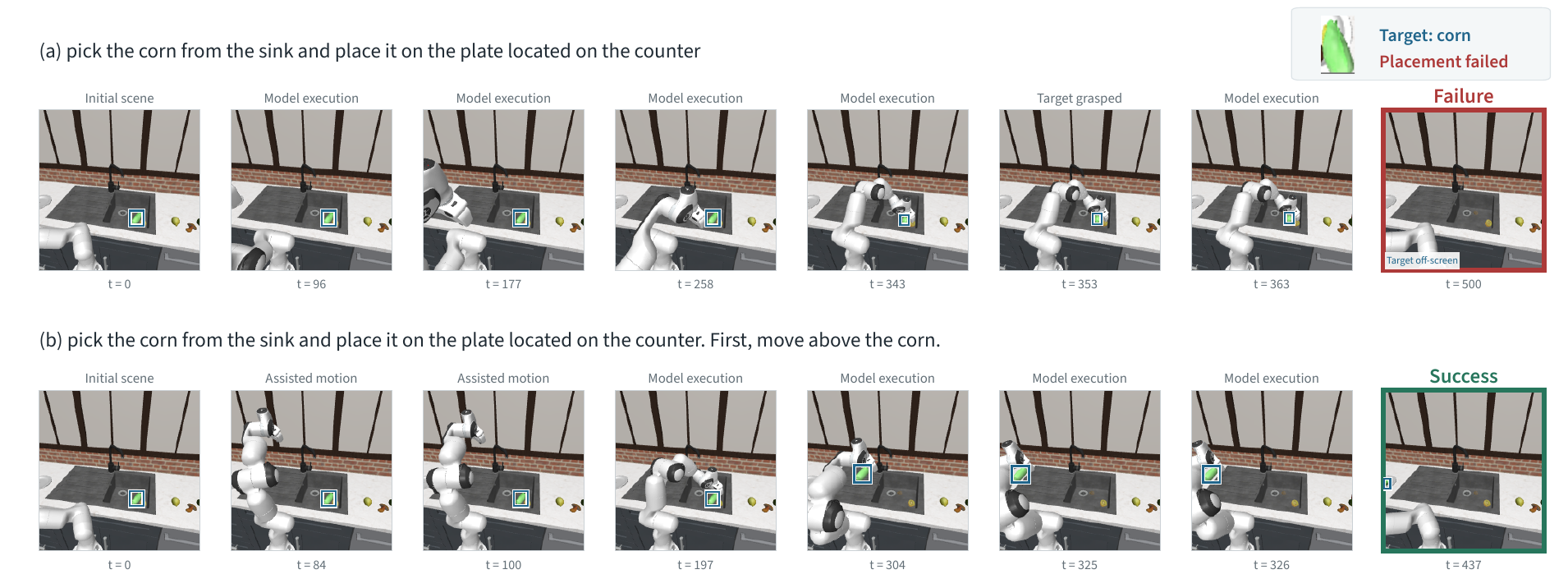}

\caption{\textbf{Incorrect placement.} This task corresponds to \texttt{PnPSinkToCounter} in RoboCasa atomic tasks.}

\label{fig:assisted-failure-category-placement-position-03-PnPSinkToCounter-ep8-c68daad1-figure-2x8}
\end{figure*}
\begin{figure*}[p]
\centering

\includegraphics[width=\textwidth]{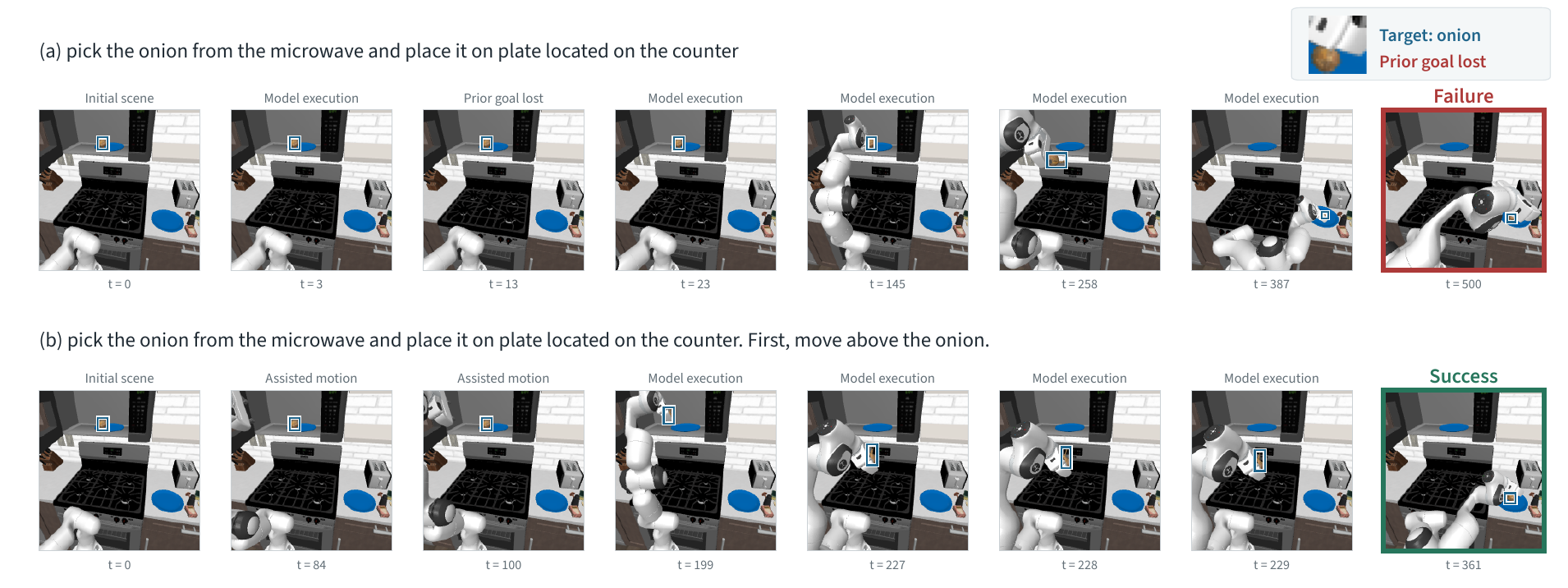}

\caption{\textbf{Violation of an earlier goal.} This task corresponds to \texttt{PnPMicrowaveToCounter} in RoboCasa atomic tasks.}

\label{fig:assisted-failure-category-progress-undone-01-PnPMicrowaveToCounter-ep9-af507df5-figure-2x8}
\par\vspace{3pt}

\includegraphics[width=\textwidth]{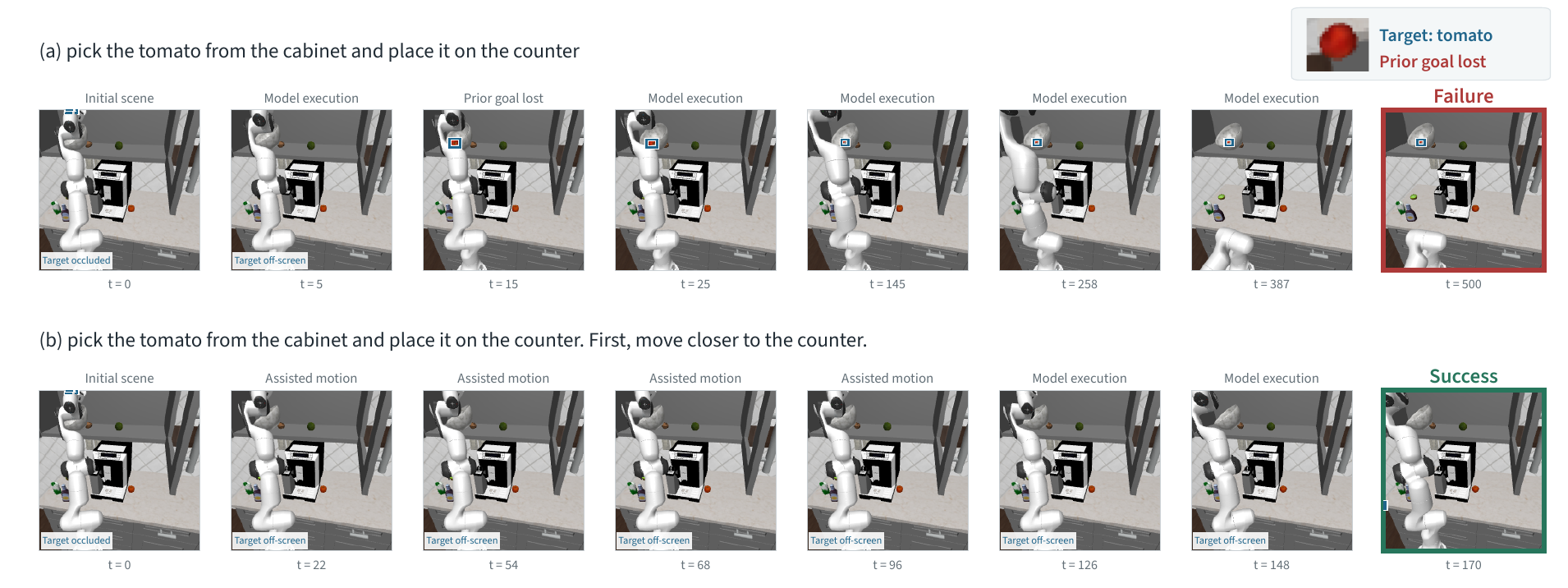}

\caption{\textbf{Violation of an earlier goal.} This task corresponds to \texttt{PnPCabToCounter} in RoboCasa atomic tasks.}

\label{fig:assisted-failure-category-progress-undone-02-PnPCabToCounter-ep4-1b256997-figure-2x8}
\par\vspace{3pt}

\includegraphics[width=\textwidth]{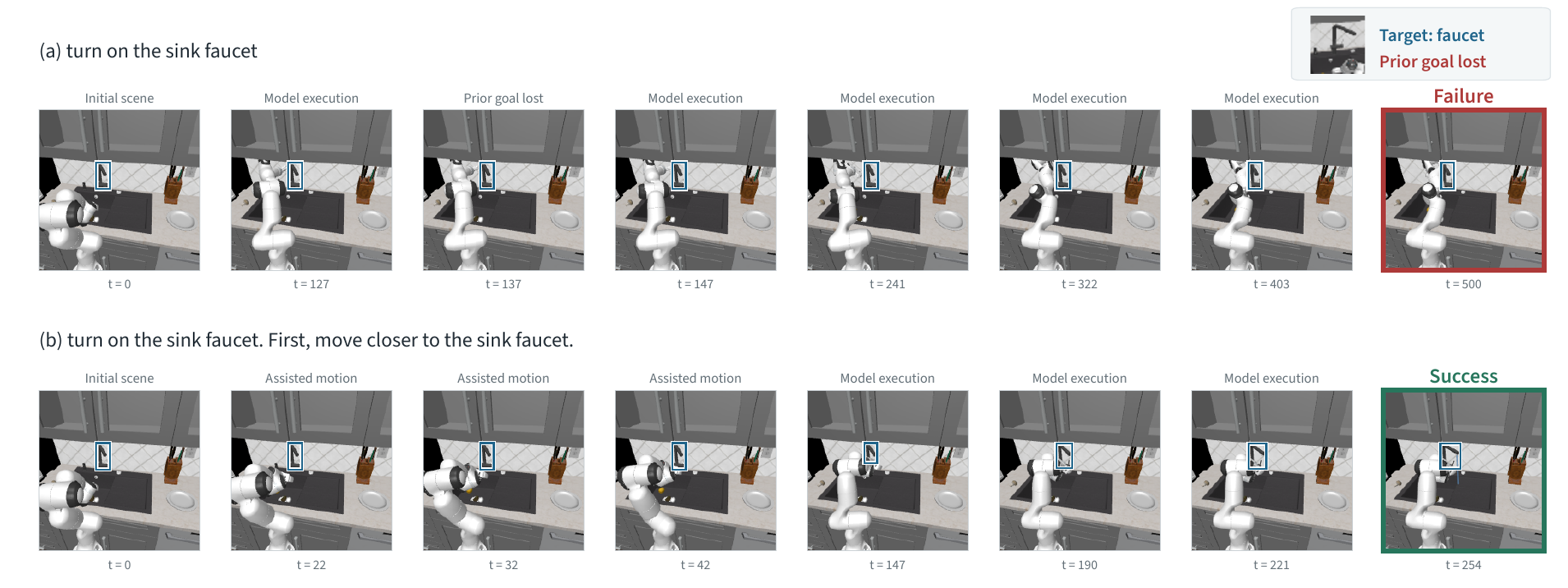}

\caption{\textbf{Violation of an earlier goal.} This task corresponds to \texttt{TurnOnSinkFaucet} in RoboCasa atomic tasks.}

\label{fig:assisted-failure-category-progress-undone-03-TurnOnSinkFaucet-ep4-394ab65e-figure-2x8}
\end{figure*}
\begin{figure*}[p]
\centering

\includegraphics[width=\textwidth]{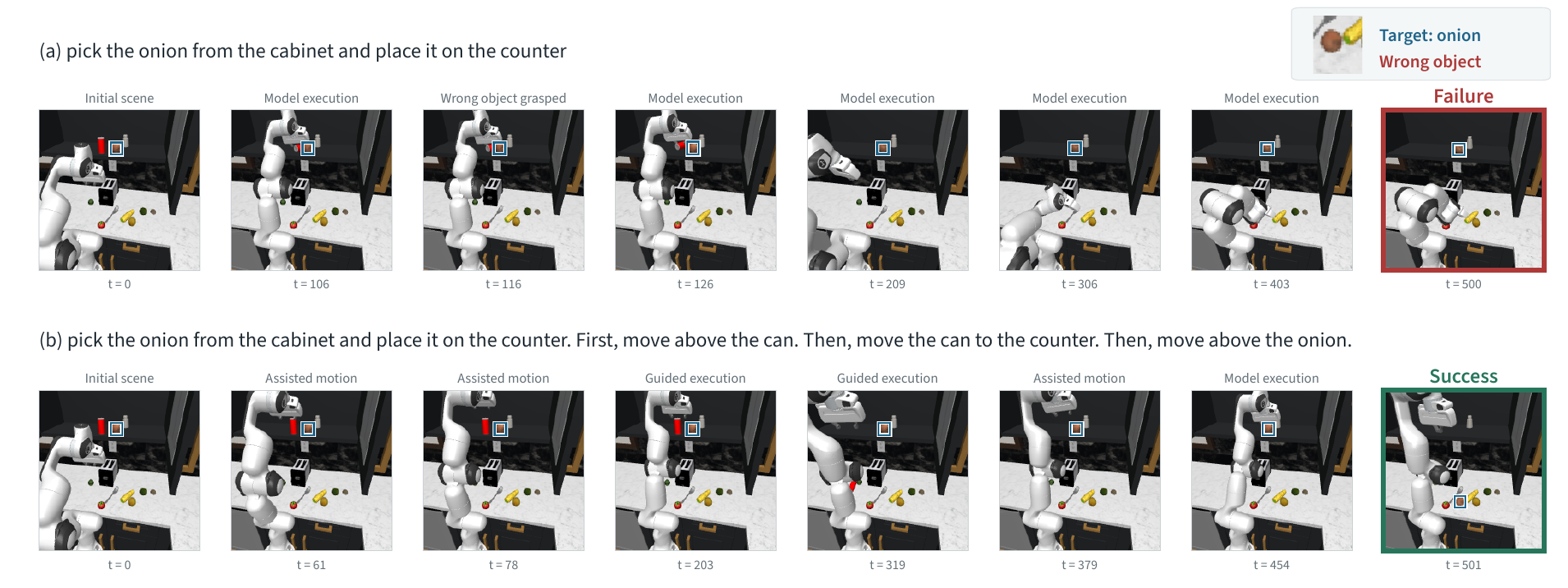}

\caption{\textbf{Wrong-object handling.} This task corresponds to \texttt{PnPCabToCounter} in RoboCasa atomic tasks.}

\label{fig:assisted-failure-category-wrong-object-01-PnPCabToCounter-ep16-d64523ad-figure-2x8}
\par\vspace{3pt}

\includegraphics[width=\textwidth]{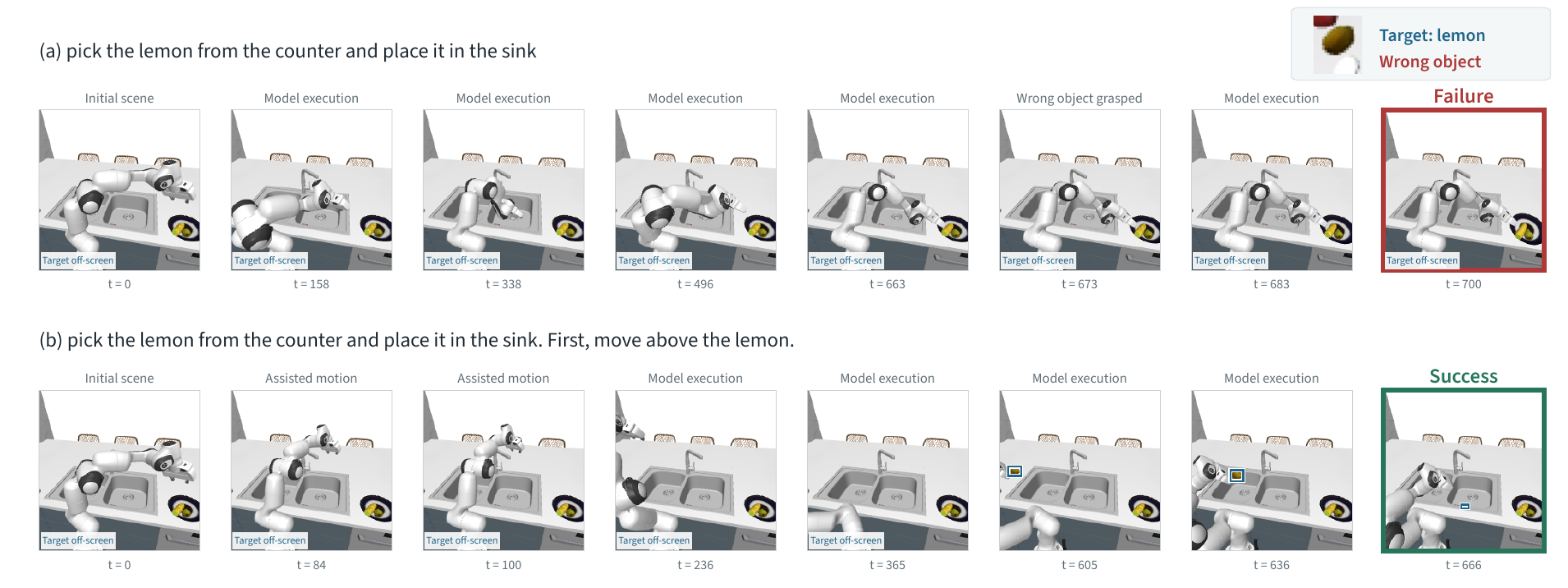}

\caption{\textbf{Wrong-object handling.} This task corresponds to \texttt{PnPCounterToSink} in RoboCasa atomic tasks.}

\label{fig:assisted-failure-category-wrong-object-02-PnPCounterToSink-ep16-bbfc7af2-figure-2x8}
\par\vspace{3pt}

\includegraphics[width=\textwidth]{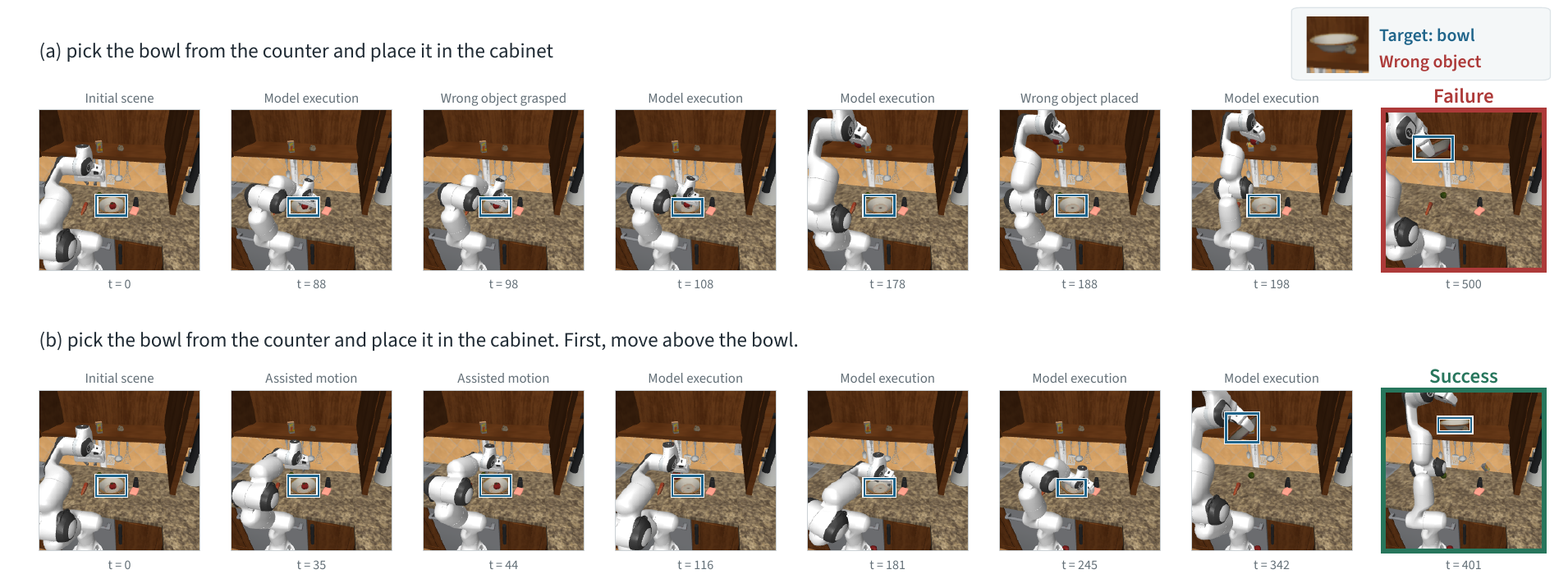}

\caption{\textbf{Wrong-object handling.} This task corresponds to \texttt{PnPCounterToCab} in RoboCasa atomic tasks.}

\label{fig:assisted-failure-category-wrong-object-03-PnPCounterToCab-ep7-a75f20b6-figure-2x8}
\end{figure*}
\begin{figure*}[p]
\centering
\begin{minipage}[t]{0.48\textwidth}
\vspace{0pt}
\centering

\includegraphics[width=\linewidth]{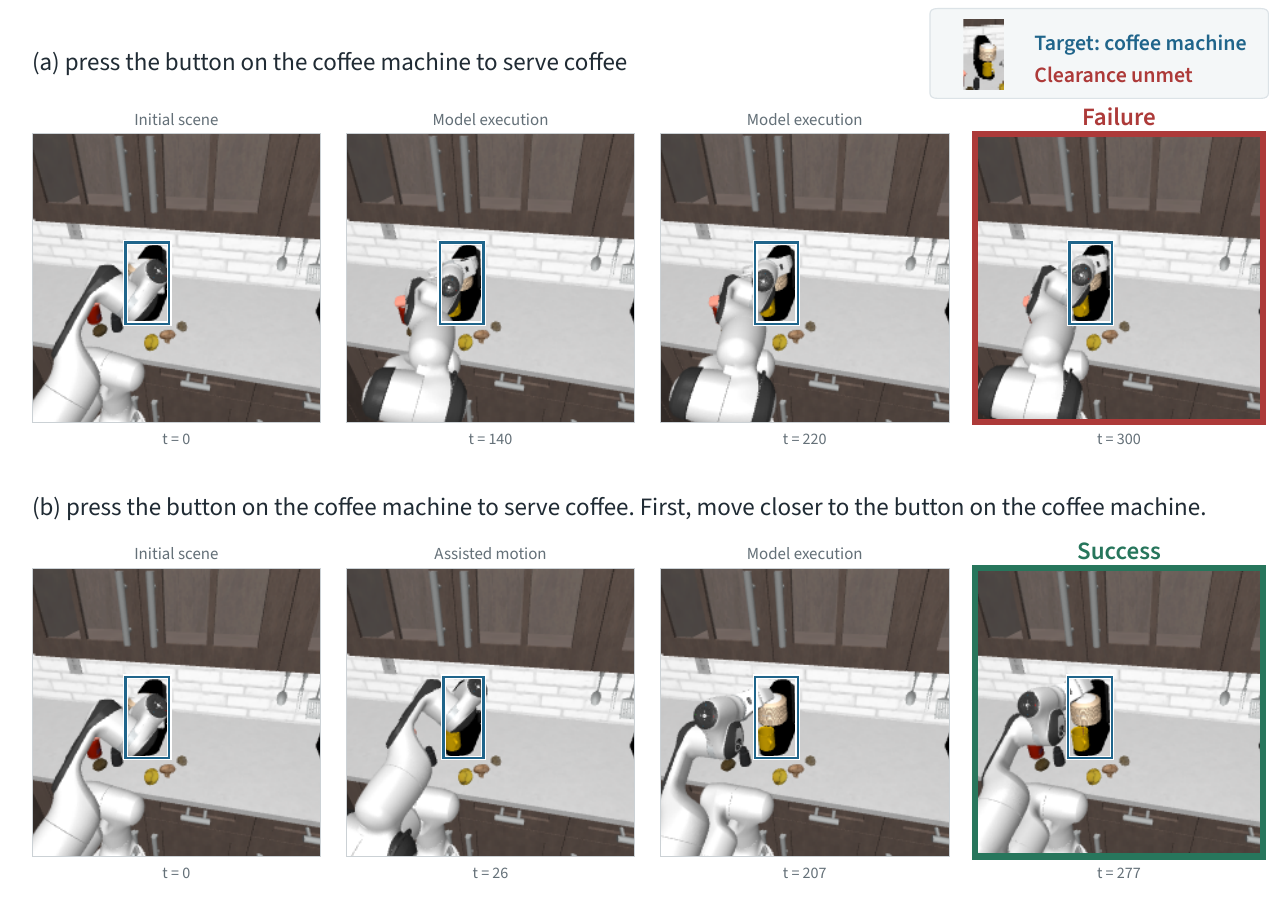}

\caption{\textbf{Insufficient release clearance.} This task corresponds to \texttt{CoffeePressButton} in RoboCasa atomic tasks.}

\label{fig:assisted-failure-category-release-clearance-03-CoffeePressButton-ep6-2afa2343-figure-2x4}
\end{minipage}
\hfill
\begin{minipage}[t]{0.48\textwidth}
\vspace{0pt}
\centering

\includegraphics[width=\linewidth]{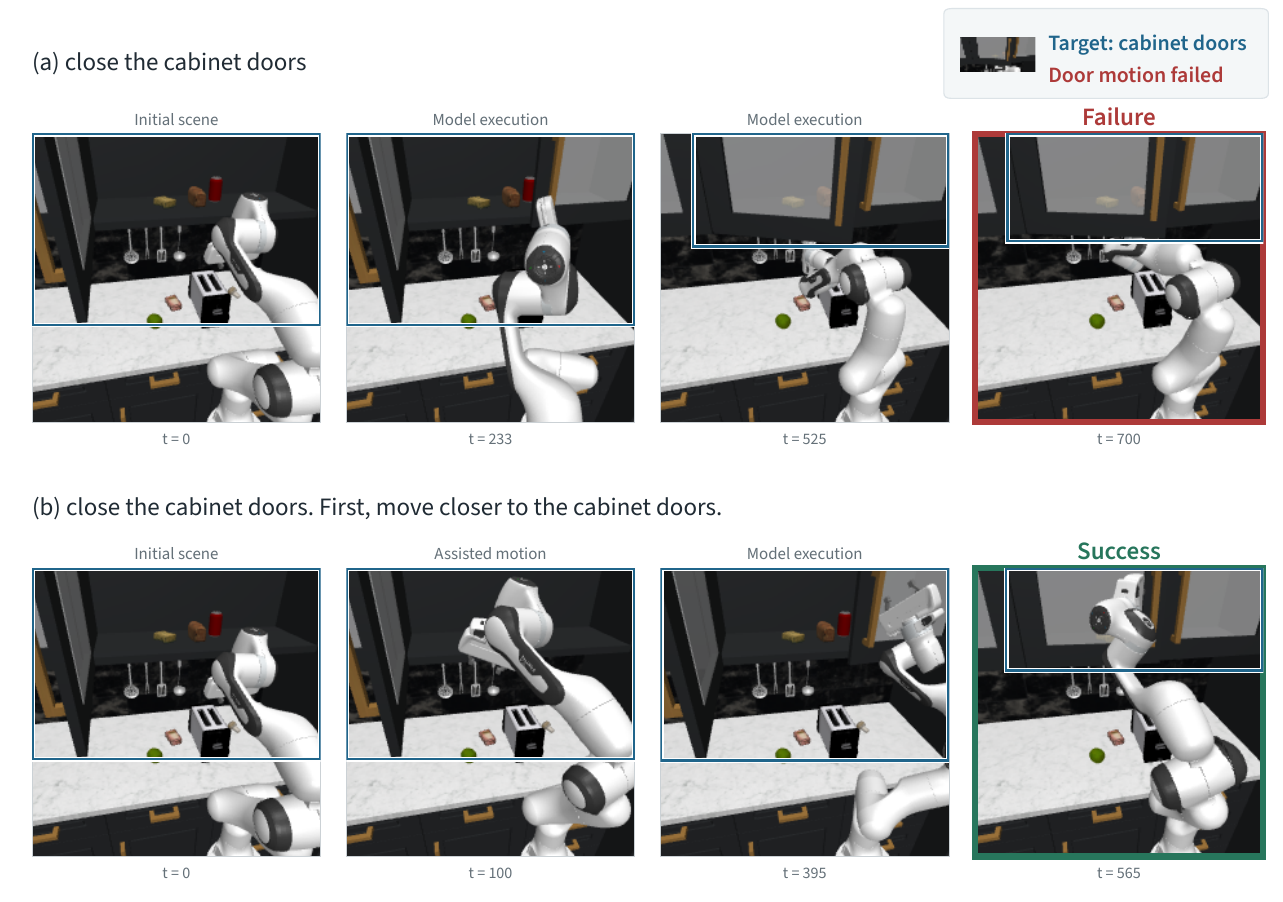}

\caption{\textbf{Closing cabinet doors.} This task corresponds to \texttt{CloseDoubleDoor} in RoboCasa atomic tasks.}

\label{fig:assisted-task-type-CloseDoubleDoor-figure-2x4}
\end{minipage}
\par\vspace{3pt}
\begin{minipage}[t]{0.48\textwidth}
\vspace{0pt}
\centering

\includegraphics[width=\linewidth]{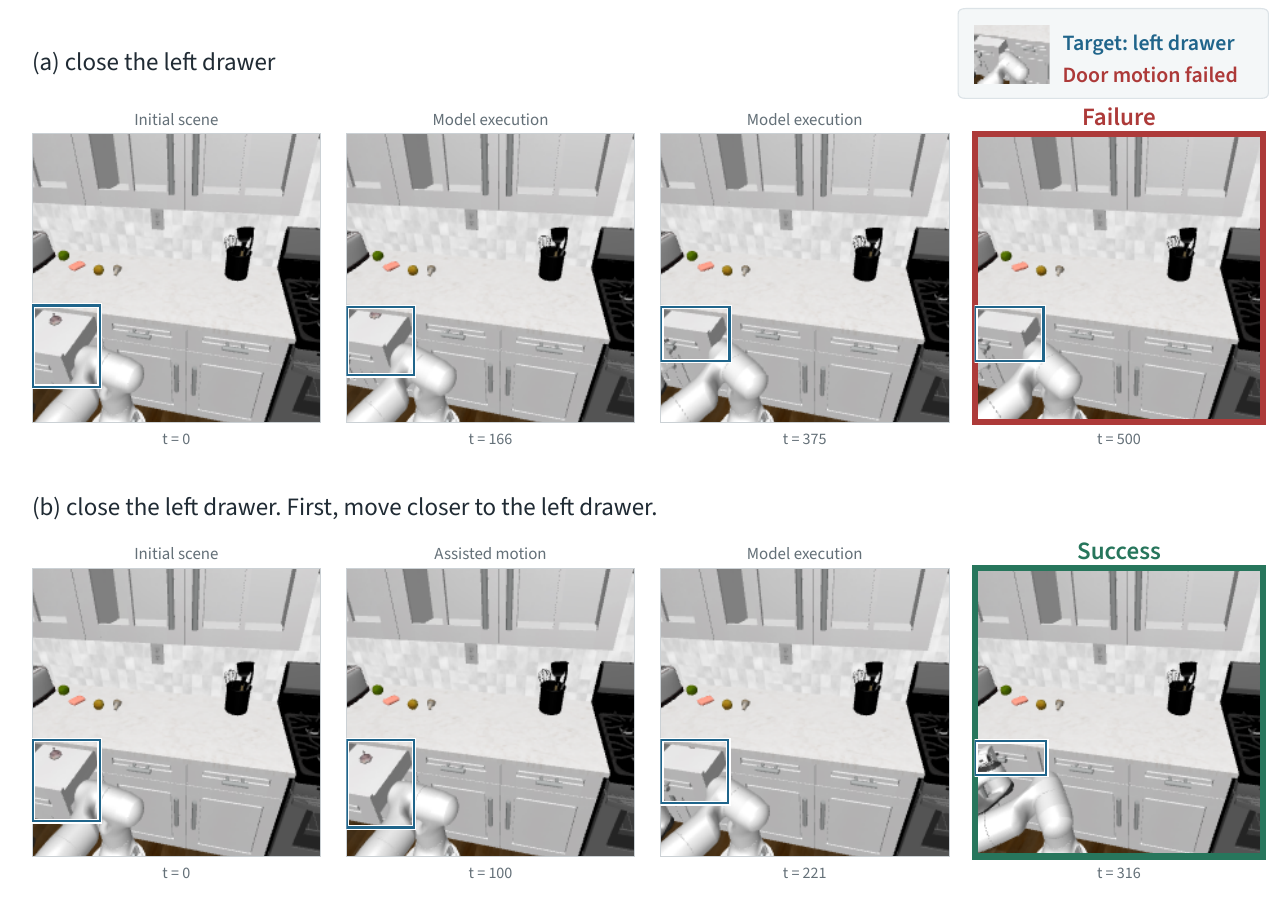}

\caption{\textbf{Closing a drawer.} This task corresponds to \texttt{CloseDrawer} in RoboCasa atomic tasks.}

\label{fig:assisted-task-type-CloseDrawer-figure-2x4}
\end{minipage}
\hfill
\begin{minipage}[t]{0.48\textwidth}
\vspace{0pt}
\centering

\includegraphics[width=\linewidth]{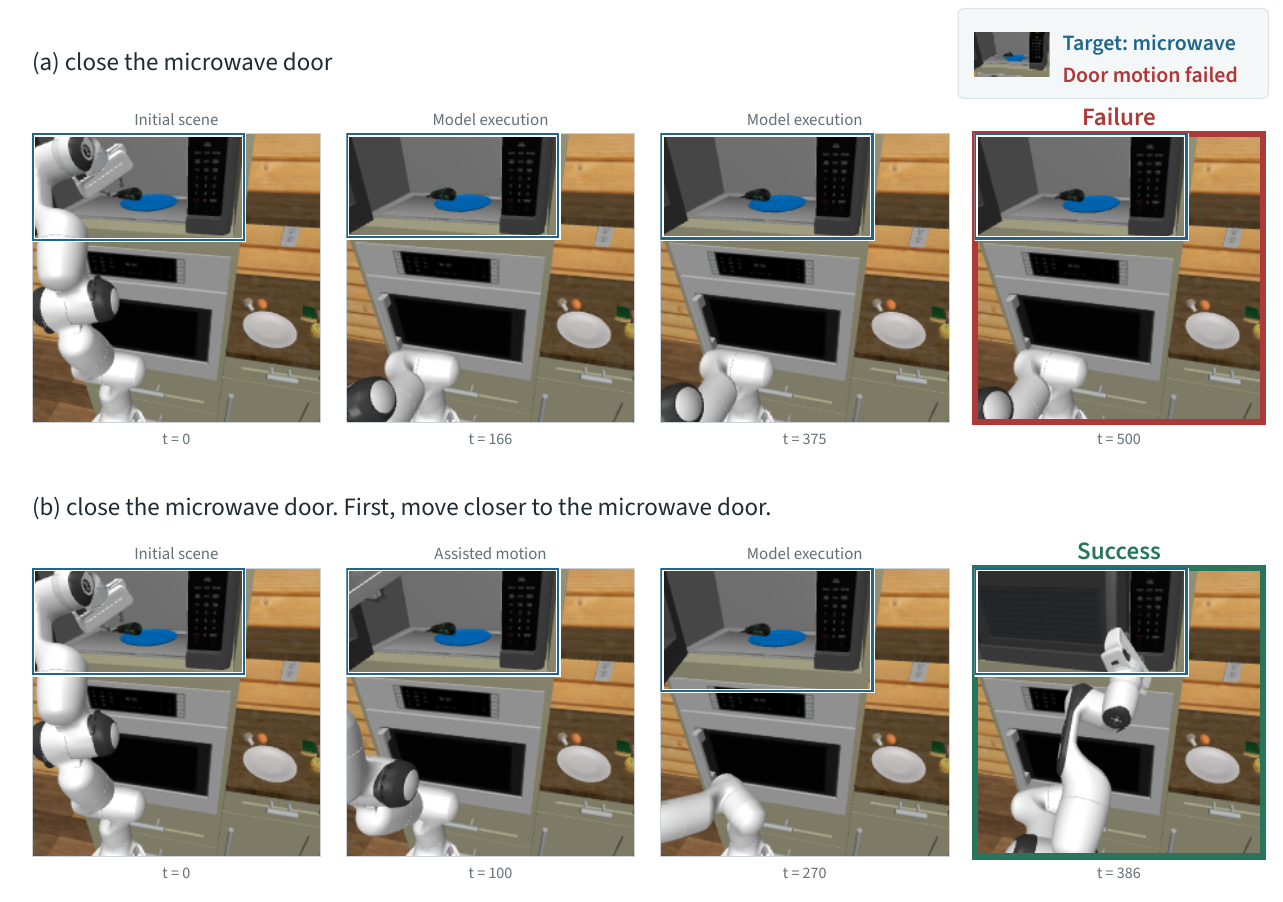}

\caption{\textbf{Closing a microwave door.} This task corresponds to \texttt{CloseSingleDoor} in RoboCasa atomic tasks.}

\label{fig:assisted-task-type-CloseSingleDoor-figure-2x4}
\end{minipage}
\par\vspace{3pt}
\begin{minipage}[t]{0.48\textwidth}
\vspace{0pt}
\centering

\includegraphics[width=\linewidth]{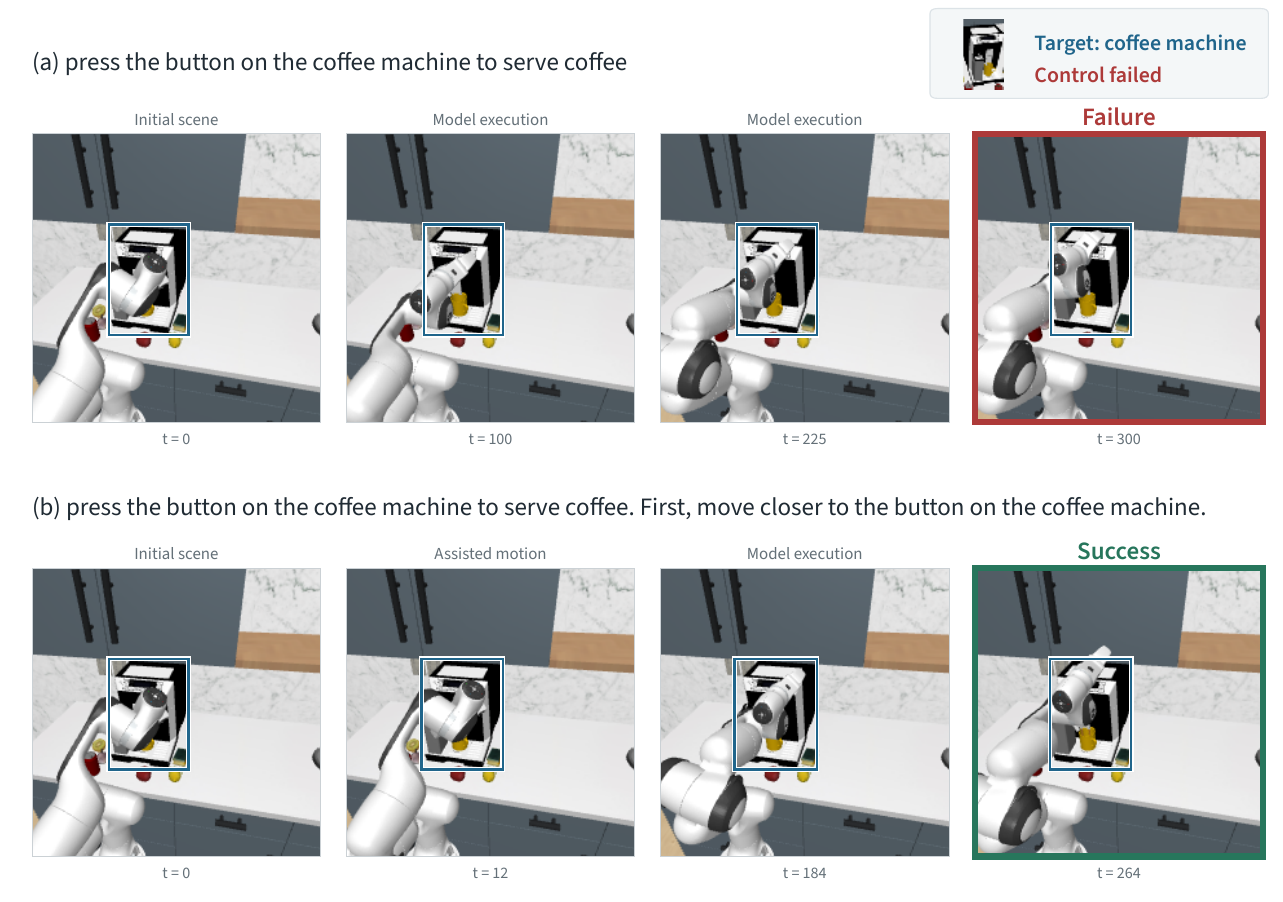}

\caption{\textbf{Activating the coffee machine.} This task corresponds to \texttt{CoffeePressButton} in RoboCasa atomic tasks.}

\label{fig:assisted-task-type-CoffeePressButton-figure-2x4}
\end{minipage}
\hfill
\begin{minipage}[t]{0.48\textwidth}
\vspace{0pt}
\centering

\includegraphics[width=\linewidth]{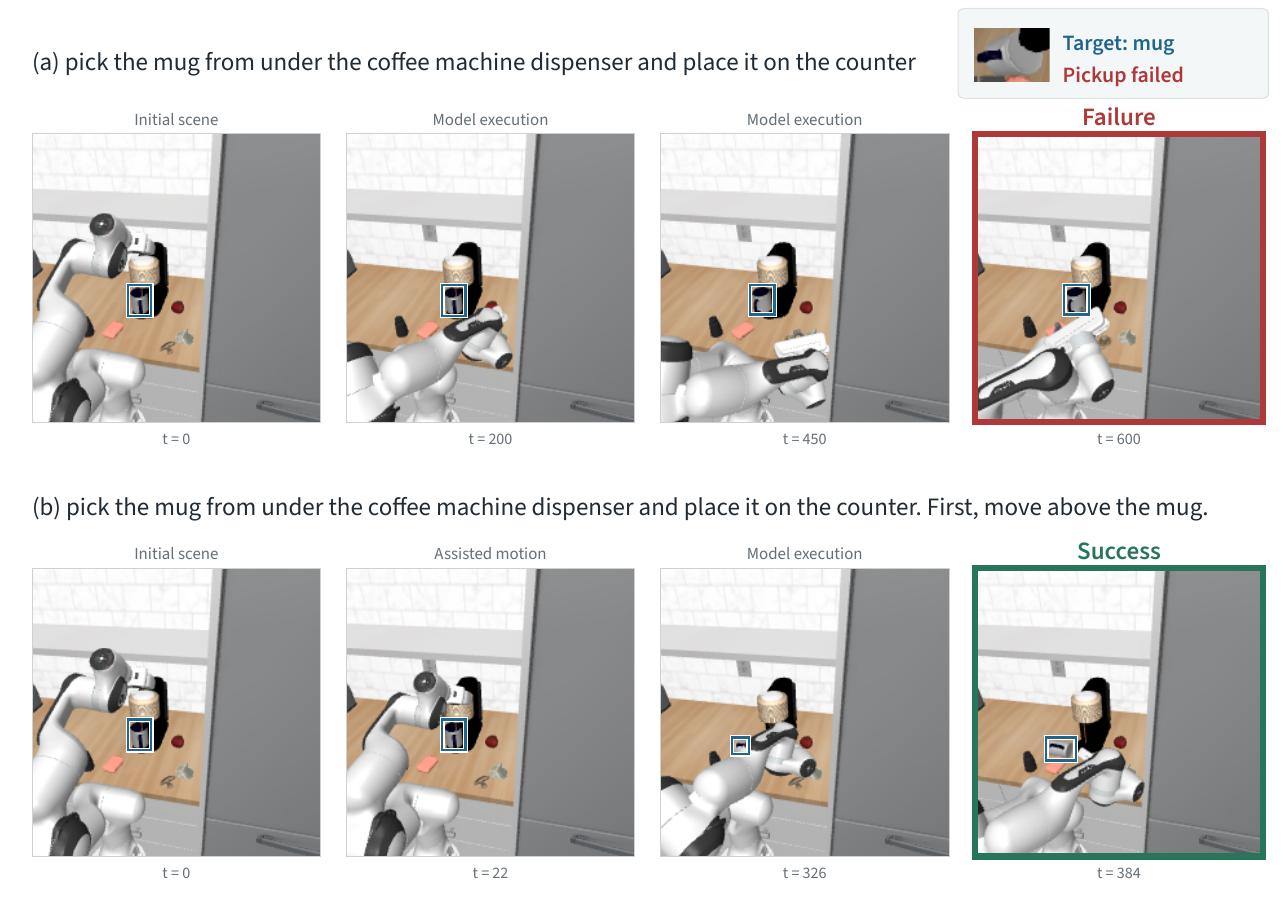}

\caption{\textbf{Removing a mug from the coffee machine.} This task corresponds to \texttt{CoffeeServeMug} in RoboCasa atomic tasks.}

\label{fig:assisted-task-type-CoffeeServeMug-figure-2x4}
\end{minipage}
\end{figure*}
\begin{figure*}[p]
\centering
\begin{minipage}[t]{0.48\textwidth}
\vspace{0pt}
\centering

\includegraphics[width=\linewidth]{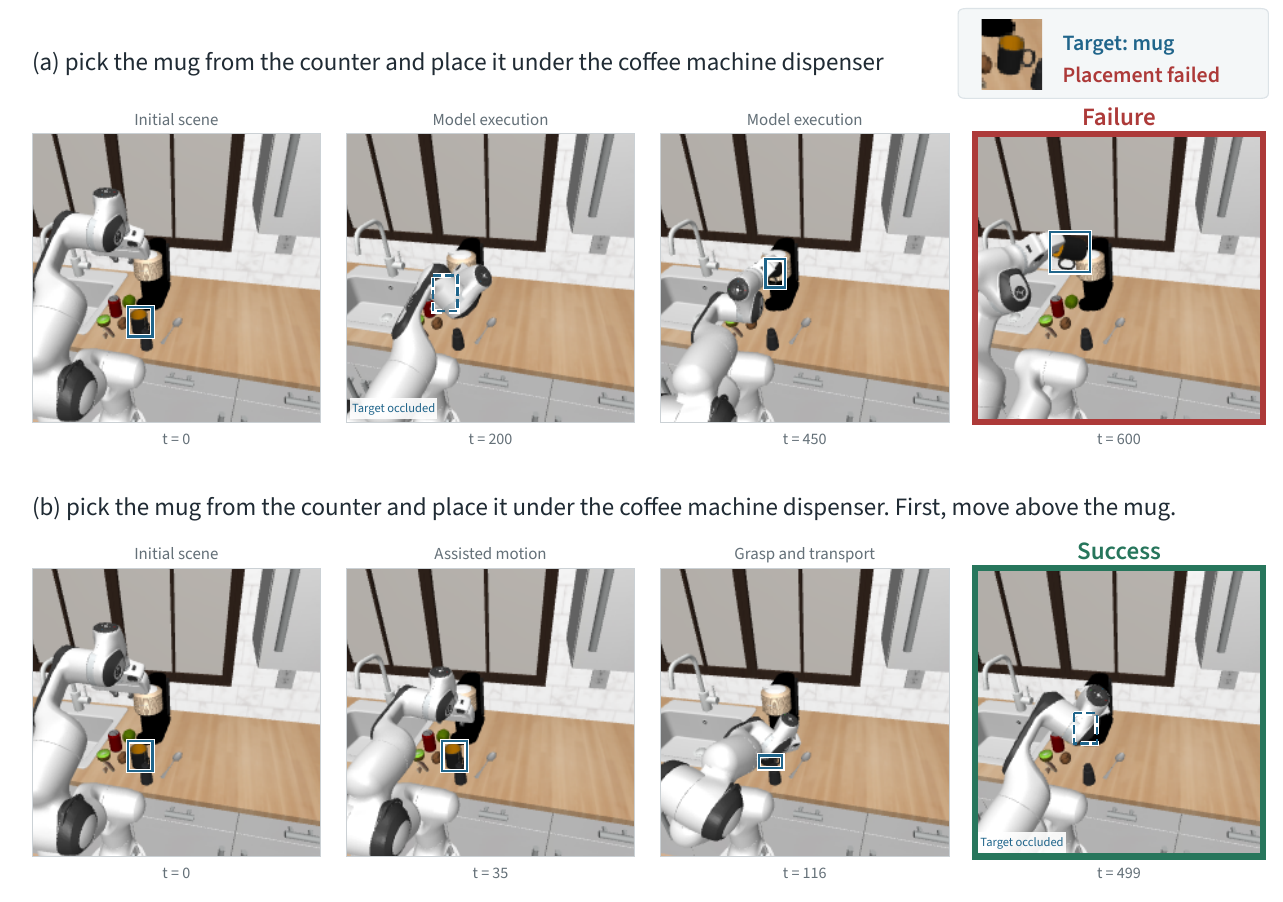}

\caption{\textbf{Positioning a mug beneath the dispenser.} This task corresponds to \texttt{CoffeeSetupMug} in RoboCasa atomic tasks.}

\label{fig:assisted-task-type-CoffeeSetupMug-figure-2x4}
\end{minipage}
\hfill
\begin{minipage}[t]{0.48\textwidth}
\vspace{0pt}
\centering

\includegraphics[width=\linewidth]{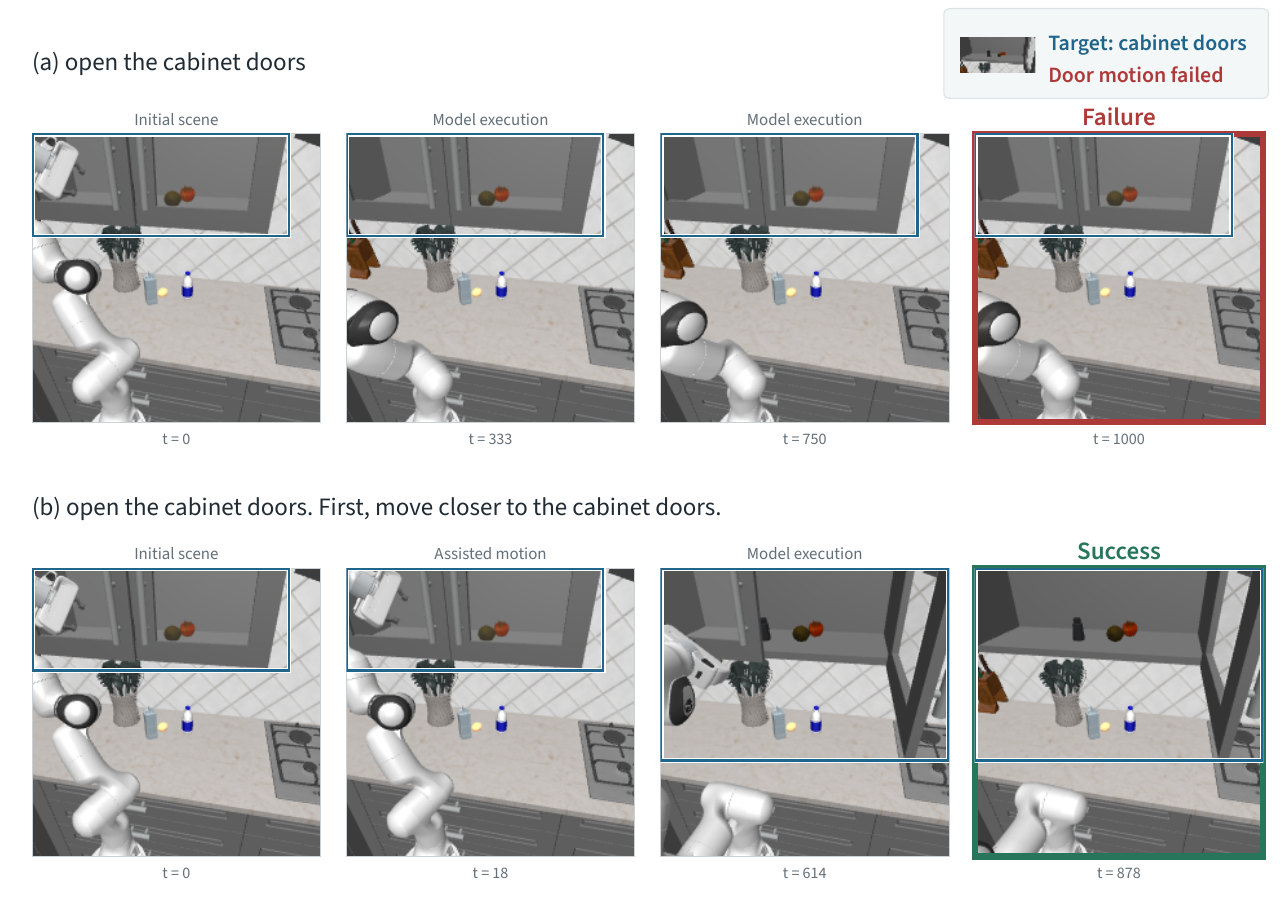}

\caption{\textbf{Opening cabinet doors.} This task corresponds to \texttt{OpenDoubleDoor} in RoboCasa atomic tasks.}

\label{fig:assisted-task-type-OpenDoubleDoor-figure-2x4}
\end{minipage}
\par\vspace{3pt}
\begin{minipage}[t]{0.48\textwidth}
\vspace{0pt}
\centering

\includegraphics[width=\linewidth]{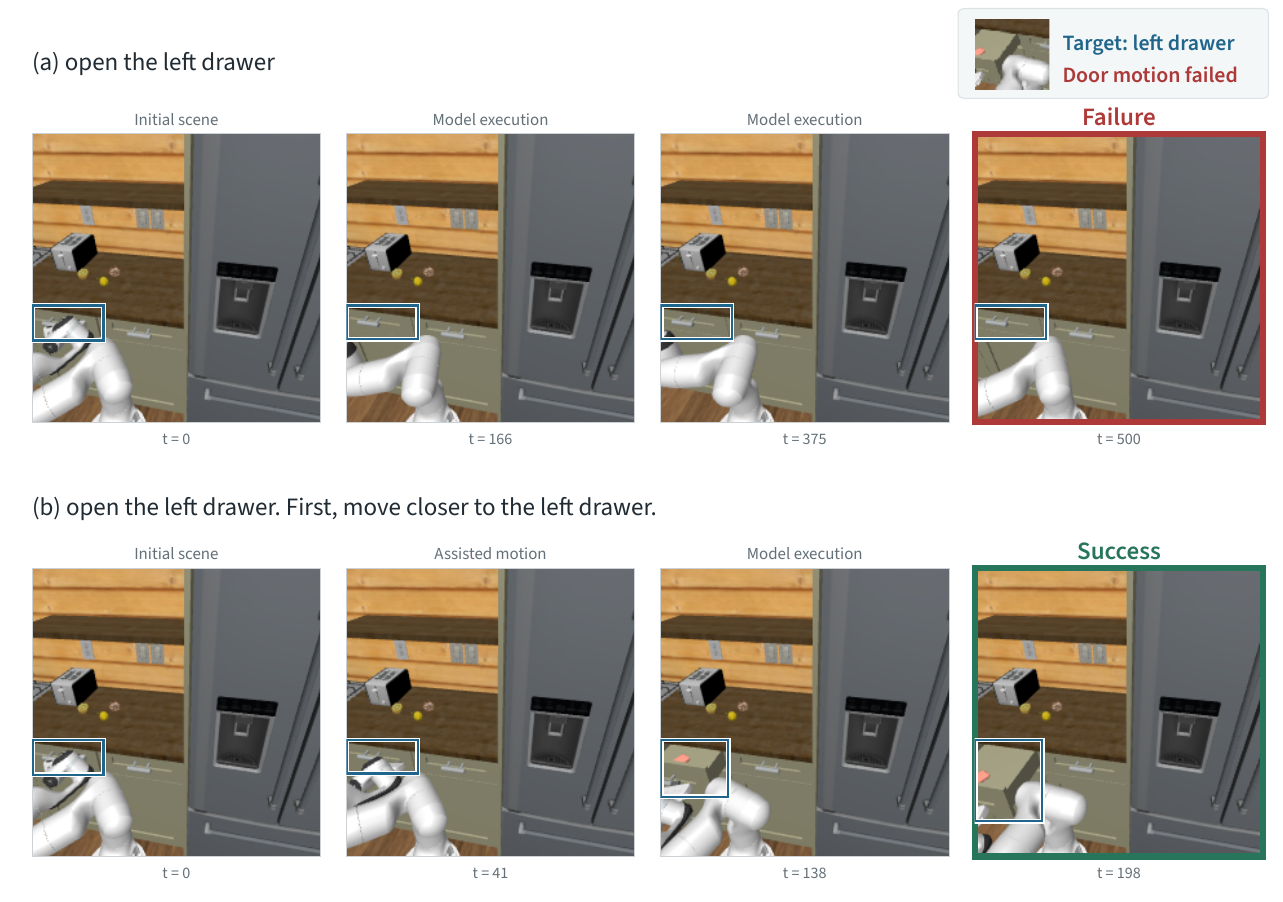}

\caption{\textbf{Opening a drawer.} This task corresponds to \texttt{OpenDrawer} in RoboCasa atomic tasks.}

\label{fig:assisted-task-type-OpenDrawer-figure-2x4}
\end{minipage}
\hfill
\begin{minipage}[t]{0.48\textwidth}
\vspace{0pt}
\centering

\includegraphics[width=\linewidth]{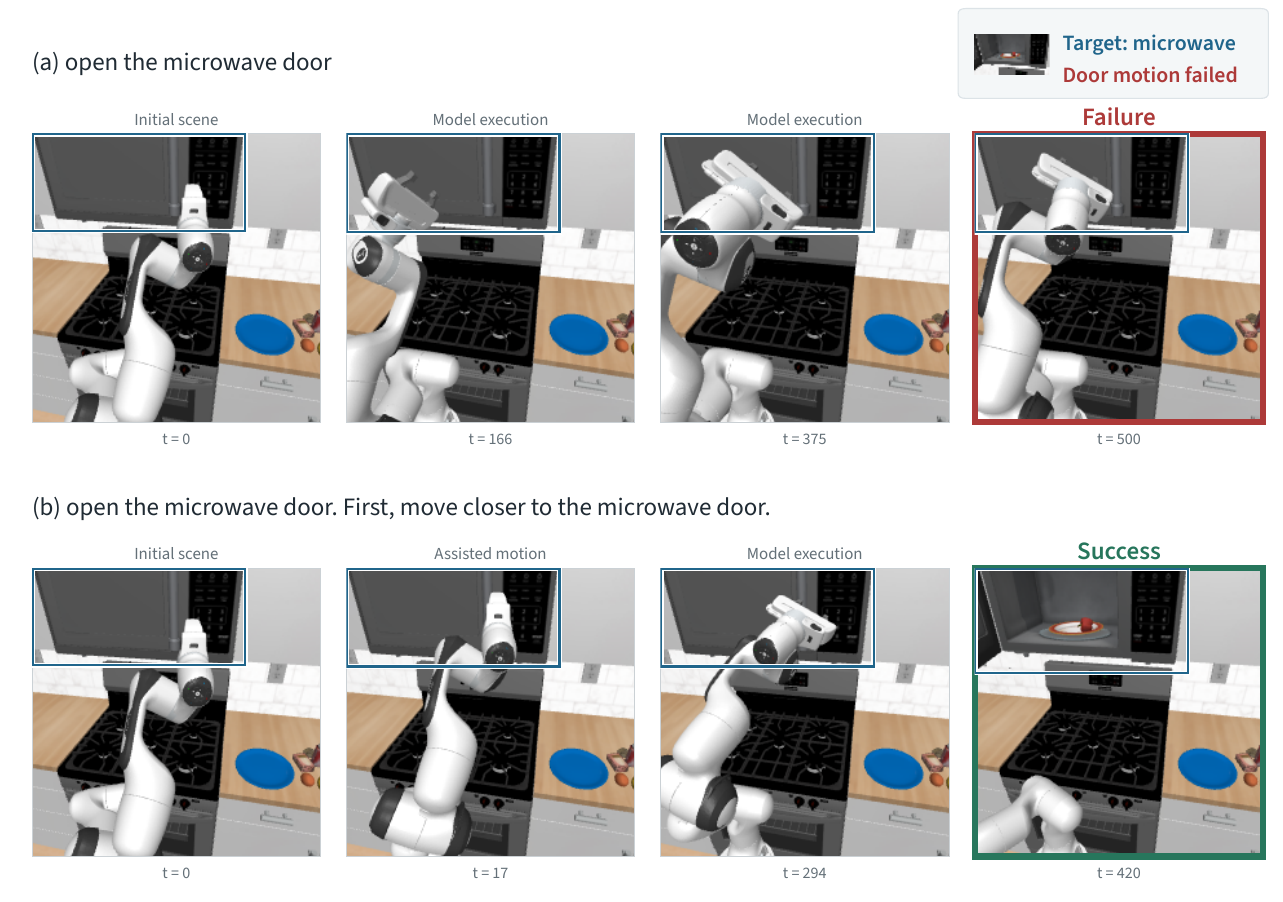}

\caption{\textbf{Opening a microwave door.} This task corresponds to \texttt{OpenSingleDoor} in RoboCasa atomic tasks.}

\label{fig:assisted-task-type-OpenSingleDoor-figure-2x4}
\end{minipage}
\par\vspace{3pt}
\begin{minipage}[t]{0.48\textwidth}
\vspace{0pt}
\centering

\includegraphics[width=\linewidth]{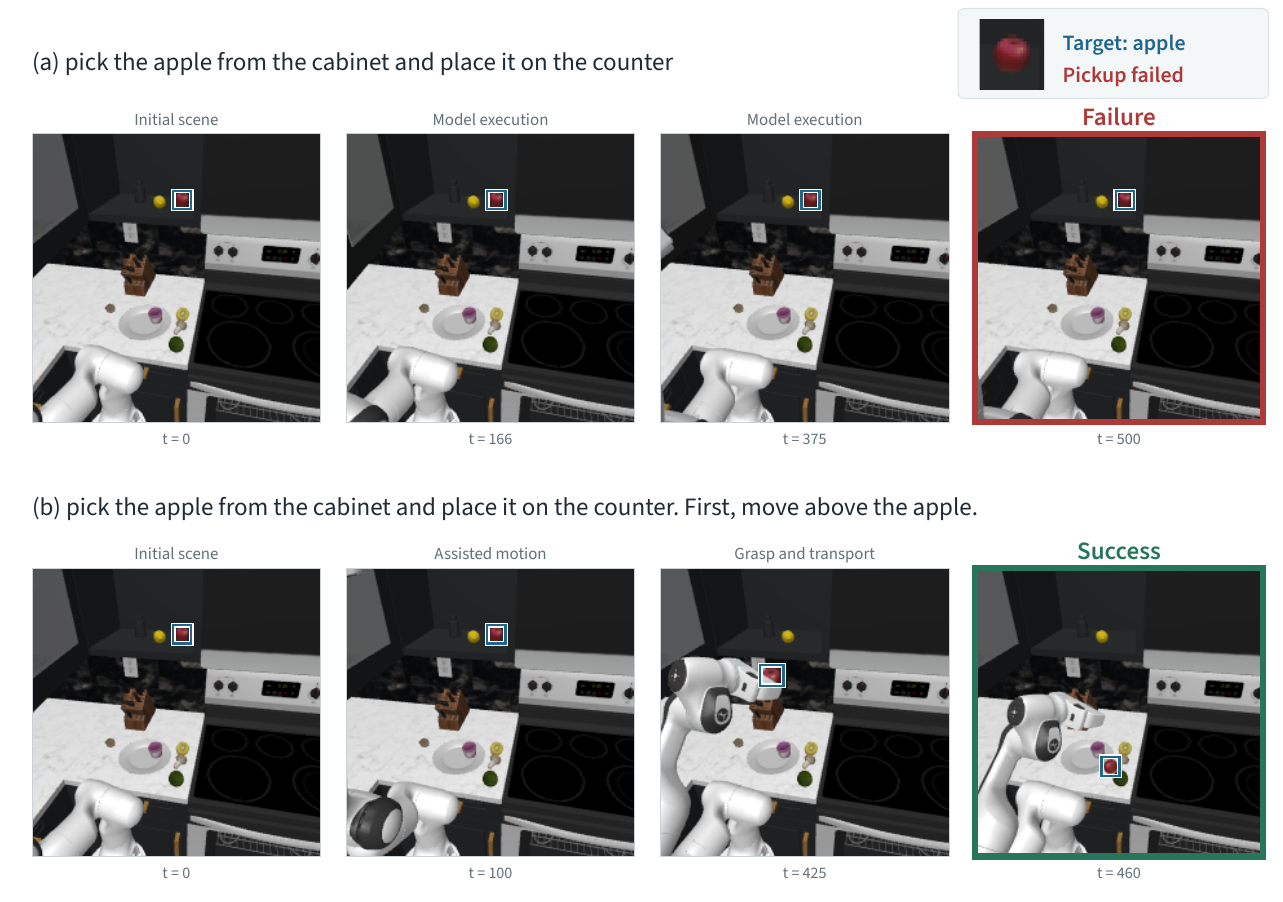}

\caption{\textbf{Cabinet-to-counter transfer.} This task corresponds to \texttt{PnPCabToCounter} in RoboCasa atomic tasks.}

\label{fig:assisted-task-type-PnPCabToCounter-figure-2x4}
\end{minipage}
\hfill
\begin{minipage}[t]{0.48\textwidth}
\vspace{0pt}
\centering

\includegraphics[width=\linewidth]{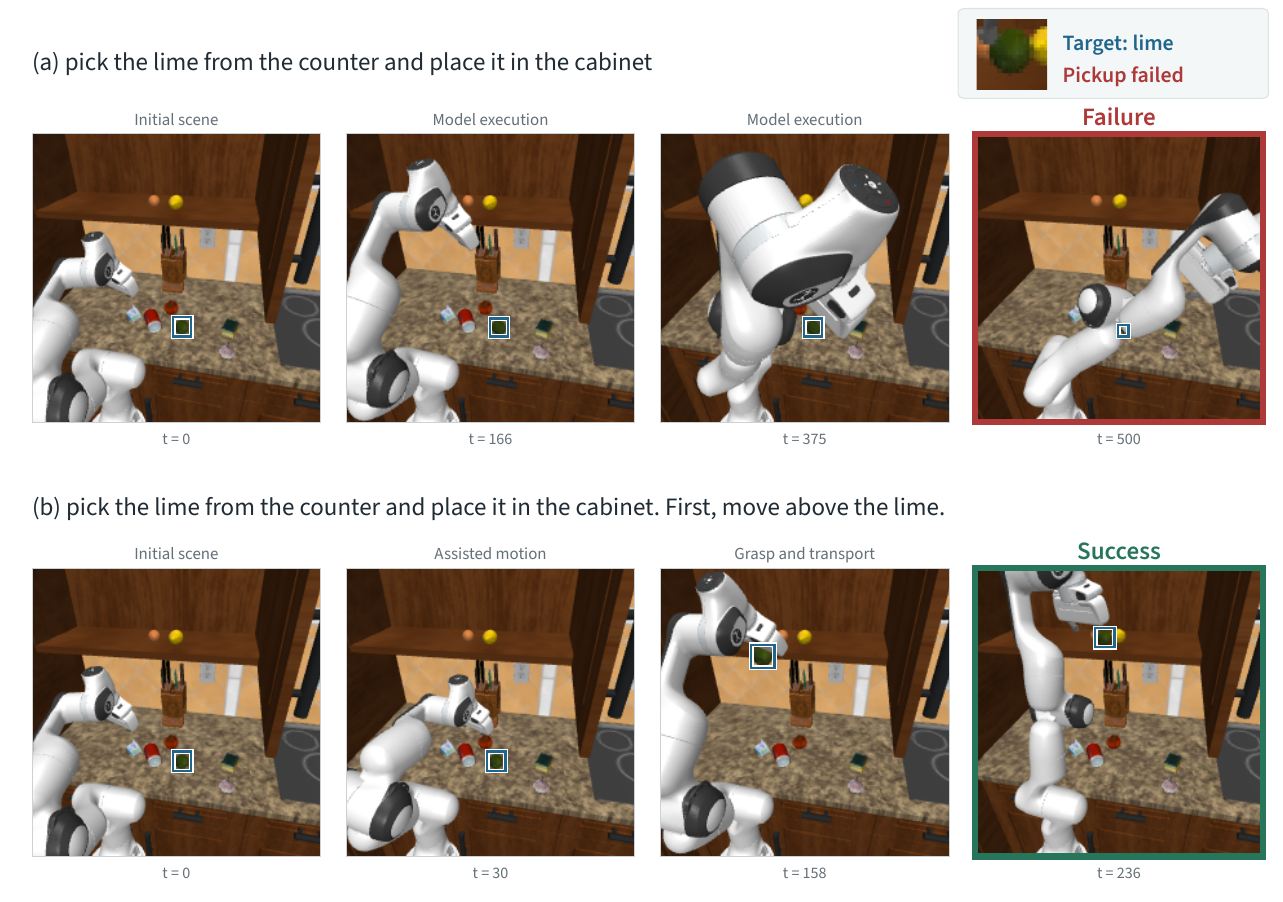}

\caption{\textbf{Counter-to-cabinet transfer.} This task corresponds to \texttt{PnPCounterToCab} in RoboCasa atomic tasks.}

\label{fig:assisted-task-type-PnPCounterToCab-figure-2x4}
\end{minipage}
\end{figure*}
\begin{figure*}[p]
\centering
\begin{minipage}[t]{0.48\textwidth}
\vspace{0pt}
\centering

\includegraphics[width=\linewidth]{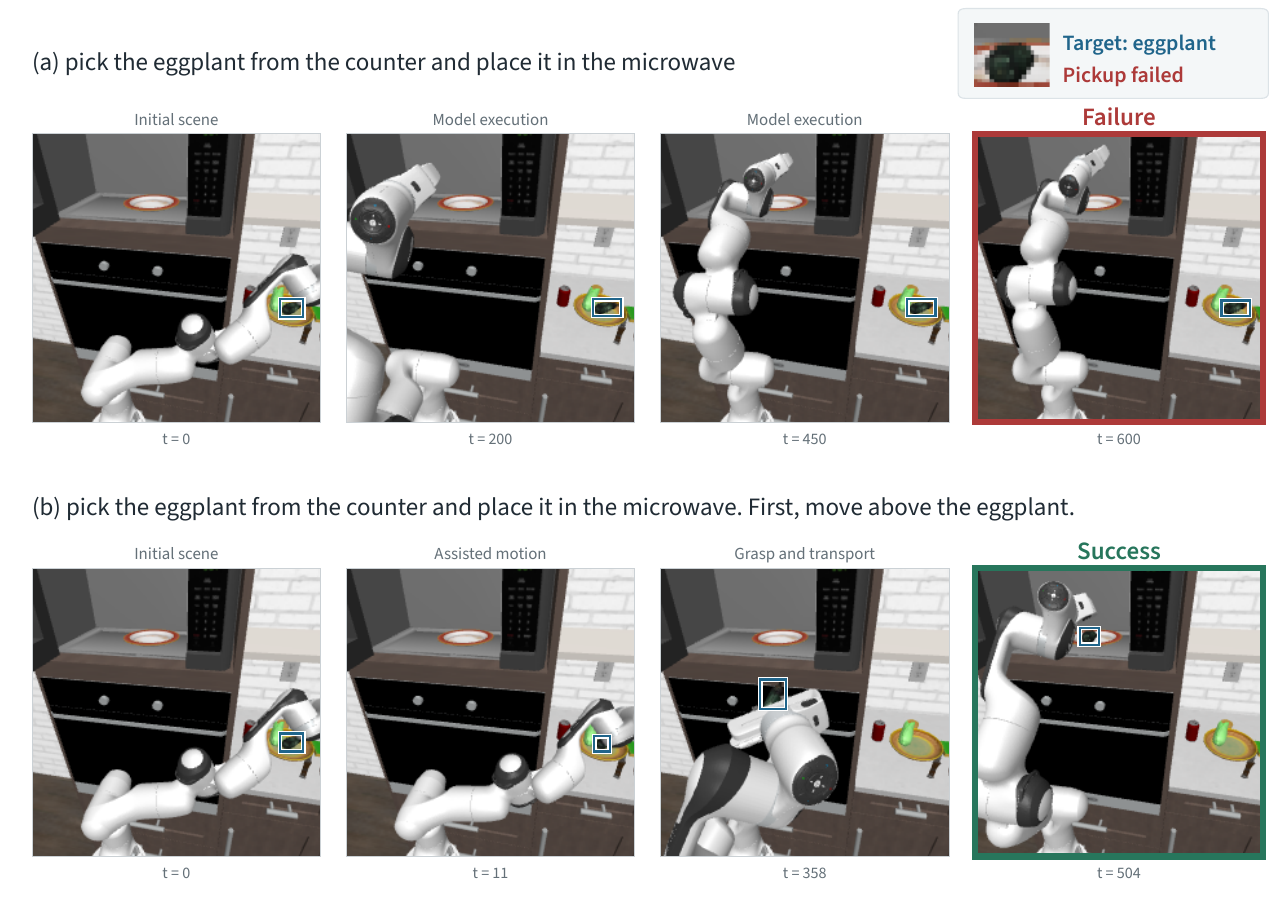}

\caption{\textbf{Counter-to-microwave transfer.} This task corresponds to \texttt{PnPCounterToMicrowave} in RoboCasa atomic tasks.}

\label{fig:assisted-task-type-PnPCounterToMicrowave-figure-2x4}
\end{minipage}
\hfill
\begin{minipage}[t]{0.48\textwidth}
\vspace{0pt}
\centering

\includegraphics[width=\linewidth]{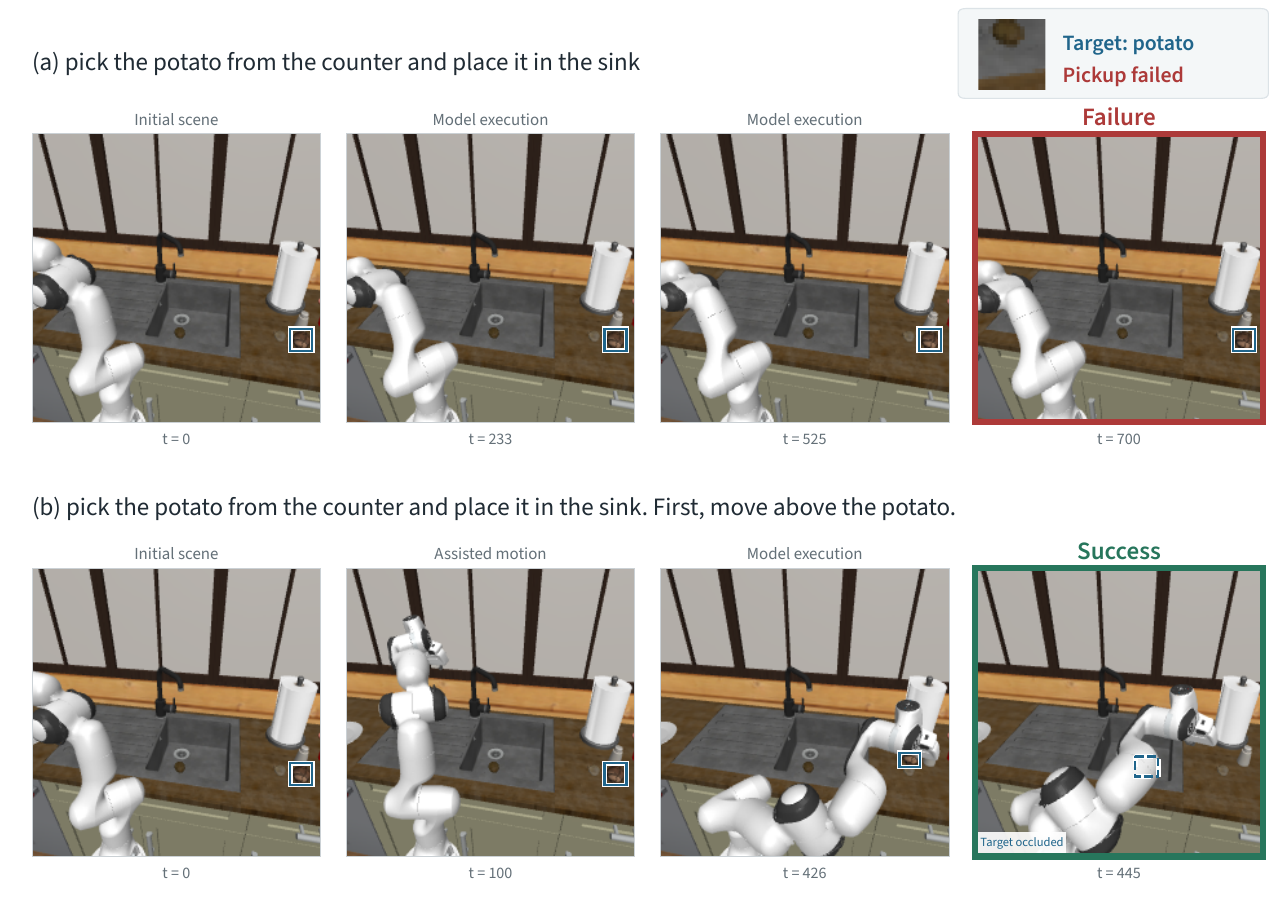}

\caption{\textbf{Counter-to-sink transfer.} This task corresponds to \texttt{PnPCounterToSink} in RoboCasa atomic tasks.}

\label{fig:assisted-task-type-PnPCounterToSink-figure-2x4}
\end{minipage}
\par\vspace{3pt}
\begin{minipage}[t]{0.48\textwidth}
\vspace{0pt}
\centering

\includegraphics[width=\linewidth]{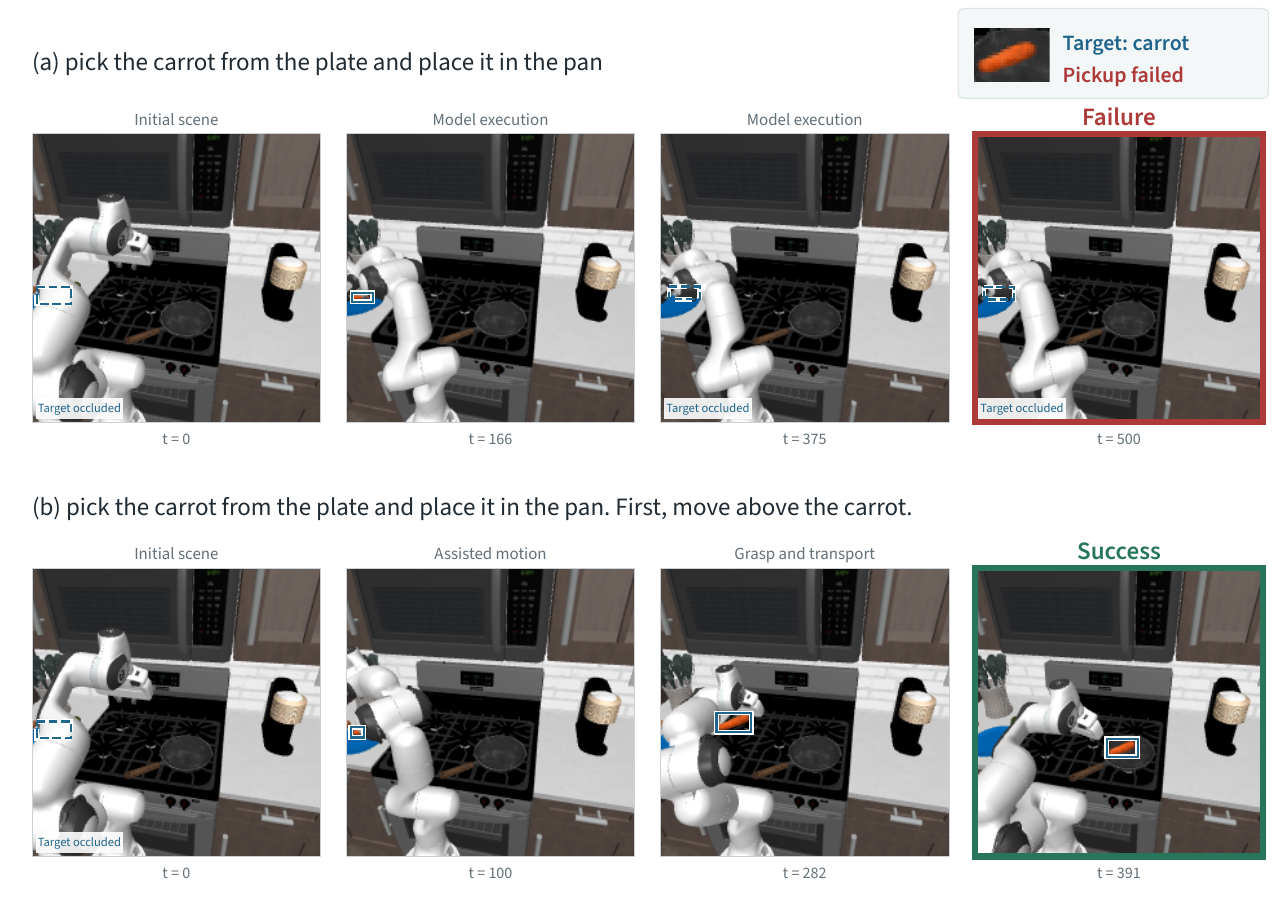}

\caption{\textbf{Counter-to-stove transfer.} This task corresponds to \texttt{PnPCounterToStove} in RoboCasa atomic tasks.}

\label{fig:assisted-task-type-PnPCounterToStove-figure-2x4}
\end{minipage}
\hfill
\begin{minipage}[t]{0.48\textwidth}
\vspace{0pt}
\centering

\includegraphics[width=\linewidth]{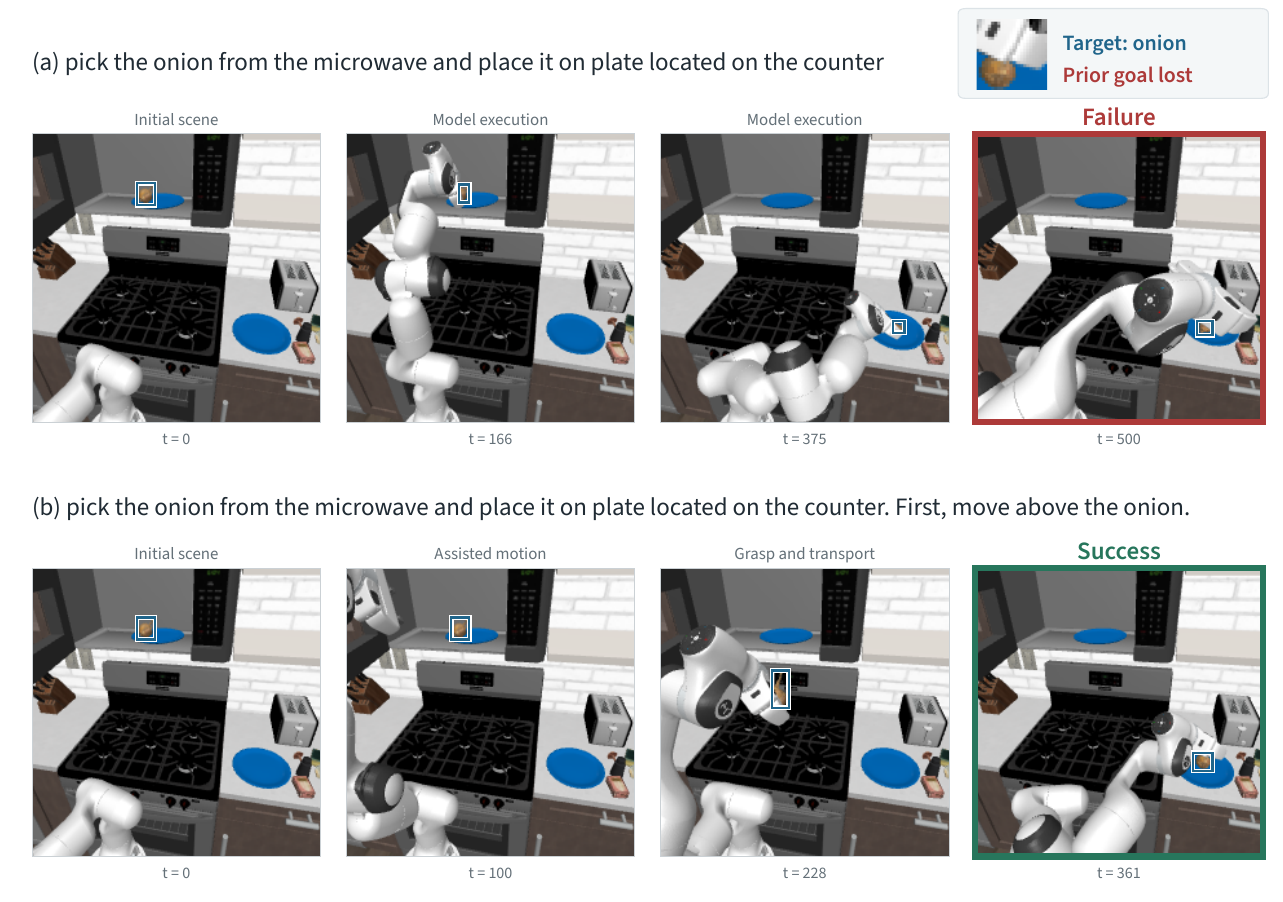}

\caption{\textbf{Microwave-to-counter transfer.} This task corresponds to \texttt{PnPMicrowaveToCounter} in RoboCasa atomic tasks. The unsuccessful branch completes the current placement but violates the earlier door-opening goal.}

\label{fig:assisted-task-type-PnPMicrowaveToCounter-figure-2x4}
\end{minipage}
\par\vspace{3pt}
\begin{minipage}[t]{0.48\textwidth}
\vspace{0pt}
\centering

\includegraphics[width=\linewidth]{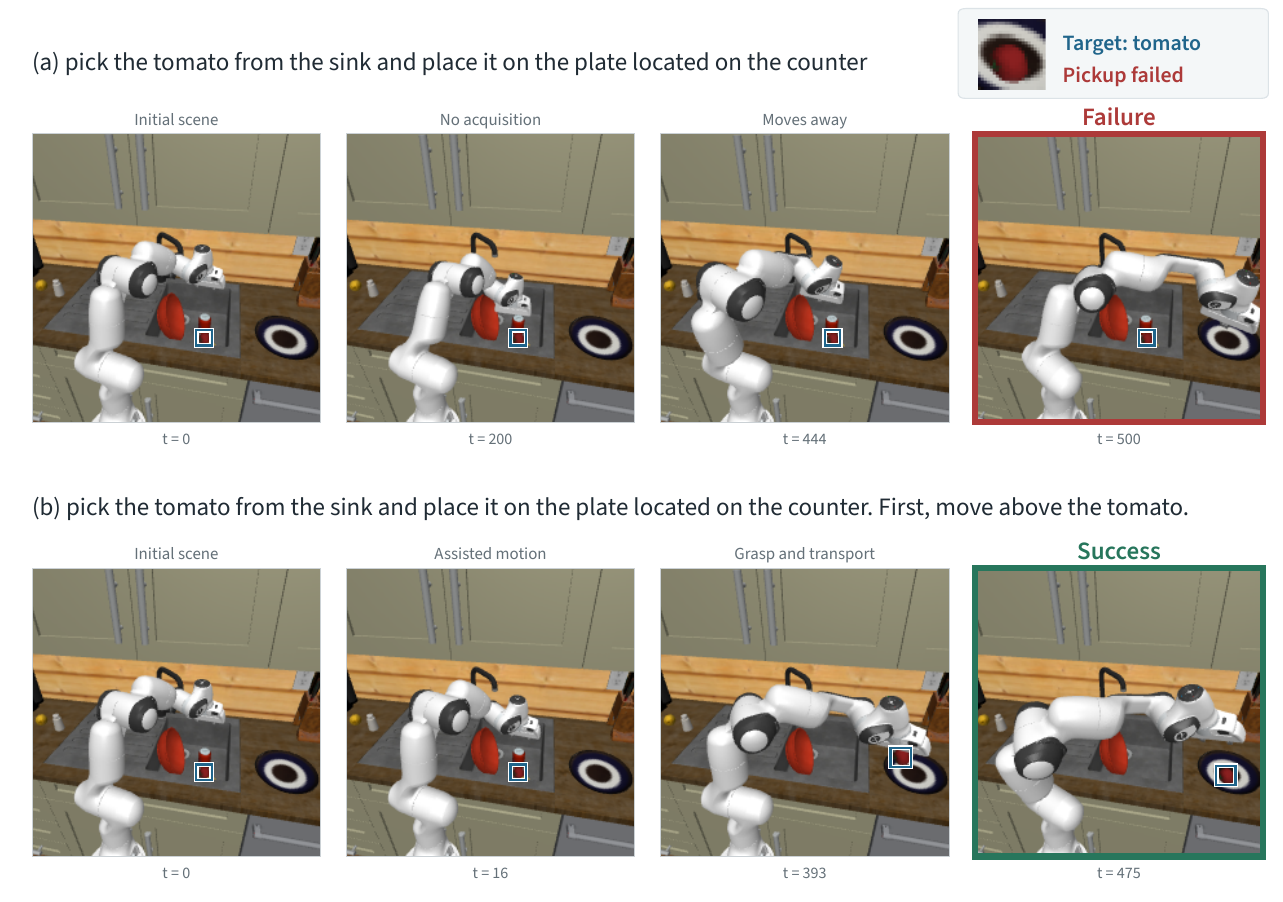}

\caption{\textbf{Sink-to-counter transfer.} This task corresponds to \texttt{PnPSinkToCounter} in RoboCasa atomic tasks.}

\label{fig:assisted-task-type-PnPSinkToCounter-figure-2x4}
\end{minipage}
\hfill
\begin{minipage}[t]{0.48\textwidth}
\vspace{0pt}
\centering

\includegraphics[width=\linewidth]{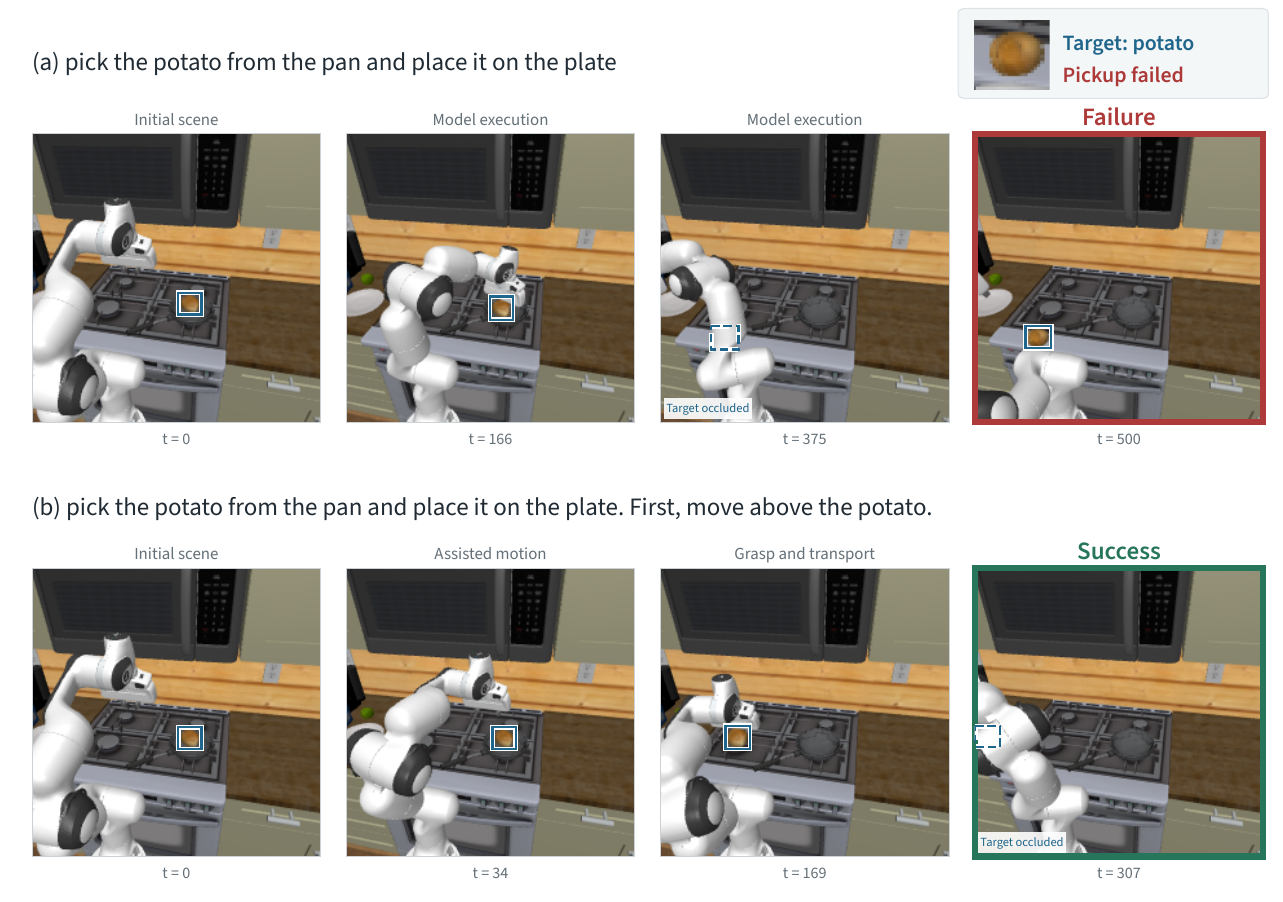}

\caption{\textbf{Stove-to-counter transfer.} This task corresponds to \texttt{PnPStoveToCounter} in RoboCasa atomic tasks.}

\label{fig:assisted-task-type-PnPStoveToCounter-figure-2x4}
\end{minipage}
\end{figure*}
\begin{figure*}[p]
\centering
\begin{minipage}[t]{0.48\textwidth}
\vspace{0pt}
\centering

\includegraphics[width=\linewidth]{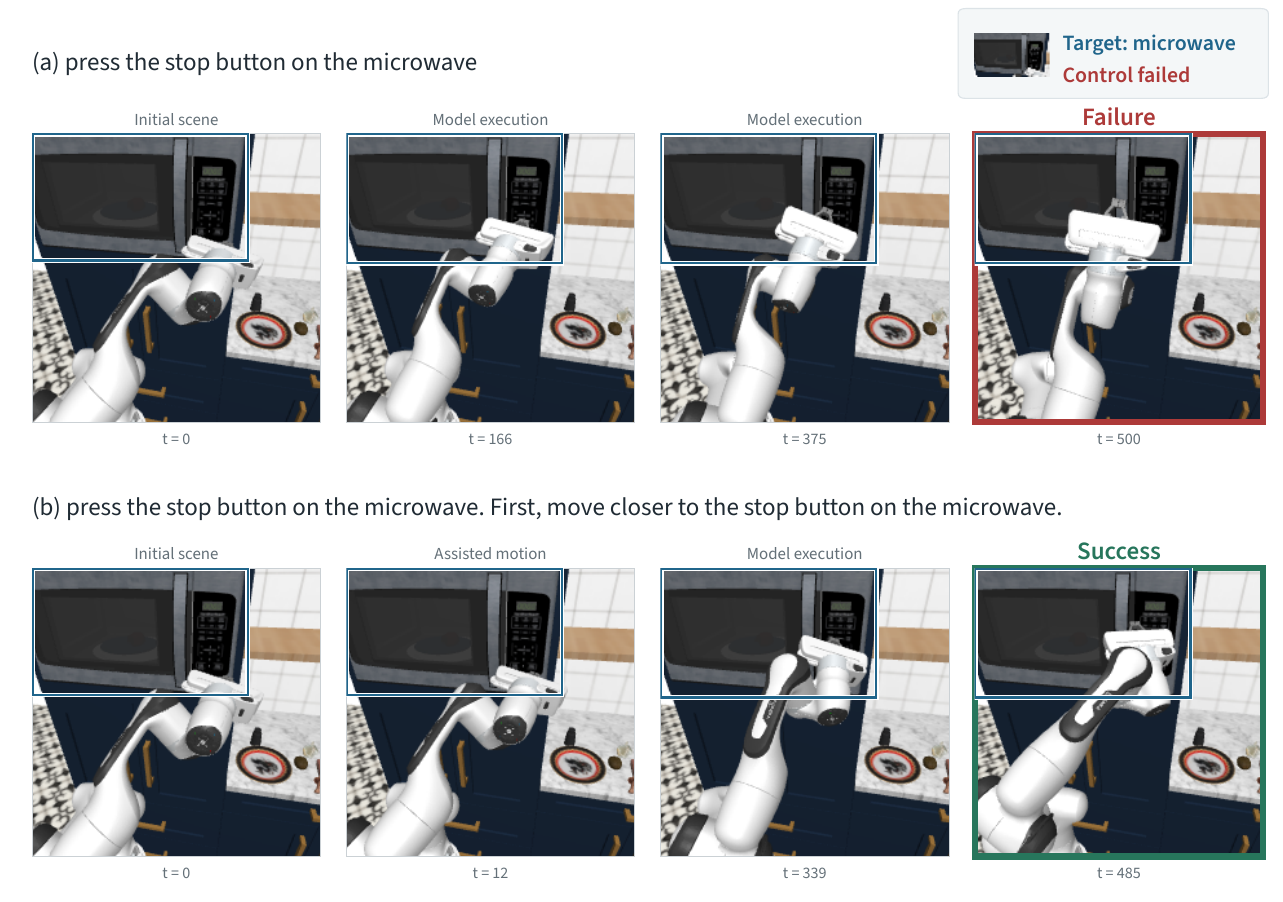}

\caption{\textbf{Stopping the microwave.} This task corresponds to \texttt{TurnOffMicrowave} in RoboCasa atomic tasks.}

\label{fig:assisted-task-type-TurnOffMicrowave-figure-2x4}
\end{minipage}
\hfill
\begin{minipage}[t]{0.48\textwidth}
\vspace{0pt}
\centering

\includegraphics[width=\linewidth]{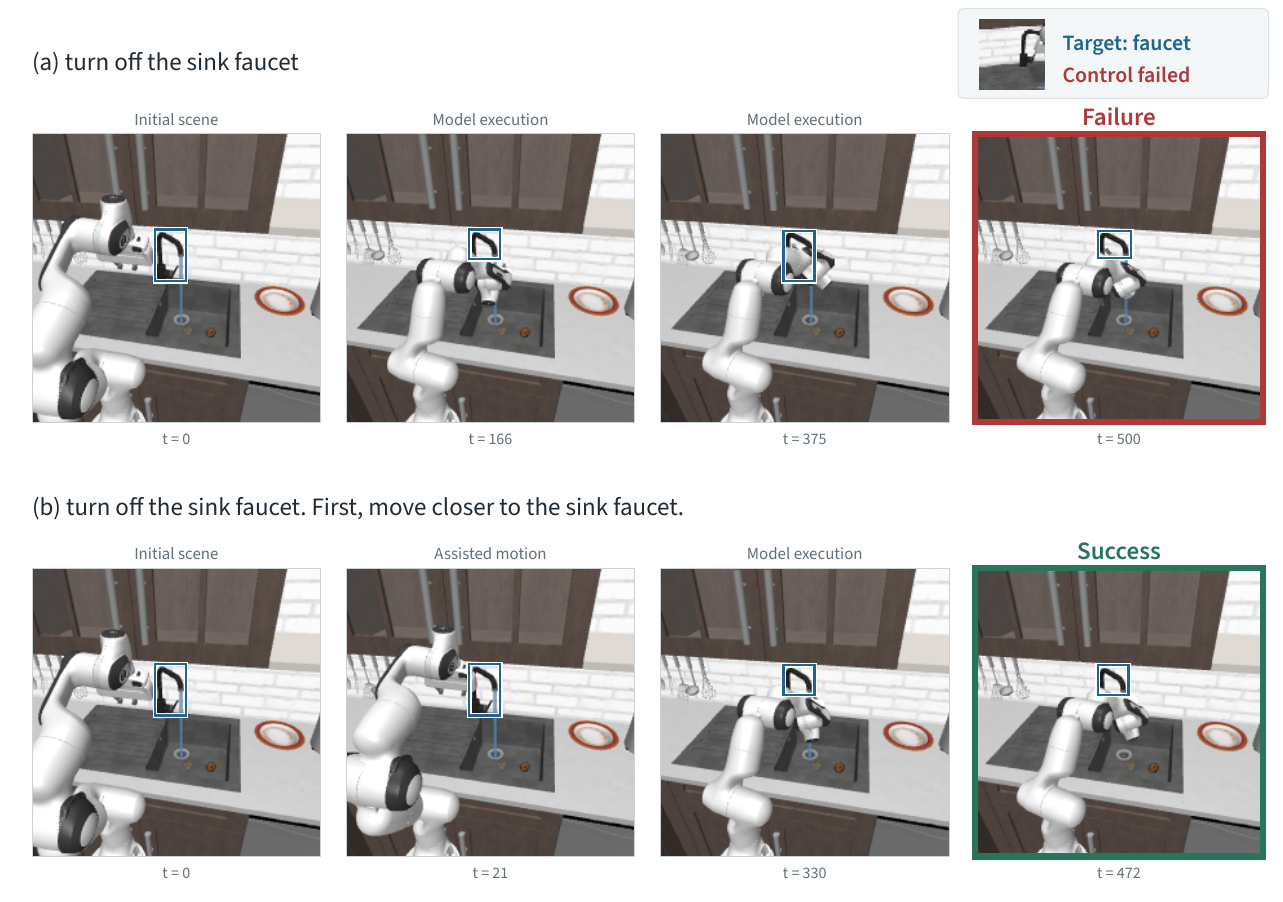}

\caption{\textbf{Turning off the faucet.} This task corresponds to \texttt{TurnOffSinkFaucet} in RoboCasa atomic tasks.}

\label{fig:assisted-task-type-TurnOffSinkFaucet-figure-2x4}
\end{minipage}
\par\vspace{3pt}
\begin{minipage}[t]{0.48\textwidth}
\vspace{0pt}
\centering

\includegraphics[width=\linewidth]{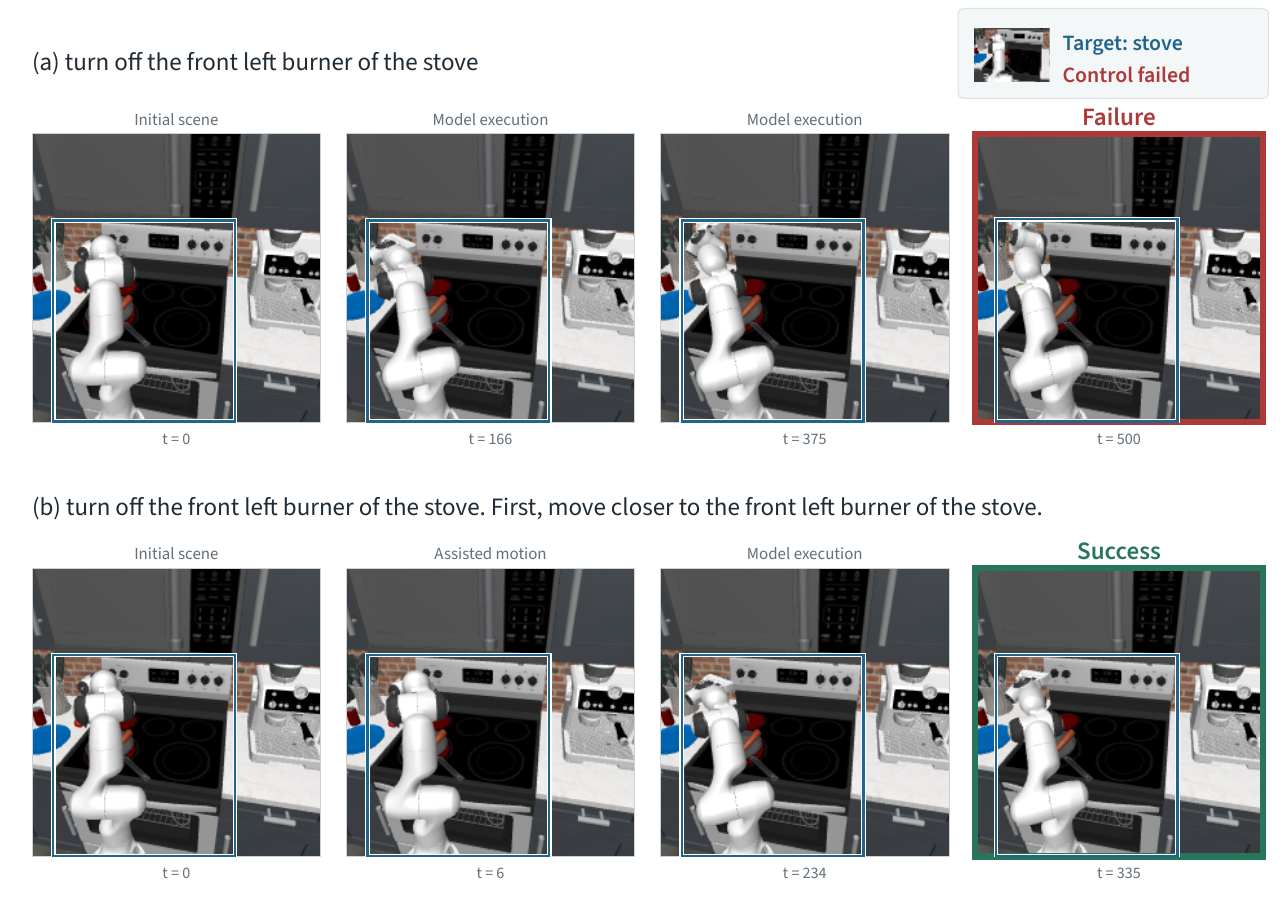}

\caption{\textbf{Turning off the stove.} This task corresponds to \texttt{TurnOffStove} in RoboCasa atomic tasks.}

\label{fig:assisted-task-type-TurnOffStove-figure-2x4}
\end{minipage}
\hfill
\begin{minipage}[t]{0.48\textwidth}
\vspace{0pt}
\centering

\includegraphics[width=\linewidth]{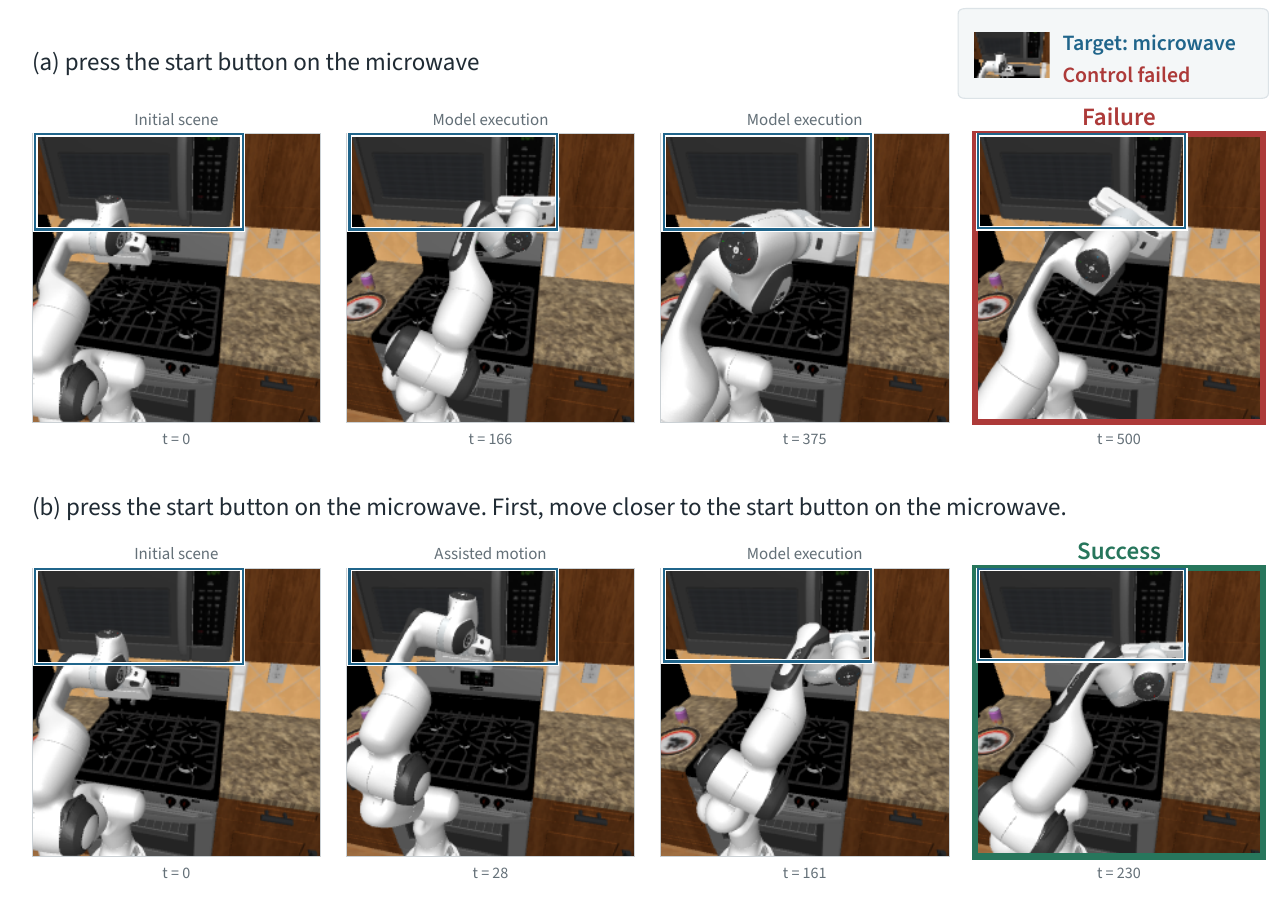}

\caption{\textbf{Starting the microwave.} This task corresponds to \texttt{TurnOnMicrowave} in RoboCasa atomic tasks.}

\label{fig:assisted-task-type-TurnOnMicrowave-figure-2x4}
\end{minipage}

\end{figure*}
\begin{figure*}[p]
\centering

\begin{minipage}[t]{0.48\textwidth}
\vspace{0pt}
\centering

\includegraphics[width=\linewidth]{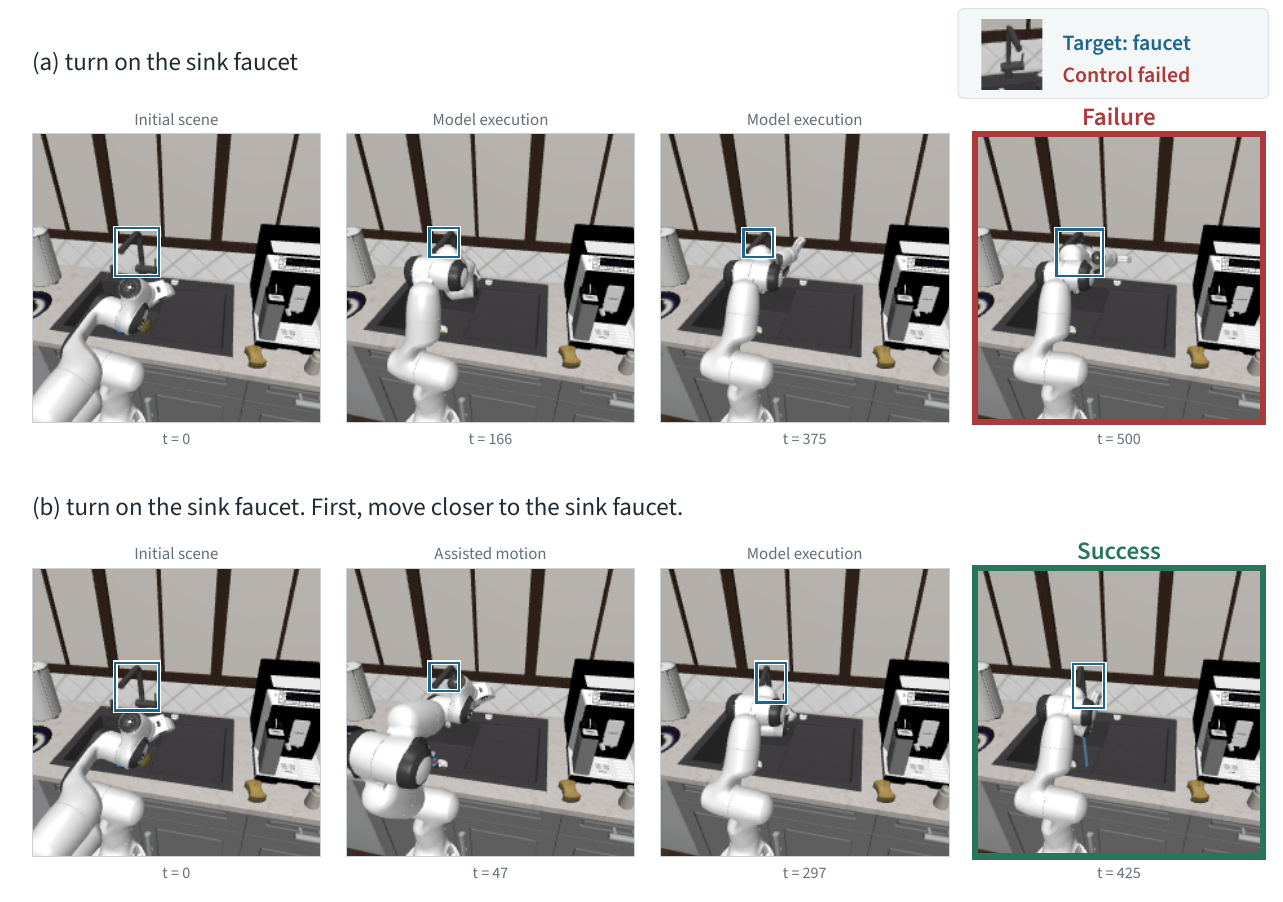}

\caption{\textbf{Turning on the faucet.} This task corresponds to \texttt{TurnOnSinkFaucet} in RoboCasa atomic tasks.}

\label{fig:assisted-task-type-TurnOnSinkFaucet-figure-2x4}
\end{minipage}
\hfill
\begin{minipage}[t]{0.48\textwidth}
\vspace{0pt}
\centering

\includegraphics[width=\linewidth]{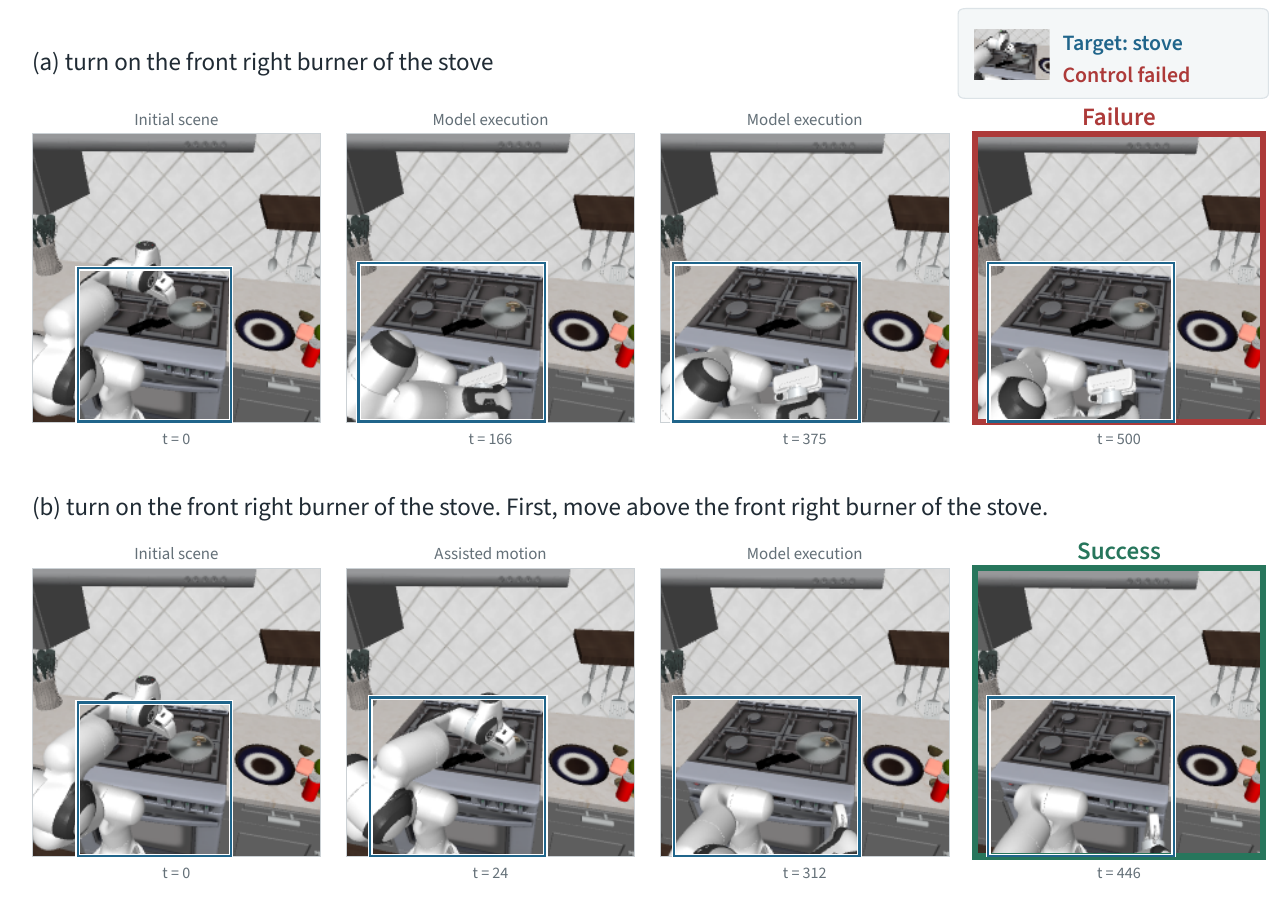}

\caption{\textbf{Turning on the stove.} This task corresponds to \texttt{TurnOnStove} in RoboCasa atomic tasks.}

\label{fig:assisted-task-type-TurnOnStove-figure-2x4}
\end{minipage}\par\vspace{3pt}\begin{minipage}[t]{0.48\textwidth}
\vspace{0pt}
\centering

\includegraphics[width=\linewidth]{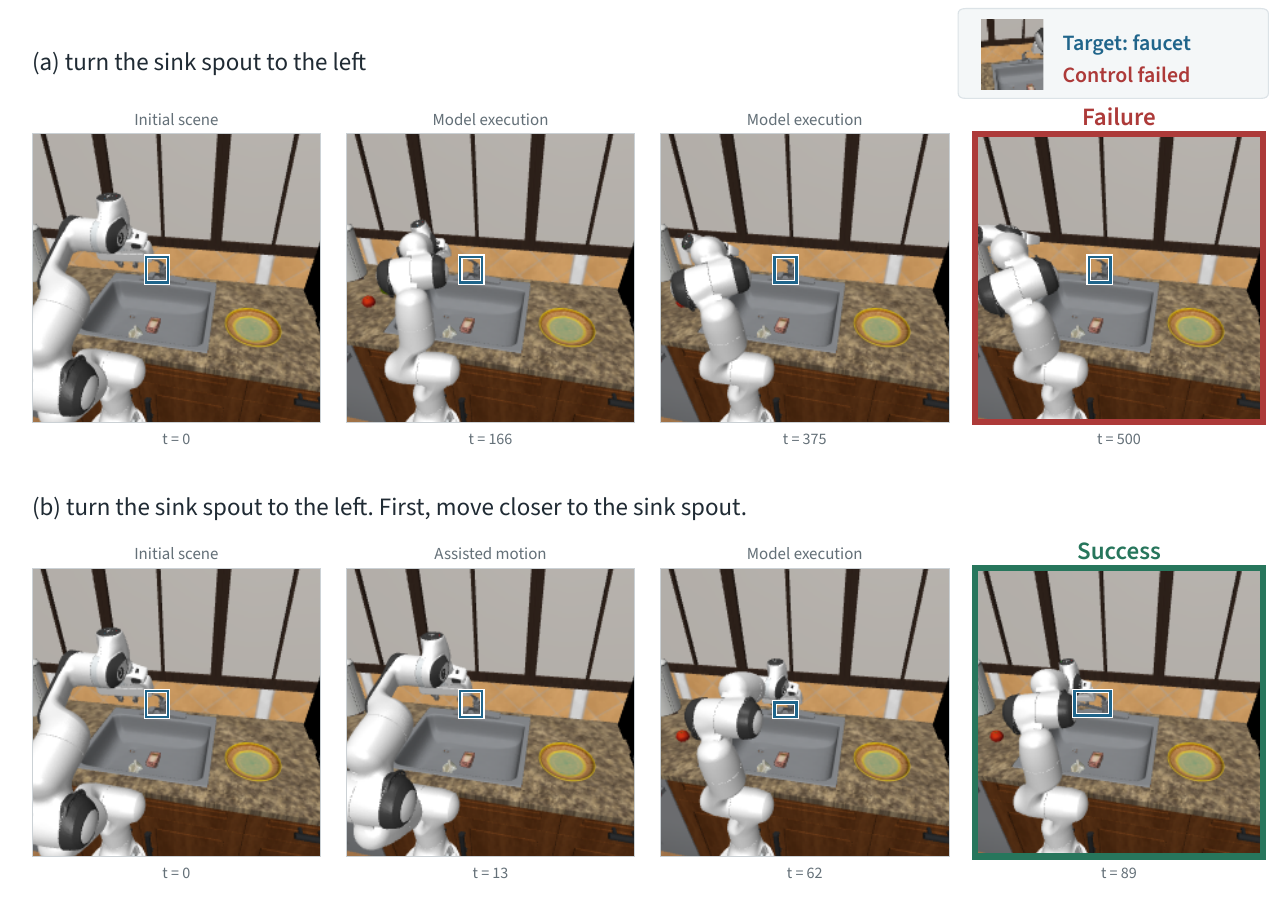}

\caption{\textbf{Turning the sink spout.} This task corresponds to \texttt{TurnSinkSpout} in RoboCasa atomic tasks.}

\label{fig:assisted-task-type-TurnSinkSpout-figure-2x4}
\end{minipage}
\hfill\null
\end{figure*}
\clearpage

\clearpage
\endgroup

\end{document}